\documentclass[a4paper,12pt]{report}
\usepackage[top=1in,right=1in,bottom=1in,left=1.5in,nohead,nofoot]{geometry}

\usepackage[english]{babel}
\usepackage{amssymb,amsmath,amsthm,enumitem}
\usepackage{subfigure}
\usepackage{float}			
\usepackage{sectsty}		
\usepackage{graphicx}		
\usepackage{setspace}		
\usepackage[round]{natbib}
\usepackage[T1]{fontenc}
\usepackage{subfigure}
\usepackage[subfigure]{tocloft}
\usepackage{epsfig}
\usepackage{algpseudocode}
\usepackage{setspace}
\usepackage{multirow}
\usepackage{color}
\usepackage{booktabs}

\usepackage[utf8]{inputenc}
\usepackage{tcolorbox}
\usepackage{bbm}
\usepackage{algorithm}

\usepackage{subcaption}
\usepackage{pgfplots}

\pgfplotsset{compat=1.18}

\newcommand{\LagrL}{\mathcal{L}}
\newcommand{\LagrD}{\mathcal{D}}
\newcommand{\LagrX}{\mathcal{X}}
\newcommand{\LagrY}{\mathcal{Y}}
\newcommand{\LagrK}{\mathcal{K}}
\newcommand{\LagrM}{\mathcal{M}}

\newcommand{\Input}{\textbf{Input}}
\newcommand{\Output}{\textbf{Output}} 
\begin{document}
\doublespacing 
\allsectionsfont{\singlespacing} 

\setcounter{page}{1}    
\pagenumbering{roman}

\thispagestyle{empty}

\vspace*{\fill}
\centerline{\large{\bf \uppercase{Intelligent Dialog Agent Modeling in 
}}}
\centerline{\large{\bf \uppercase{Human-Centered Artificial Intelligence Applications}}}
\vskip 10mm
\centerline{\rule{150mm}{0.2mm}} 
\vskip 10mm
\centerline{A Thesis presented to} 
\centerline{the Faculty of the Graduate School}
\centerline{at the University of Missouri}
\vskip 10mm
\centerline{\rule{150mm}{0.2mm}}
\vskip 10mm
\centerline{In Partial Fulfillment}
\centerline{of the Requirements for the Degree}
\centerline{Doctor of Philosophy} 
\vskip 10mm
\centerline{\rule{150mm}{0.2mm}}
\vskip 10mm
\centerline{by}
\centerline{\uppercase{Roland Oruche}} 
\centerline{Dr. Calyam Prasad, Thesis Supervisor} 
\centerline{Summer 2025} 
\vspace*{\fill}
\newpage
\thispagestyle{empty}

The undersigned, appointed by the Dean of the Graduate School, have 
examined the dissertation entitled: 

\vspace{8mm}
\centerline{\uppercase{Intelligent Dialog Agent Modeling in }}
\centerline{\uppercase{Human-Centered Artificial Intelligence Applications}}
\vspace{8mm}
\noindent presented by Roland Oruche, 

\noindent a candidate for the degree of Doctor of Philosophy 
and hereby certify that, in their opinion, it is worthy of acceptance.
\vskip 15mm
\centerline{\rule{100mm}{0.2mm}}
\centerline{Dr. Calyam Prasad} 
\vskip 10mm
\centerline{\rule{100mm}{0.2mm}}
\centerline{Dr. Ye Duan} 
\vskip 10mm
\centerline{\rule{100mm}{0.2mm}}
\centerline{Dr. Derek Anderson} 
\vskip 10mm
\centerline{\rule{100mm}{0.2mm}}
\centerline{Dr. Jung Hyup Kim} 
\vskip 10mm
\centerline{\rule{100mm}{0.2mm}}
\centerline{Dr. Committee Member} 
\newpage
\pagenumbering{roman}
\setcounter{page}{2}
\addcontentsline{toc}{chapter}{ACKNOWLEDGMENTS} 

\centerline{\bf \large ACKNOWLEDGMENTS}
\vskip 10mm 
I would like to sincerely thank my Ph.D. advisor, Dr. Prasad Calyam, for giving me the opportunity to join his  VIMAN Lab at the University of Missouri back in April 2018. I am so grateful for his immense support, encouragement, and guidance. His expertise and feedback has been significant for me in achieving multiple research publications, grants, and fellowships.

I am so grateful for the University of Missouri, Electrical Engineering and Computer Science department, and the NSF Graduate Research Fellowship program for supporting and funding my research all these years. I am happy to say that my research on human-centered dialog systems would not be possible without them giving me a chance throughout my Ph.D. and allowing me to pursue my research goals.

I am thankful to all the colleagues and collaborators that I have met and worked with during my Ph.D. I appreciate them for the countless brainstorming sessions and discussions on the future of artificial intelligence, as it was a constant fuel for my focus and curiosity. The research and grant work we accomplished will never be overlooked, as we constantly pushed the needle forward on various applications related to artificial intelligence, human-computer interaction, and natural language processing.

Lastly, I would also like to thank my friends and family for supporting me through my Ph.D. journey. Their encouragement for me to pursue my Ph.D. right after undergrad is a big reason why I decided to apply to the Ph.D. program at MU. They were always available when I needed encouragement and assistance, whether emotional or financial. They were always proud and congratulated me for every milestone I achieved, whether it was my first publication, my first internship, or my winning application for the NSF Graduate Research Fellowship. I am happy that I was able to make all of them proud after I became the first person in my family to obtain a Ph.D. degree.

\newpage
\singlespacing
\tableofcontents
\doublespacing

\newpage
\addcontentsline{toc}{chapter}{LIST OF TABLES}
\listoftables

\newpage
\addcontentsline{toc}{chapter}{LIST OF FIGURES}
\listoffigures

\newpage
\addcontentsline{toc}{chapter}{ABSTRACT}

\centerline{\bf \large ABSTRACT}
\vskip 10mm 
Dialog systems have been integral in which ways humans and AI models can interact across multiple domains such as healthcare, customer service, and education. With the recent advancements in deep learning and pre-trained language models (PLMs), dialog systems have shown impressive performance in various downstream natural language processing tasks for the purposes of providing confidence in human decision making in real-world applications. Despite the recent success, traditional dialog systems are challenged in two ways: (a) dialog systems that trained/pre-trained autonomously – which does not require human involvement – can lead to training inefficiencies, lack of human alignment, and lack of feedback loops; (b) fully autonomous systems that lack prediction justifications can be harmful if humans blindly follow the predictions outcomes. 

Thus, as humans continue to adopt dialog systems for their domain-specific or personal needs, synergistic efforts between dialog systems and humans are needed to increase trust, transparency, and user satisfaction in realistic applications. In addressing these major challenges, this thesis introduces the design and modeling of ``Human-Centered Dialog Systems'' (HCDS), which leverages human-centered AI (HCAI) techniques to integrate humans in every facet of the dialog development life cycle. Specifically, we present three novelty areas in which HCDS can be employed to alleviate the aforementioned challenges: (i) \textit{Holistic Multi-Layer Dialogs} details the design of dialog systems in across a multi-layered development lifecycle, which includes the data manage layer, model management layer, and application layer; (ii) \textit{Efficient Human-in-the-Loop Dialogs} aims to eliminate the inefficiencies of dialog training by incorporating humans for annotation and labeling feedback; (iii) \textit{Trustworthy and Factual Dialogs} leverages human teaching and instruction to ensure deployed models for inference in application settings provide transparent and factual answers. 

\newpage
\setcounter{page}{1}
\pagenumbering{arabic}
\addtocontents{toc}

\chapter{Introduction}
\label{CH_Intro}
The advancements of dialog systems (also referred to as chatbots, conversational agents) has influenced various research fields to adopt artificial intelligence (AI) and natural language processing (NLP) techniques. Dialog systems are intelligent machine systems that interact with humans many through various modalities, but mainly text and speech, for open-ended conversation or a targeted-task accomplishment. Since earlier versions of conversational agents~\citep{weizenbaum1966eliza}, dialog systems have been widely adopted by users for every day needs and used in various applications such as healthcare~\citep{bhirud2019literature}, customer service~\citep{folstad2019chatbots}, and education~\citep{hwang2021review}.

\begin{figure}[t]
\centering
\includegraphics[width=0.65\linewidth]{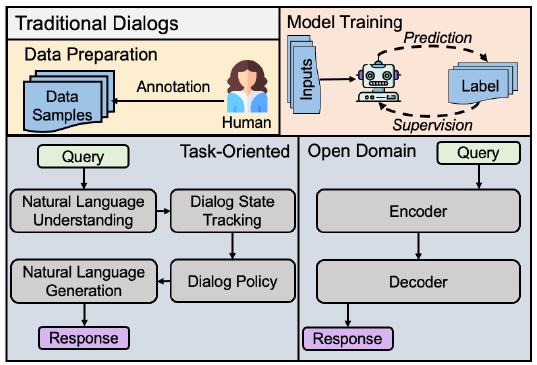}
\caption{Traditional dialog system overview.}
\label{fig:traditional_dialogs}
\end{figure}

With the emergence of big data and increased commodity computation power, AI systems, specifically machine learning (ML) and deep learning (DL) systems, have shown to be effective in capturing statistical data patterns to produce considerable prediction outcomes. This has enabled several research thrusts in areas such as natural language processing, computer vision, and recommender systems~\citep{lecun2015deep, goodfellow2016deep}. The results of these AI developments have enabled the development of dialog system architectures~\citep{chen2017survey, chen2017deep}. Figure~\ref{fig:traditional_dialogs}, shows the overview of traditional dialog systems, which are comprised of three main components: (i) \textit{Language Understanding} interprets the user’s intention (i.e., query) through semantic understanding and keyword extraction; (ii) \textit{Dialog Manager} uses a state tracker to keep track of the existing conversation context and an optimized policy to predict the next set of tokens; (iii) \textit{Text Generation} responds back to the user by generating text using either autoregressive methods or parallel token computation.

This architecture has evolved over time with the Transformer architecture~\citep{vaswani2017attention}, enabling pre-trained language models (PLMs)~\citep{radford2018improving, kenton2019bert}. In general, DL/PLM-based dialog systems have shown impressive performance in various downstream NLP tasks such as text generation, summarization, and question-answering. This is largely due to the ability of DL/PLM architectures to scale with billions (sometimes trillions) of parameters. As dialog systems continue to scale in parameter size, these systems will be employed to handle a wide large variety of use-cases, both general and domain-specific. As a result, suitable prediction and response outcomes can confidently allow human users to make informed decisions.

\begin{figure}[t]
\centering
\includegraphics[width=0.65\linewidth]{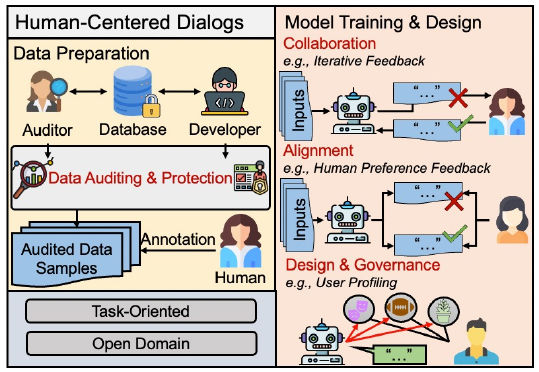}
\caption{Human-Centered dialog system overview.}
\label{fig:hcds_overview}
\end{figure}

Despite these recent advancements, traditional dialog systems are often limited in new ways. For instance, (a) dialog systems that are fully autonomous could lead to training inefficiencies (i.e., wasting resources when training over redundant samples), lack of human alignment, and lack of feedback loops; (b) fully autonomous dialog systems, especially ones that lack prediction justifications (Explainability), can be harmful if humans blindly follow the prediction outcomes. As more dialog systems continue to scale with emerging capabilities, and as user adoption rates continue to increase, there is a need to incorporate humans in the related AI life cycle of dialog systems. To address these challenges, this thesis introduces the design and modeling of ``Human-Centered Dialog Systems’’ (HCDS), which aims to keep humans at the center of the dialog development life cycle. HCDS is the intersection between dialog systems and Human-Centered AI (HCAI)~\citep{capel2023human}–which is the evolving intersection between AI and human-computer interaction research. Figure~\ref{fig:hcds_overview} exemplifies how HCDS creates a synergistic system between humans and dialog systems throughout the development life cycle as opposed to traditional ML-based dialog systems.

\begin{figure}[b]
\centering
\includegraphics[width=1\linewidth]{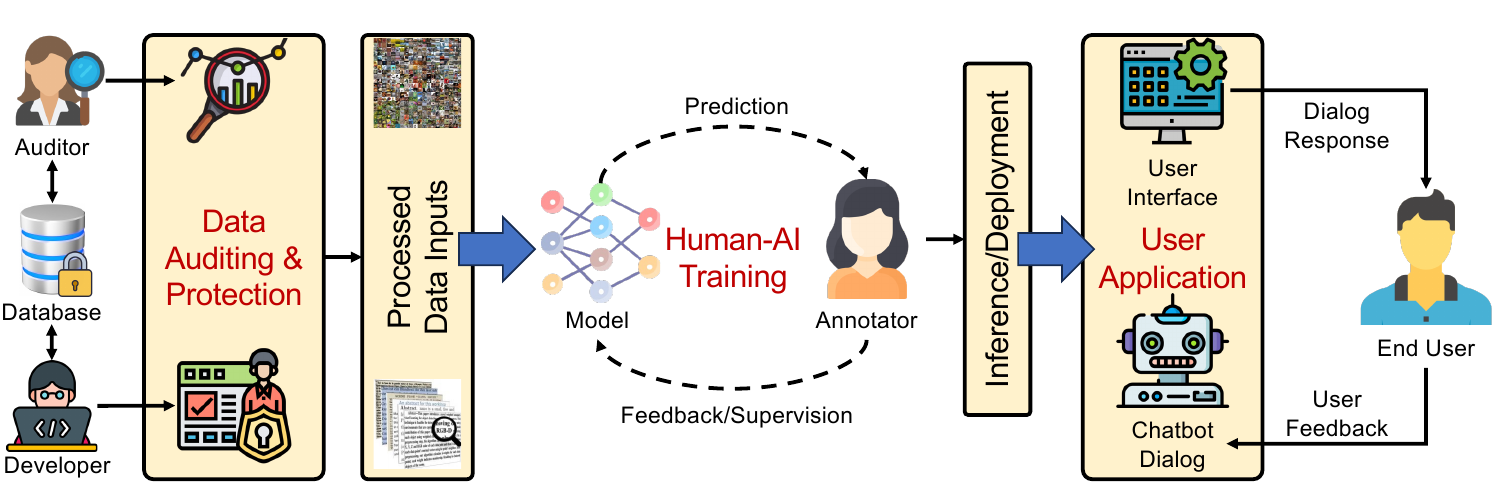}
\caption{End-to-end HCDS solution architecture.}
\label{fig:big_picture}
\end{figure}

Figure~\ref{fig:big_picture} presents the end-to-end overview of the HCDS architecture. The bigger picture of the HCDS architecture shows a holistic view of human-centered dialog system development and how humans are involved in various ways in the development life cycle. This thesis presents three novelty areas in which HCDS can be employed to alleviate the aforementioned challenges: \textit{Holistic Multi-Layer Dialog Design} \textit{Efficient Human-in-the-Loop Dialogs}, \textit{Trustworthy and Factual Dialogs}.

\noindent \textbf{Holistic Multi-Layer Dialog Design.} Holistic Multi-Layer Dialog Design entails the full design and development of human-centered techniques throughout the dialog system development life cycle. While human-centered techniques have been applied to text-based dialog systems technologies (e.g., chatbots, LLMs) within various applications such as healthcare~\citep{bhirud2019literature} and education~\citep{hwang2021review}, most dialog system design entail sparse human-centered approaches, which in turn can compromise the safety of deployed chatbots when managing users private information and the utility in managing end-user goals in real-world applications. In addition, there is a lack of existing work that holistically presents the recent advancements on dialog systems with human-centered approaches.

In this work on Holistic Multi-Layer Dialog Design, this work proposes a holistic multi-layered system design for human-centered dialog systems (HCDS). Herein, we consider human involvement to be integral in the dialog system design life cycle in the layers of data management (Data Auditing \& Protection), model development (Human-AI Training), and end-user application (User Application), as reflected in Figure~\ref{fig:big_picture}. First, we survey the recent advancements in HCDS design and propose a taxonomy that categorizes relevant methods/concepts under three main categories: \textit{User-Centric Design}, \textit{User Evaluation \& Experience}, and \textit{Governance}. Next, this work discusses open issues from our proposed taxonomy and uses these issues to create a set of design requirements for enabling human-centered approaches to be distributed across end-to-end dialog system architectures. By considering the open issues and requirements, we then detail our holistic multi-layered system design as a prototype that utilizes relevant human-centered methods/concepts from our proposed taxonomy.

We demonstrate our multi-system design novelty through an existing dialog system viz., \textit{Vidura Advisor}~\citep{chandrashekara2018fuzzy} for information retrieval and question-answering tasks. We apply the Vidura chatbot on a publication analytics website viz., \textit{KnowCOVID-19}~\citep{oruche2021evidence} that is created for medical researchers and practitioners to filter and find COVID-19 related articles for knowledge discovery. In building a holistic multi-layered design with Vidura integrated in KnowCOVID-19, we detail the following components: \textit{Evidence-based Recommender System}, \textit{Utility Measurement Framework}, \textit{Vidura Advisor Design Framework}.

\textit{Evidence-based Recommender System} aims to automatically filter high-quality publications according to the evidence-based information filtering standard. This design of using a novel AI-based literature review service aims to reduce the manual burden in traditional literature review workflows of data consumers who laboriously search and filter continuously growing publication databases for high quality information. Specifically, our approach augments the workflows of data consumers through two recommender modules. The first recommender module features \textit{evidence-based filtering}, which observes latent knowledge patterns across the literature documents using a Domain-Specific Topic Model (DSTM)~\citep{zhang2018domain} that generates a Dirichlet probability distribution set of keywords in each topic. In addition, we extend the topic model through our category model to classify documents according to their clinical topic category using the Latent Dirichlet allocation (LDA)~\citep{blei2003latent}. 

\textit{Utility Measurement Framework} measures the utility and usefulness of a HCDS in an application via a framework that uses a statistical technique for z-score calculation. We gather medical user input from a \textit{perception assessment study} to design a framework that addresses the socio-technical challenges of Diffusion of Innovations (DOI) theory~\citep{rogers2003diffusion} for user adoption. We define \textit{utility} as a function of: (i) \textit{user interface}, which are the features that make the website usable and intuitive, (ii) \textit{functionality} of software components to perform domain-specific user tasks, and (iii) \textit{insights} that measure the relevance of the information presented to users. The measurement framework entails metrics such as completion time, success rate, and difficulty score as a component of quantitative usability~\citep{sauro2009correlations, karat1992comparison}, as well as newly defined metrics such as navigability, intuitiveness, document relevance, and document significance. The utility measurement framework leverages application engagement from medical users as input to calculate the quantitative scores that are in turn used for generating a single usability score (z-score) over application components (e.g., user interface, insights, functionality) as well the application.

Lastly, the \textit{Vidura Advisor Design Framework} (VADF) encapsulates the holistic design of our Evidence-based Recommender and Utility Measurement Framework modules. VADF enables the design of ML-based dialog systems for knowledge discovery tasks such as information retrieval (IR) and question-answering (QA), as well as the quantification of system utility based on human performance in diverse application environments. We propose a socio-technical approach for design of chatbot-based dialog systems in the scope of DOI by utilizing domain expert feedback to formalize a set of chatbot dialog design requirements for improving response outcomes on downstream IR and QA tasks. The VADF features a natural language understanding component that discerns between purposeful query intents and a IR module (i.e., \textit{ViduraQA retriever}) based on a linear interpolation smoothing technique~\citep{jelinek1980interpolated} that augments a chatbot language model for providing precise and accurate responses to complex scientific queries. VADF also features a utility measurement methodology based on a set of usability metrics and computes a score of chatbot dialog design merits when integrated on a science gateway using the Single Usability Metric (SUM)~\citep{sauro2005using}.

We conduct experiments using the KnowCOVID-19 application and 10,000 medical literature documents from the COVID-19 Open Research Dataset (CORD-19)~\citep{wang2020cord} to demonstrate the utility of our VADF approach based on IR and QA performance, application utility, and perceived adoption. In the IR experiment, we utilize the TREC-COVID~\citep{vorhees2020trec} and NFCorpus~\citep{boteva2016} benchmark datasets to evaluate the performance of our ViduraQA retriever against BM25~\citep{robertson2009probabilistic}, and when applied to fine-tuned neural models in zero-shot settings~\citep{nogueira2019multi,reimers-gurevych-2019-sentence,karpukhin-etal-2020-dense,santhanam-etal-2022-colbertv2, nguyen2016msmarco}. In the QA experiment, we test the performance of our VADF approach against pre-trained large language models (LLMs) such ChatGPT using OpenAI's GPT-3.5 Turbo~\citep{gpt35} over the COVID-QA dataset~\citep{moller2020covidqa}.

Following this, we conduct a usability study with 20 (diverse) participants to perform COVID-19 literature search tasks of varying difficulties (i.e., easy, medium, hard) on KnowCOVID-19. Specifically, we quantify human and application performance by using the SUM and System Usability Scale (SUS)~\citep{brooke1996sus}, respectively, and use these frameworks to compare the performances of KnowCOVID-19 assisted with the VADF against KnowCOVID-19 without an implemented chatbot dialog design. In the final experiment, we conducted a set of application utility measures in the form of survey questionnaires~\citep{lund2001measuring, moore1991development, hone2000towards} to gather the participants' perceptions for adopting the VADF on KnowCOVID-19.

\noindent \textbf{Efficient Human-in-the-Loop Dialogs.} Efficient Human-in-the-Loop Dialogs describe the efficient training processes when integrating humans in the loop, as shown in the ``Human-AI Training’’ part of Figure~\ref{fig:big_picture}. While deep learning models require a voluminous amount of training data, collecting training samples and labeling them can be costly for human annotators (or oracles). Efficient methods such as active learning (AL)~\citep{settles.tr09} aim to circumvent such challenges by selecting a set of samples from an unlabeled pool based on the criteria of informativeness, representation, or a combination of both. The advent of deep learning has engendered recent work in commonly studied AL approaches such as uncertainty~\citep{gal2017deep,kirsch2019batchbald}, diversity~\citep{sener2018active,zhdanov2019diverse} and hybrid-based methods~\citep{shui2020deep,zhdanov2019diverse}. Despite this, most AL methods that assume samples from the unlabeled pool have the same in domain (IND) distribution as the labeled set. This in turn can result in learners to inefficiently sample unlabeled instances that fall outside of the known distribution of the labeled set. As a result, this can waste the annotation budget of the oracles and can degrade the IND classification accuracy on downstream NLP tasks.
 
To alleviate such challenges, our efficient human-in-the-loop dialog approach aims to mitigate these challenges in two major ways: (i) we present, Deep Contrastive Active Learning (DeCAL), which is a ~\textit{Distance-based Confidence Score} that leverages distance-based methods to filter out out-of-distribution instances in the unlabeled pool to reduce the waste of the annotation budget; (ii) in addition, we present Adaptive Open-Set Active Learning (AOSAL), which ~\textit{Adaptive Active Learning Framework} that improves our distance-based confidence score method using an OOD detection classifier.
 
We present DeCAL, which is an active learning framework that uses a pre-trained transformer model and leverages supervised contrastive learning techniques~\citep{gunel2021supervised} for mapping positive instances within the same class closer in the embedding space, while separating negative instances of other classes further apart. DeCAL features a novel query acquisition function which computes a ~\textit{Distance-based Confidence Score}for unlabeled samples based on its neighboring features. We then employ two methods for computing distance-based confidence scores and demonstrate the ability to effectively select IND samples while avoiding OOD samples. First, we consider local density estimation that is computed based on the assumption that local probability of an unlabeled sample belonging to a class is proportional to the probability that it belongs to the same class as its neighbors in the embedding space from the labeled set~\citep{mandelbaum2017distance}. Next, we consider the Mahalanobis Distance~\citep{podolskiy2021revisiting}, which computes a confidence score between an unlabeled sample and the closest class-conditional Gaussian distribution in the feature space of the labeled set.
 
We then present AOSAL, which augments the DeCAL framework by combining an adaptive distance-based OOD detector with informative sampling measures (e.g., uncertainty, diversity) to effectively acquire IND samples in the unlabeled pool. Our OOD detector features a normalized score function that classifies unlabeled samples based on their distance to each class in the IND labeled space. We enable our OOD detector to be sensitive to distribution shifts by employing an adaptive threshold that is controlled by using a predetermined false positive rate (FPR) over the OOD detection performance. Based on the prioritization of classified pseudo-IND samples, we then leverage sampling measures for selecting the most informative instances for annotation. In addition, we demonstrate the flexibility of our AOSAL approach to multiple distance-based functions~\citep{podolskiy2021revisiting, frogner2015learning} and informative measures~\citep{lewis1995sequential}.
 
We perform experiments to validate our AOSAL framework over four NLP benchmark related to intent classification~\citep{larson2019evaluation, gangal2020likelihood}, and sentiment analysis~\citep{maas2011learning, aslam2020novel}, comparing its performance against several deep AL baselines that are based on uncertainty, diversity, and hybrid-based approaches. Experimental results suggest that our AOSAL approach consistently outperforms the baselines on metrics such IND classification accuracy, and percentage of acquired IND/OOD samples.

\noindent \textbf{Trustworthy and Factual Dialogs.} Trustworthy and Factual Dialogs aim to ensure human intervention during training (Human-AI Training) can influence DL/PLM-based dialogs to produce factual outcomes for the user (User Application), as reflected in Figure~\ref{fig:big_picture}. While DL/PLM-based models such as LLMs have been shown to exhibit robust performance in multi-hop open-domain question-answering (ODQA), this is often attributed to a large number of parameters and various prompting formats. Although smaller language models (LMs) offer a more cost-effective approach for real-world applications, these LMs are often challenged with maintaining factual responses in multi-hop ODQA settings. 

In our Trustworthy and Factual Dialogs approach, we leverage a novel prompting technique for HCDS viz., \textit{MoDeGraph}, that is designed for LLMs to extract and model the relationships between entities in complex questions for effective question decomposition.  Specifically, in our prompting approach, we utilize the entity relationships generated from the LLMs in the form of triples to construct an acyclic dependency graph. The LLM then utilizes this graphical dependency structure to perform coherent and human-like multi-step reasoning. Our MoDeGraph approach is inspired by the works of~\cite{lewis1993defining} that describes the human cognitive process of higher-order thinking for identifying entity relationships in complex tasks. Based on the dependency graph, our approach creates an efficient multi-hop QA pipeline that interleaves a retriever with entity pairs for retrieving and answering over non complex subqueries.
 
We validate MoDeGraph on three multi-hop datasets, namely HotpotQA~\cite{yang2018hotpotqa}, MuSiQue~\cite{trivedi2022musique}, and 2WikiMultiHopQA~\cite{ho-etal-2020-constructing} as well as the NaturalQuestions~\cite{kwiatkowski2019natural} single-hop QA dataset. We compare MoDeGraph against state-of-art prompting approaches across various model sizes, namely LLaMA-3~\cite{grattafiori2024llama} 8B-Instruct and 70B-Instruct. A ``retrieve-then-read'' pipeline was integrated using retrieval-augment generation (RAG) for knowledge-intensive tasks. The experiments indicate that our MoDeGraph approach consistently increases QA performance over prompting methods for multi-step reasoning. In addition, we perform a set of analyses that tests the robustness of our MoDeGraph approach under different modular variations and the model's ability to produce more coherent and faithful reasoning chains for multi-hop QA.

Thus, the main contributions of this thesis are providing a novel ``Human-Centered Dialog System'' approach which incorporates humans in every facet of the dialog development design life cycle. In my thesis, we mainly describe ``Holistic Multi-Layer Design’’, ``Efficient Human-in-the-Loop Dialogs’’, and ``Trustworthy and Factual Dialogs’’.
The chapters are organized as follows:
\begin{itemize}
\item In Chapter~\ref{CH_Holistic}, we first introduce our holistic multi-layer design framework over a dialog system that is integrated on a COVID-19 publication analytics platform. 
\item In Chapter~\ref{CH_Efficient}, we propose active learning methods for efficient human-chatbot collaboration and teaming for alleviating inefficiencies during training.
\item In Chapter~\ref{CH_Trustworthy}, we detail our work on improving trustworthiness in small-scale dialog systems through a novel prompting technique for multi-hop open-domain QA.
\item Finally, in Chapter~\ref{CH_con}, we summarize the contributions of this thesis and point to directions of future work.
\end{itemize}

\chapter{Holistic Multi-Layer Dialog Design}
\label{CH_Holistic}
In this chapter, we demonstrate our approach for building a Holistic Multi-Layer Dialog Design. We first present our holistic multi-layer design framework through a taxonomy and critical research challenges. We then detail this design and integrate it to a text-based dialog system viz., \textit{Vidura Chatbot}~\citep{chandrashekara2018fuzzy} on a publication analytics application KnowCOVID-19~\citep{oruche2021evidence}. Next, we describe our evidence-based recommender algorithm featured on KnowCOVID-19 application powered through the Vidura Chatbot. Our evidence-based recommender system uses topic modeling algorithms for mining literature corpora and presenting most trending topics. Next, we describe our utility measurement framework for testing the usefulness and applicability of the Vidura dialog system on KnowCOVID-19 through a preliminary study. Lastly, we demonstrate our end-to-end holistic layer design approach through our \textit{Vidura Advisor Design framework}, to develop dialog system designs for information retrieval (IR) and question-answering (QA) tasks, while enabling the quantification of system utility based on human performance in diverse application environments. We demonstrate the applicability of our VADF approach on KnowCOVID-19 through a set of experience related to IR and QA performance, as well as application utility, and perceived adoption. Experimental results show our VADF approach significantly improves IR performance against retriever baselines (up to 5\% increase) and QA performance against large language models (LLMs) such as ChatGPT (up to 43\% increase) on scientific literature datasets. In addition, through a usability survey, we observe that measuring application utility and human performance when applying VADF to KnowCOVID-19 translates to an increase in perceived community adoption.

\section{Holistic Multi-Layer Design Overview}
In this section, we propose a holistic multi-layered system design for human-centered dialog systems (HCDS). Herein, we consider human involvement to be integral in the dialog system design life cycle in the layers of data management, model development, and end-user application. First, we survey the recent advancements in HCDS design and propose a taxonomy that categorizes relevant methods/concepts under three main categories: \textit{User-Centric Design}, \textit{User Evaluation \& Experience}, and \textit{Governance}. Next, we discuss open issues from our proposed taxonomy and use these issues to create a set of design requirements for enabling human-centered approaches to be distributed across end-to-end dialog system architectures. By considering the open issues and requirements, we then detail our holistic multi-layered system design as a prototype that utilizes relevant human-centered methods/concepts from our proposed taxonomy.

\subsection{Recent Advancements and Open Issues}

\begin{figure}
    \centering
    \centerline{\includegraphics[width=0.65\linewidth]{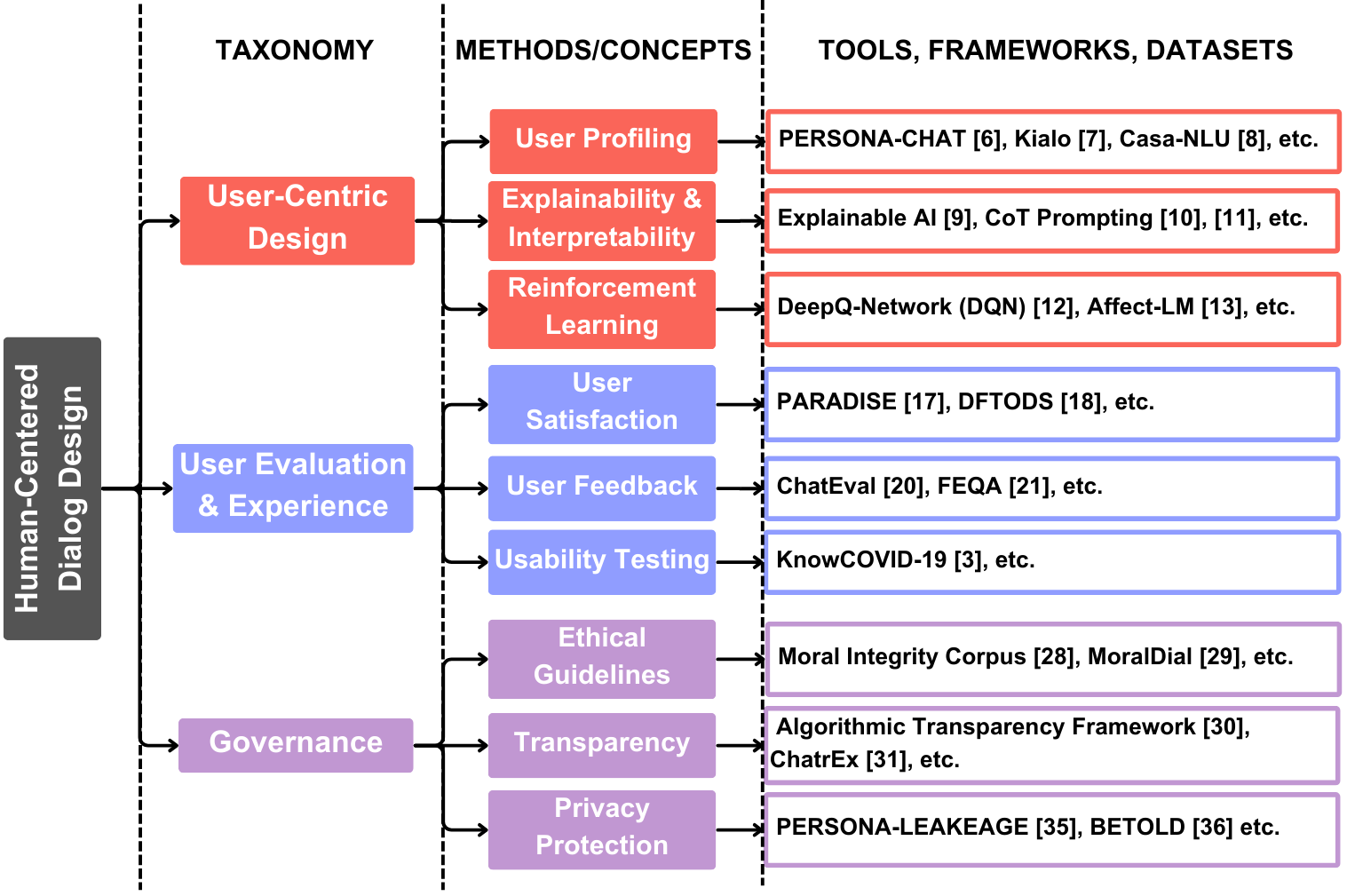}}
    \caption{Taxonomy of HCDS design: methods/concepts and tools to incorporate User-Centric Design, User Evaluation \& Experience, and Governance.}
    \label{fig:hcds_taxonomy}
\end{figure}

\subsubsection{User-Centric Design} \label{sec:ucd_approaches}
For user-centric chatbot design, it is essential to enable the chatbot to adapt and provide personalized, transparent, and user-driven interactions to enhance the overall user experience. We explore methods in user-centric design including user profiling, explainability and interpretability, and reinforcement learning (RL).

\noindent \textbf{User Profiling.} User-centric Design is implemented as the personalization of model responses by conditioning a generative dialog model on two important factors: (i) the respective user's profile, and (ii) the conversation's context history~\citep{kottur2017exploring}. Authors in~\citep{yang2021towards} break down user profile information into two categories of factual knowledge~\citep{zhang-etal-2018-personalizing} and stylistic modifiers~\citep{scialom-etal-2020-toward} to better incorporate personalization. The second factor in personalization is maintaining the context histories of the user to understand user input in relation to prior interactions~\citep{gupta-etal-2019-casa}.

\noindent \textbf{Explainability \& Interpretability.} Building trustworthy conversational agents is crucial for user-centric design, and one of the key aspects of trustworthy AI is explainability and interpretability. Incorporating explainability in chatbot responses ensures transparency and guides to detect key drivers responsible for the decisions made by the AI system, and also to assess potential levels of bias. Authors in~\citep{liao2020questioning} propose frameworks for building human-centered algorithm-driven explainable AI based on extensive reviews, study probes, and saliency techniques. In recent times, Chain-of-Thought prompting in Large Language Models (LLMs)~\citep{wei2022chain} has become a breakthrough in not just increasing interpretability, but also improving the chatbot performance as a whole~\citep{yao2023react}.

\noindent \textbf{Reinforcement Learning.} Reinforcement learning for user-centric dialog system design involves training the system to optimize responses based on feedback from domain experts or user interactions, improving overall performance and adaptability~\citep{ricciardelli2019self}. Authors in~\citep{liu2018dialogue} highlight the integration of reinforcement learning in dialog systems, using human feedback as a reward mechanism to enhance model performance. The work in~\citep{kreutzer-etal-2018-neural} shows that it is possible to train an RL model even from small amounts of fairly reliable human feedback in tasks like German-to-English language translation. Using RL for human feedback has shown success in aligning to human preferences. For instance, authors in~\citep{yu2023leveraging} improve LLMs by incorporating reinforcement learning from human feedback in the healthcare domain. 

\subsubsection{User Evaluation \& Experience}
In creating human-centered dialog systems that excel in practical utility and align with user expectations, it is imperative to integrate methods such as user satisfaction measurement, which assess system performance against user expectations, user feedback collection for direct insights, and usability testing to ensure real-world practicality.

\noindent \textbf{User Satisfaction.} User satisfaction in dialog systems, a crucial metric of system usability and effectiveness, is thoroughly examined in various studies. The work in~\citep{deriu2021survey} emphasizes measuring and modeling user satisfaction to gauge overall system performance. The approach detailed by~\citep{siro2022understanding} involves human evaluators using these systems and rating their experience, with data like task success rate and completion time being pivotal for predictive modeling and system improvements. The PARADISE framework~\citep{folstad2021investigating} offers a systematic methodology for evaluating dialog strategies through user satisfaction metrics. Moreover, authors in~\citep{park2018efficient} discuss a dialog framework for task-oriented dialog systems that focuses on efficient information structuring and system reasoning enhancements through module routers and Hierarchical Argument Structures.

\noindent \textbf{User Feedback.} User feedback, essential for evaluating system performance and user satisfaction, is gathered through surveys, interviews, and direct comments. The work in~\citep{li2021evaluate} emphasizes the importance of direct user feedback in refining dialog systems' learning processes. They focus on human-centered evaluation, prioritizing user feedback on aspects like naturalness and task completion in dialog systems. Authors in~\citep{sedoc2019chateval} use the ChatEval toolkit for both automatic and human evaluations of conversational agents, enabling systematic comparisons. The work in~\citep{durmus-etal-2020-feqa} introduces FEQA, a QA-based metric for assessing faithfulness in summaries, comparing QA model answers derived from summaries to the original source.

\noindent \textbf{Usability Testing.} Usability testing, involving real users performing tasks under observation, is key for assessing system utility. The works in~\citep{malchanau2019multimodal, vanderlyn-etal-2021-seemed} conduct usability tests using questionnaires to facilitate task completion, and using metrics such as time, quality, and flexibility to correlate system performance with usability. This method proved effective in enhancing initial application usability. Authors in~\citep{oruche2021measurement} evaluate their chatbot framework through user performance and perception, providing insights on the effectiveness and user experience of chatbot-enabled search systems versus traditional search engines.

\subsubsection{Governance}
Recent human-centered methods have been incorporated for the assurance of designing safe and responsible dialog systems such as establishing ethical guidelines, transparency, and privacy protection.

\noindent \textbf{Ethical Guidelines.} Recent studies consider establishing or adopting ethical guidelines toward safe and robust dialog system design. The works in~\citep{bang2021ethical, henderson2018ethical} discuss the control of ethical design and must focus on eliminating data management biases and fairness and accountability in dialogue conversations with users. Other works employ ethical design principles in usability studies to study the effect that dialogue conversation~\citep{wambsganss2021ethical} and language style~\citep{vanderlyn-etal-2021-seemed} have on user perception. Ethical design considerations have also sparked the initiative in building datasets and frameworks for designing safe and responsible dialog systems that address ethical issues such as social bias~\citep{zhou-etal-2022-towards-identifying}, and morality~\citep{ziems-etal-2022-moral, sun2023moraldial}.

\noindent \textbf{Transparency.} In the context of dialog system design and governance, algorithmic techniques such as explainability and interpretability have been key drivers toward dialog system transparency. Authors in~\citep{hepenstal2019algorithmic} propose the Algorithmic Transparency Framework that enables users to receive context from ``black box'' chatbot models that induce verifiable human reasoning in decision-making applications. The work in~\citep{khurana2021chatrex} proposes ChatrEx, to demonstrate how using explainable techniques in chatbot interfaces can improve transparency and trust. The work in~\citep{wu2022ai} considers increasing transparency and human-chatbot collaboration by enabling humans to have more control in inspecting, chaining, and modifying LLM prompts for improving the quality of various task outcomes. 

\noindent \textbf{Privacy Protection.} Privacy in data management and dialogue conversations is vital for ensuring governance in dialog system design. These privacy concerns have led to the investigation of potential risks such as data leakage in dialogue conversations~\citep{larson2021not} and data storage~\citep{hasal2021chatbots}. The work in~\citep{xu-etal-2020-personal} resolves such concerns through a detection scheme that prevents humans from being victims of social engineering. Authors in~\citep{terragni-etal-2022-betold} create a privacy-preserving dataset for conversational breakdown detection and propose a scheme for the detection of potential breakdowns. Other works such as in~\citep{fazzinga2022privacy} propose a dialog system architecture that preserves the privacy of users via an argumentation framework and adopts data protection regulations to limit the data processing of users' information.

\subsubsection{Open Issues \& Design Requirements}
In this section, we identify several open issues within our taxonomy and associated methods and concepts. Using Table~\ref{tab:limitations}, we summarize the issues associated with each method and concept linked to our taxonomy categories, the risks associated with them, and a potential solution for each issue in the requirements column. Following this, we elaborate on the necessary design requirements in a dialog system that unify the potential solutions from Table~\ref{tab:limitations} for building an end-to-end dialog system with distributed human-centered approaches for all stages of the development lifecycle.

\begin{table}
\centering
\scalebox{0.75}{
\begin{tabular}{|p{1.3cm}|p{2.6cm}|p{4.3cm}|p{4.3cm}|p{4.3cm}|}
\hline
& METHOD & \textbf{ISSUE} & \textbf{RISK} & \textbf{REQUIREMENT}
\\ \hline
\multirow{6}{*}{UCD} 
    & \textit{User Profiling} & Data imbalance of common user demographics. & Model can learn to discriminate based on demographics and preferences. & Proper data cleaning techniques must be used.
    \\ \cline{2-5} 
    & \textit{Explainability \& Interpretability} & ``Black box'' models make it difficult for chatbots to be transparent. & Lack of transparency can result in the chatbot misinterpreting user intent. & Model should be developed with explainability and traceability methods.
    \\ \cline{2-5} 
    & \textit{Reinforcement Learning} & Complex user feedback hinders model from fully capturing their preferences. & Develops a generalized model that overlooks user preferences. & Human-in-the-loop techniques should be incorporated in model training.
\\ \hline
\multirow{6}{*}{UE/UX} 
    & \textit{User Satisfaction} & Personalized responses leaking personal user data during conversations. & 
   Poor user experience and privacy risks deter dialog system use among users.& 
    Data collection methods must balance personalization and user privacy.
    \\ \cline{2-5}
    & \textit{User Feedback} & Recruitment bias may not represent the full target user population. & Non-diverse feedback can cause chatbot to favor one group over others. & A system must incorporate large-scale and diverse user feedback.
    \\ \cline{2-5} 
    & \textit{Usability Testing} & 
    Diverse user expressions create input ambiguity; dialog systems must adapt for a smooth experience.& 
    Over-scripted usability tests may not mirror real-world user interactions, masking spontaneous usage patterns.& 
    Develop realistic scenarios for usability testing, including feedback mechanisms for ongoing user insights.
\\ \hline
\multirow{6}{*}{Governance} 
    & \textit{Ethical Guidelines} & 
   The lack of clear AI governance ethics hinders policy adoption.& 
    Unethical chatbots can produce harmful and offensive responses to users.& 
    Must form multi-disciplinary collaboration on the ethics for HCDS design.
    \\ \cline{2-5} 
    & \textit{Data Transparency} & Companies do not always comply and follow mandates truthfully. & 
    Can cause poor personalization, data misuse, and reduced trust in HCDS. & External audits must be performed to provide an unbiased perspective.
    \\ \cline{2-5} 
    & \textit{Privacy Protection} & Leaking sensitive information on users in the training dataset. & Violation of data protection laws and data breaches. & 
   Ensure HCDS compliance with data protection laws and secure user data.
\\ \hline
\end{tabular}
}
\caption{Open Issues and potential risks of each method/concept that relate to User-Centric Design, User Evaluation \& Experience, and Governance for the development of human-centered dialog system applications. 
}
\label{tab:limitations}
\end{table}

\subsection{Design Prototype and its Applicability to Real-World Applications}
\begin{figure}
    \centering
    \centerline{\includegraphics[width=.65\textwidth]{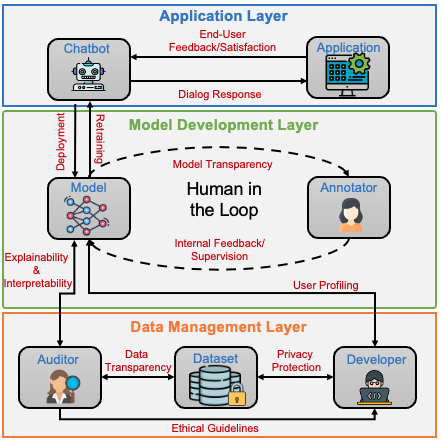}}
    \caption{Holistic multi-layered human-centered dialog system architecture.}
    \label{fig:sub-first}
\end{figure}

This section employs the identified open issues and design requirements to develop our holistic multi-layered system design. This architecture incorporates the methods and concepts of HCDS from our proposed taxonomy, as depicted in Figure~\ref{fig:sub-first}. We then demonstrate the practicality and effectiveness of this design applied on a HCDS integrated for a real-world application.

This section employs the identified open issues and design requirements to develop our holistic multi-layered system design. This architecture incorporates the methods and concepts of HCDS from our proposed taxonomy, as depicted in Figure~\ref{fig:sub-first}. We then demonstrate the practicality and effectiveness of this design applied on a HCDS integrated for a real-world application.

\subsection{Multi-layered Design for Human-Centered Dialog Systems}
\noindent \textbf{Data Management Layer}: The initial phase lays the groundwork for the entire system. Here, data is meticulously collected, adhering to strict ethical guidelines. An auditor's role is pivotal, ensuring compliance with these guidelines and the safeguarding of data privacy. Simultaneously, developers are tasked with enforcing stringent privacy protection measures within the dataset to avoid data mismanagement and leakage. This phase also encompasses meticulous cleaning of the data to prepare it for the next stages, thus setting a high-quality baseline for the model development.

\noindent \textbf{Model Development Layer}: Building on clean and ethically sourced data, the second phase involves the development and rigorous testing of the model. A distinctive feature of this stage is the integration of a human-in-the-loop technique, where internal users, annotators, or domain experts actively engage with the model to conduct interactions, testing responses, and furnishing invaluable feedback. This iterative feedback loop proves indispensable in optimizing the model's performance, efficiency and alignment with humans. Moreover, this phase also places an emphasis on model transparency, ensuring that the AI model's decision-making processes are accessible and comprehensible to stakeholders, thereby fostering trust and reliability in the system for deployment.

\noindent \textbf{Application Layer}: In the final phase of deployment, the focus shifts to user experience and evaluation. It involves the end-users who interact with the system, providing feedback based on their experience and satisfaction. This user feedback is crucial for identifying areas of improvement and for further refinement of the model. The deployment stage is not only a culmination but also a continuous process where user experience and feedback become integral for iterative development, ensuring model efficiency, user-friendly, and aligned with the evolving needs and expectations of its users.

\section{Evidence-based Recommender System}
\begin{figure}
  \centering
  \includegraphics[width=0.94\linewidth]{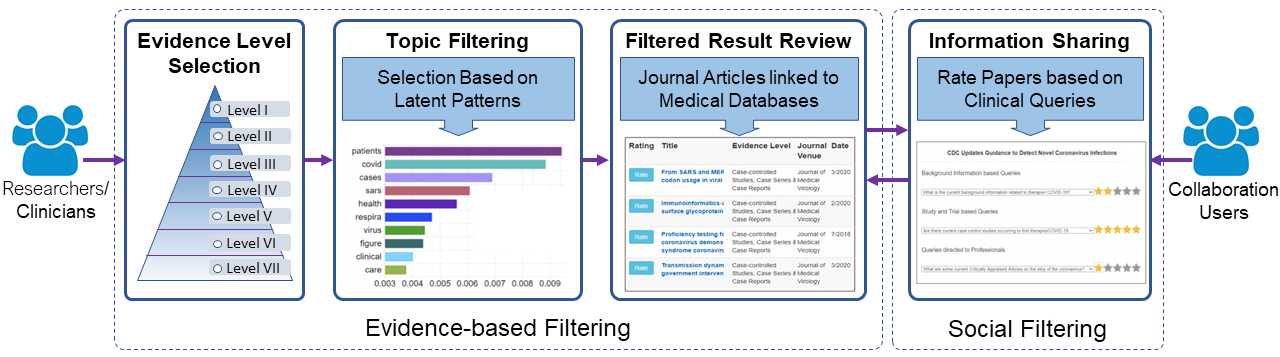}
  \caption{Augmented workflow steps using KnowCOVID-19 for medical users to perform publication analytics.}
  \label{Fig:knowcovid19-workflow}
\end{figure}

In this section, we propose an ``evidence-based'' recommender system applied to publication analytics application, namely \textit{KnowCOVID-19}, that features two recommender system modules: (i)~\textit{evidence-based filtering} that observes domain specific topics across the literature and classifies the filtered information according to a clinical category, and (ii)~\textit{social filtering} that allows diverse experts with similar objectives to collaborate via a ``social plane'' to jointly find answers to critical clinical questions to fight the pandemic. The process of augmenting medical literature search workflow for medical researchers and practitioners is shown in Figure~\ref{Fig:knowcovid19-workflow}.

\subsection{Topic Model}
Topic model refers to the practice of utilizing statistical algorithms to infer the topics from a collection of corpus  that can aid in the discovery of hidden semantic knowledge patterns or trends. Latent Dirichlet Allocation (LDA) model~\citep{blei2003latent} is the one of most popular topic models that simultaneously learns topics from corpus and topic distributions for each document. More specifically, LDA represents a topic as a multinomial distribution over the pre-defined vocabularies, and 
a document as a multinomial distribution over topics. LDA works by initially randomly assigning topics to documents, whilst simultaneously assigning words to topics. Following this, LDA utilizes inference algorithms such as variational inference~\citep{blei2003latent} and Gibbs sampling~\citep{griffiths2004finding} to infer those latent parameters. Finally, LDA learns the two distinct distributions: (i) topics distributions that are multinomial distributions over vocabularies, and (ii) document distributions that also are multinomial distributions over topics.

LDA learns the topics from corpus without any intents. In order to learn the domain-specific topics, we leveraged our DSTM~\citep{zhang2018domain} to discover the latent patterns of specific scientific topics for COVID-19. For example, it is very helpful to find relevant COVID-19 research topics based on particular drugs or genes. In the DSTM, we consider that a COVID-19 scientific paper can be decomposed into the topics in the paper, the genes explored by the authors in the paper, and the drugs used in the paper. In our DSTM, each topic is represented as a multinomial distribution over vocabularies that is same with LDA, each drug and gene are represented as multinomial distribution over topics, respectively. Finally, our DSTM learns the relationships among the research topics, drugs and genes using Gibbs sampling algorithm.

\begin{figure}
  \centering
  \includegraphics[width=0.6\linewidth]{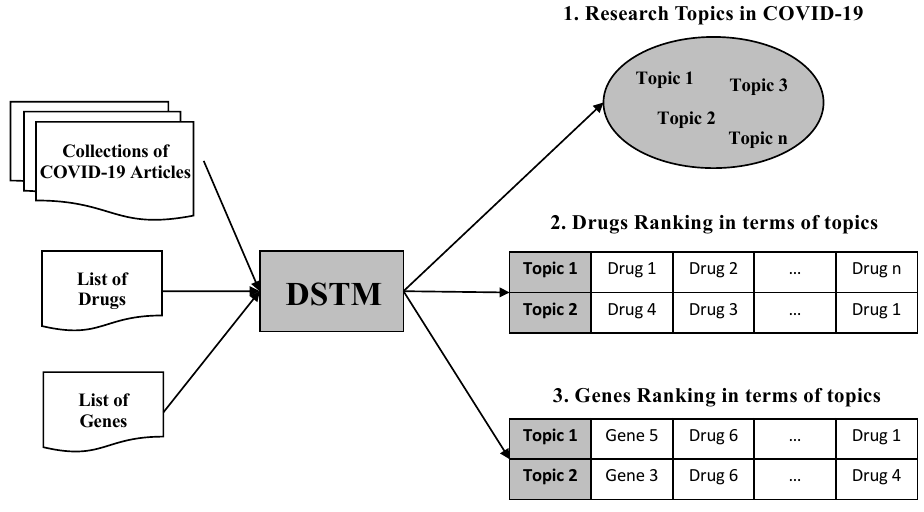}
  \caption{Domain-specific Topic Model (DSTM) works as an analysis/visualization engine to discover the relationships among research topics, drugs and genes.}
  \label{Fig:dstm-covid19}
\end{figure}

As shown in Figure~\ref{Fig:dstm-covid19}, our DSTM works as an KnowCOVID-19 engine to automatically learn the latent patterns underlying the datasets. To train a DSTM, we only need to input a collection of COVID-19 articles, a list of drugs, and a list of genes. After finishing the training phrase, the DSTM can help analyze/visualize the most popular research topics in the articles; and the DSTM will rank the most commonly investigated drugs or genes based on each topic. Our DSTM can also effectively help scientists query COVID-19 relevant drugs and genes based on their research topics, or search relevant COVID-19 topics based on specific drugs and genes.

\begin{table}
\centering
\scalebox{0.8}{
\begin{tabular}{|p{3cm}|p{5cm}|p{8cm}|}
\hline \textbf{Clinical Category} & \textbf{Level of Evidence} & \textbf{Suggested Research Design(s)} \\
\hline \hline
All Clinical Categories  & Level I & Systematic review, meta-analysis \\
\hline
Therapy & Levels I, II, [III, IV - secondary choices]  & Randomized controlled trial (RCT), meta-analysis \newline  Also: cohort study, case-control study, case series \\
\hline
Etiology & Levels I, II, III, IV, [V  - secondary choice] & Randomized controlled trial (RCT), meta-analysis, cohort study \newline Also: case-control study, case series \\
\hline
Diagnosis & Levels II, [III, IV - secondary choices] & Randomized controlled trial (RCT) \newline Also: cohort study \\
\hline
Prevention & Levels I, II, [III, IV - secondary choices] & Randomized controlled trial (RCT), meta-analysis \newline Also: prospective study, cohort study, case-control study, case series \\
\hline
Prognosis & Levels IV, [V - secondary choice] & Cohort study \newline Also: case-control study, case series \\
\hline
\end{tabular}
}
\caption{Clinical Categories and Related Levels of Evidence.}
\label{tab:clinical_categories}
\end{table}

\subsection{Category Model}
Clinical categories refer to the clinical publication type of each document. As shown in Table 1, these clinical categories referenced from~\citep{winona2021} illustrate the best study designs and respective levels they fall under. Each clinical category topic is mapped to common research designs known from the Levels of Evidence Pyramid, which effectively narrows the list of publications pertinent to data consumers' fundamental research questions. It is important to note from a clinician perspective that not every clinical query may pertain to the highest degree of evidence (i.e., systematic reviews and meta-analyses). In that case, a clinician would then follow the next highest degree of evidence that relates to their clinical query.

To handle the need of filtering papers according to clinical questions, our category model acts as an extension to the topic model. Similar to the topic model, the category model leverages the LDA for identifying latent topics, but trains over each document for the purposes of identifying its clinical topic. In this process, we collect a set of key terms from the LitCovid~\citep{litcovid2020} medical database that were trained using LDA and mapped them to their respective KnowCOVID-19 clinical categories. We also used the LDA to list the distribution of the top \textit{k} topics and its associated words within a given document. In turn, the categorization of documents can be applied by finding the maximum of the joint probability across all \textit{k} topics in a document given the clinical categories terms. In other words, a document whose topics compute the highest probability with one of the clinical categories terms will be categorized under that design study.

The limitations of using a joint probability distribution between topics and clinical terms, however, can cause unstable computation across vanishing, or near zero, probabilities. Hence, this mechanism is not effective in classifying documents under a clinical category. We address this problem by calculating the logarithmic probability of each topic in a document as well as the terms under a clinical category. In turn, the logarithm achieves better results when categorizing documents under a clinical category, and supplies for better discernment of any given article (e.g., cohort study vs systematic review). This nature of category models presents a way to manage queries over a large corpus of information, making the high quality information more easily accessible in a user-friendly and practical manner.

\section{Utility Measurement Framework}
\begin{figure}[t]
    \centering
    \centerline{\includegraphics[width=0.85\linewidth]{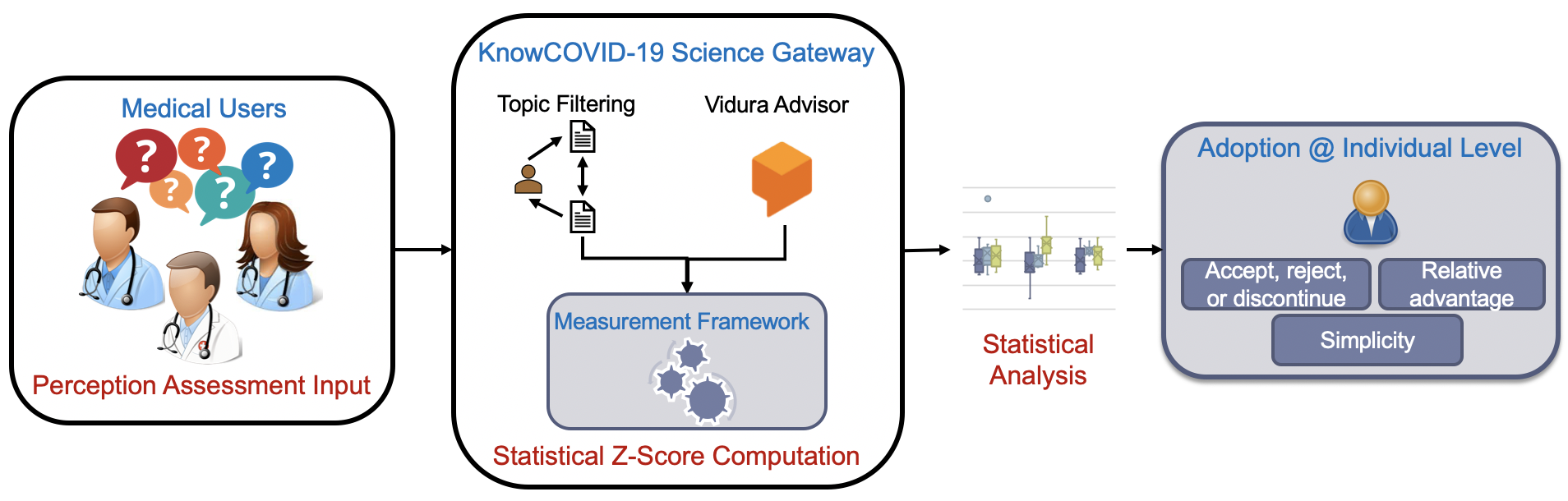}}
    \caption{Steps involved in the utility measurement framework when applied on the KnowCOVID-19 science gateway with Vidura Advisor to assess ``Diffusion of Innovations'' at the individual level.}
    \label{fig:meaurement_arch}
\end{figure}

In this section, we present our utility measurement framework based on the feedback from our perception assessment study that is utilized on top of the KnowCOVID-19 science gateway and the Vidura Advisor for individual-level adoption. As shown in Figure~\ref{fig:meaurement_arch}, the utility measurement framework implementation involves various steps that use medical user engagement over the KnowCOVID-19 with Vidura Advisor capabilities as input to calculate a z-score for a set of quantitative metrics using statistical techniques. Further analysis of these individual metrics are performed using statistical inferencing techniques such as MANOVA and Chi-square on user performance and perception to compare against applications such as Google Scholar for widespread adoption over clinical literature search tasks. In addition, we detail our KnowCOVID-19 science gateway with Vidura Advisor capabilities that are realized through software components to support our utility measurement framework implementation.

\subsection{Utility Performance Metrics}
\begin{figure}[b]
    \centering
    \centerline{\includegraphics[width=0.65\linewidth]{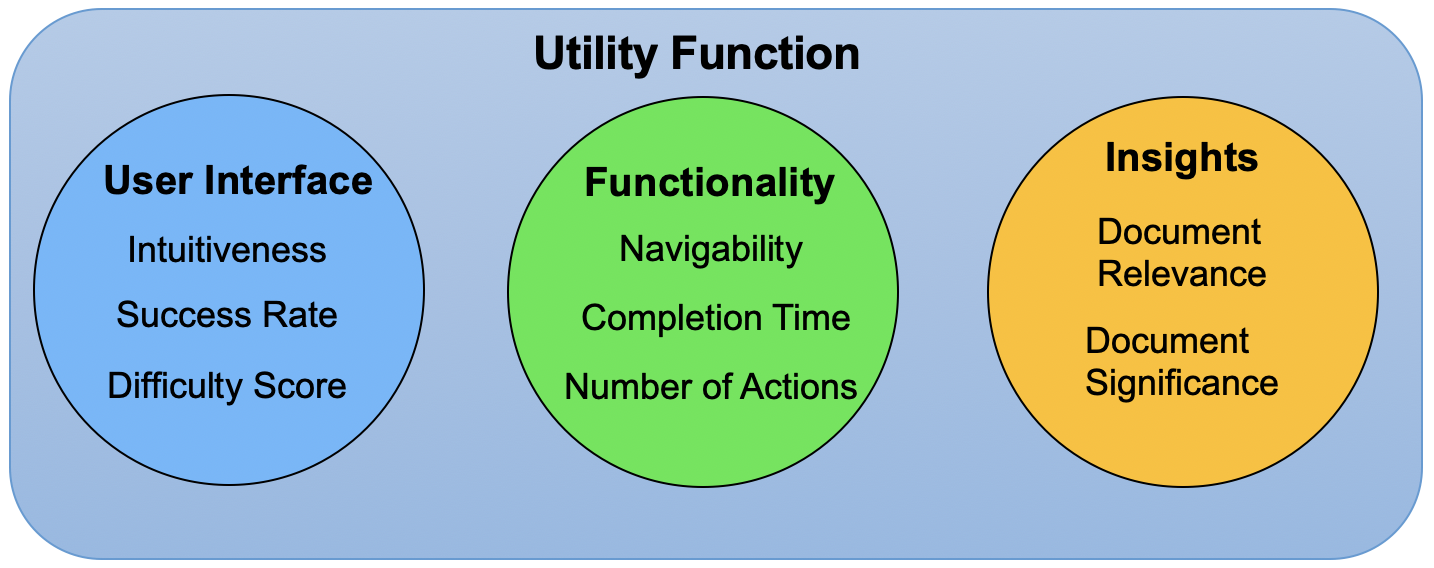}}
    \caption{Utility function obtained by combining all the quantitative metrics within each utility component of the application.}
    \label{fig:utility-diagram}
\end{figure}

Our utility measurement framework is a combined function of three major aspects in the application development: user interface, functionality, and insights. Figure~\ref{fig:utility-diagram} illustrates how each utility component is composed of quantitative metrics that we define to assess the combined utility function. Table~\ref{tab:tab1} describes the metrics used for our utility measurement framework to compute a score on application performance. Each of these aspects is part of the overall process that determines the utility of the science gateway application. While all aspects of the utility measurement framework can be analyzed separately, each component is critically important in evaluating the utility of the application. Herein, we define each of these aspects that together determine the usefulness of the application. 

\subsubsection{User Interface} 
Making an application feasible for user adoption relies on the ease of use of the application relative to its underlying purpose or intention. Hence, user performance depends on a combination of prior or domain-specific knowledge with the application, and with the science gateway application capabilities. We define \textit{user interface} as the ability for an application to be usable and efficient from a science gateway design perspective with the following components:
\begin{itemize}
    \item \textit{Intuitiveness}: It measures the ease of use of the web application. This is calculated by dividing the overall time it takes over the number of actions performed on one task. 
    \item \textit{Success Rate}: This refers to the user's ability to complete a given task. We simply measure the success rate via binary indication (Y = 1, N = 0) of whether the user successfully completes the task at hand.
    \item \textit{Difficulty Score}: This is a measurement of the user satisfaction based on how difficult a task was to perform. While it captures subjective user experience, we can quantify this metric by using a 5-point Likert scale~\citep{joshi2015likert}.
\end{itemize}

\subsubsection{Functionality} 
As the application has the necessary software components for providing user oriented features, it is important that the functions of the application work well to meet the users' task goals. In other words, the functions should enable the medical users to perform a specific action that aids in their literature search workflow process. Hence, the utility measurement framework details \textit{functionality} as the ability for the science gateway components to properly function for a user on a given task with the following components:
\begin{itemize}
    \item \textit{Navigability}: It is the path taken from a start task to end task while operating a particular functionality. The score is normalized between 0 and 1 by calculating the ratio of the shortest path over the total path a medical user takes on a given task while using particular software functions.  
    \item \textit{Completion Time}: This is the duration (in seconds) of a participant completing a task while operating a particular functionality. We simply calculate this metric by subtracting the recorded end time from the start time of a given task while using particular software functions. 
    \item \textit{Number of Actions}: This is the number of events and interactions initiated by a user while operating a particular functionality. We define actions over a given task $A_{T} = \sum{a} $, where $a$ is the set of valid actions on the website $(a_{1}, a_{2}, ..., a_{n})$. These actions relate to use of particular software functions that include clickable links, completed search queries, switching between tabs, and enabling/disabling the chatbot interface.
\end{itemize}

\subsubsection{Insights} 
The information the user receives from the application with or without the conversational agent assistance is crucial for furthering their research objectives. The results in terms of the literature retrieved must be accurate and reliable for knowledge discovery. This information should also be used for identifying the quality of evidence that relates to their clinical queries. We define \textit{insights} as the relevance and importance of the information retrieved when performing a specified task on an application with the following components: 
\begin{itemize}
    \item \textit{Document Relevance}: This denotes how well a retrieved document (or a set of documents) meets the information needs of the user. The relevance of a document is calculated by dividing the relevance score of each document by the total number of documents used to finish a task.
    \item \textit{Document Significance}: Document significance utilizes the intuitiveness metric to calculate each document retrieved in a given task. The final score is the summation of all intuitiveness scores on each individual document retrieved and then averaged across all documents. This helps to assess the time it takes to find a relevant document in a result set. 
\end{itemize}

\renewcommand{\arraystretch}{2}
\begin{table}
    \centering
    \scalebox{0.8}{
    \begin{tabular}{|p{5cm}|p{5cm}|l|l|}
    \hline
         \multicolumn{1}{|l|}{\textbf{Metric}} & \multicolumn{1}{|l|}{\textbf{Definition}} & \multicolumn{1}{|l|}{\textbf{Formula}} & \multicolumn{1}{|l|}{\textbf{Units}} \\ \hline
         Completion Time & Total number of seconds to complete a task & \multicolumn{1}{|c|}{–} & seconds ($s$) \\ \hline
         Success Rate & Measures the successful completion rate of a task & \multicolumn{1}{|c|}{–} & 1 = Y, 0 = N \\ \hline
         Number of Actions & Number of events initiated by user input & $A_{T} = \sum{a}  \epsilon  (a_{1}, a_{2}, ..., a_{n})$ & \multicolumn{1}{|c|}{–} \\ \hline
         Navigability~\citep{chen2011facilitating, zhang2004web} & Path taken from start of task to end of task (normalized between 0 and 1) & $N_{T} = \frac{Min.path count}{Cur.path count}$ & \multicolumn{1}{|c|}{–} \\ \hline
         Intuitiveness~\citep{islam2015exploring, serge2015make} & Ease of website use / interaction & $I_{T} = \frac{COMP-TIME(T_{i})}{NUM-ACTIONS(T_{i})}$ & \multicolumn{1}{|c|}{$\frac{s}{A}$} \\ \hline
         Document Relevance & Average relevance score of all retrieved documents & $R_{T} = \frac{\sum_{i=1}^{n}{R(D_{i}, Q)} }{|D|}$ & \multicolumn{1}{|c|}{–} \\ \hline
         Document Significance & Average intuitiveness score across all retrieved documents & $ S_{T} = \frac{\sum_{i=1}^{n}{I_{T}(D_{i})} }{|D|}$ & \multicolumn{1}{|c|}{–} \\ \hline
         Difficulty Score~\citep{joshi2015likert} & The task difficulty on a 5-point scale (1 = very easy, 5 = very difficult) & \multicolumn{1}{|c|}{–} & Likert Scale \\ \hline
    \end{tabular}
    }
    \caption{Metric definitions used in the utility measurement framework that cover user interface, functionality, and insights in user tasks.}
    \label{tab:tab1}
\end{table}

\section{Vidura Advisor Design Framework}
In this section, we propose a novel Vidura Advisor Design Framework (VADF) to develop dialog system designs for information retrieval (IR) and question-answering (QA) tasks, while enabling the quantification of system utility based on human performance in diverse application environments. We adopt a socio-technical approach in our framework for designing dialog systems by utilizing domain expert feedback, which features a sparse retriever for enabling accurate responses in QA settings using linear interpolation smoothing. In the following, we detail the various components for building a holistic multi-layered dialog design with human-centered techniques.

\subsection{Chatbot Dialog Design Requirements}
In this section, we discuss the challenges and design requirements (as shown in  Table~\ref{tab:design_requirements}) for a chatbot dialog design based on user feedback from a pilot study~\citep{oruche2021measurement} on KnowCOVID-19, an exemplar science gateway on COVID-19 publication analytics. Herein, we gather the impressions of 8 medical users (i.e., clinicians, researchers) and detail the set of common issues that the participants faced when using the chatbot dialog on the science gateway. Following this, we outline the design requirements for our VADF that addresses the challenges in adoption aligned with the DOI theory.

\begin{table}[ht]
\centering
\scalebox{0.8}{
\begin{tabular}{|p{3cm}|p{6.75cm}|p{6.75cm}|}
\hline
\textbf{Challenges} & \textbf{Chatbot Dialog Issue} & \textbf{Design Requirement(s)} \\ 
\hline
\hline
Dialog Personalization &
Complexity of domain-specific application makes it unintuitive for new users and hinders dialog personalization. &
(1) Chatbot dialogs must perform an analysis based on users' specific interests/needs to augment their workflow in domain-specific applications. 
(2) Chatbot dialogs should increase human-likeness by providing responses to users that are polite, professional, and empathetic. 
\\ 
\hline
In-depth Knowledge Discovery & 
Insufficient information for knowledge discovery based on user intents results in the dissatisfaction of the user and low utility of the chatbot. &  
(1) Design of chatbots must handle complex and domain-specific research questions and provide information that guides users towards knowledge discovery. 
(2) Dialog designs must not be static, and therefore, should update its domain knowledge based on changes in the real world.
\\ 
\hline
Wide-ranging Chatbot Responses & 
Inability to comprehend domain-user intentions and respond with correct terminology makes the chatbot ineffective for knowledge-intensive tasks. &  
(1) Dialog designs must be trained to understand users' intention by discerning between general or scientific-related questions.
\\
\hline
\end{tabular}
}
\caption{The set of chatbot dialog challenges and design requirements obtained from user feedback in a pilot study~\citep{oruche2021measurement}.}
\label{tab:design_requirements}
\end{table}

\subsubsection{Dialog Personalization}
Users of interactive interfaces of complex data systems have varying needs, and demand a personalization of the functions accessible to them. Due to the complexity of interactive interfaces on domain-specific applications such as science gateways, however, certain functions on the application may not be intuitive. For example, medical users in our COVID-19 publication analytics science gateway (KnowCOVID-19) pilot study, often expressed the need to have personalized capabilities with the chatbot dialog such as tailored responses based on their domain proficiency in order to perform effective literature search. This QA chatbot dialog was based on predefined responses and could not generate personalized responses that would uniquely assist them in their literature search methods, making the application difficult to use.

To avoid this issue, a chatbot dialog must provide timely and personalized responses based on interests/needs of domain users on a given application. In cases where conventional and time-intensive literature search methods create a huge workflow bottleneck in performing knowledge discovery, chatbot dialog designs must alleviate this constraint by performing an analysis over a literature corpus and present a set of personalized results that uniquely addresses a user's research objective or interest. In addition, previous studies have suggested that designing human-like conversational features can improve adoption aspects such as satisfaction and other users' experience factors~\citep{xuetao2009impact, skjuve2019help}. In light of these works, such designs of text-based dialogs such as chatbot must include responses that closely mimic human-to-human interaction such as greetings and follow-up questions in a professional manner.

\subsubsection{In-depth Knowledge Discovery}
In task-oriented applications, chatbot dialog agents are designed to aid users in completing their request. One major challenge among chatbot dialog responses is providing sufficient information that satisfies a domain user's request. Dialog agents can fail due to the functions that over- or under-provision information, leading domain users to feel dissatisfied and discouraged. This issue was manifested among medical users in the KnowCOVID-19 pilot study, when the chatbot dialog had insufficient search capabilities that hindered the participants' ability for performing in-depth knowledge discovery tasks in the form of information retrieval. This functionality in turn did not motivate the medical users to seek out asking the chatbot on specific clinical tasks that involved literature research for in-depth knowledge discovery. 

To alleviate this issue, chatbot dialog designs must handle the complexity of domain-specific questions by leveraging ML techniques while training over a large literature corpus with a database of scientific terms--particularly those that are commonly used in the target domain--to generate relevant responses. Furthermore, since complex research queries are generally considered to be open-ended, it is important to consider generating a candidate set of information in the form of articles that converge around the same topic. Besides collecting large amounts of literature and terms for the purpose of generating relevant responses for the users, staying up-to-date with the latest information is crucial to the development of chatbot dialog systems. Thus, it is also important to design a pipeline which integrates a chatbot that continuously collects and re-trains over new and obscure scientific information from disparate sources. A continuous integration and delivery system must be developed and deployed when harnessing the latest batch of text information.

\subsubsection{Wide-ranging Chatbot Responses}
Due to the high-variability of terminology and objectives among diverse participants, there emerges a design challenge in the chatbot dialog to respond to a wide-range of query intentions. These challenges are critical when user queries are too complex due to domain vocabulary. As an example, the chatbot dialog agent in our KnowCOVID-19 pilot study, failed to respond to complex clinical questions that gave medical users further insight to improve their clinical workflow. As previously mentioned, the chatbot was trained over general questions about the science gateway and instructions for how to use its application functions. Due to the insufficient chatbot design to handle domain-specific query topics with high variability, it was not possible to provide a satisfactory response to clinically-related questions. 

As researchers are continuously exploring new ideas related to emerging issues in scientific areas such as COVID-19 pandemic response, their intentions for which type of information they seek should be understood. While chatbot dialog agents are designed to provide guidance for solving knowledge discovery tasks, it is crucial to understand domain users' purposeful intentions to handle their particular requests. Specifically, the chatbot must be effective in deciding whether to inform users on general or widely studied knowledge in the field, or to provide suggestions on new knowledge through obscure studies and unverified knowledge. Such a pipeline should handle a set of questions from the user and discern whether it is informative or scientific. 

\subsection{Method for Question-Answering and Information Retrieval}
\begin{figure}[ht!]
    \centering
    \centerline{\includegraphics[width=.80\linewidth]{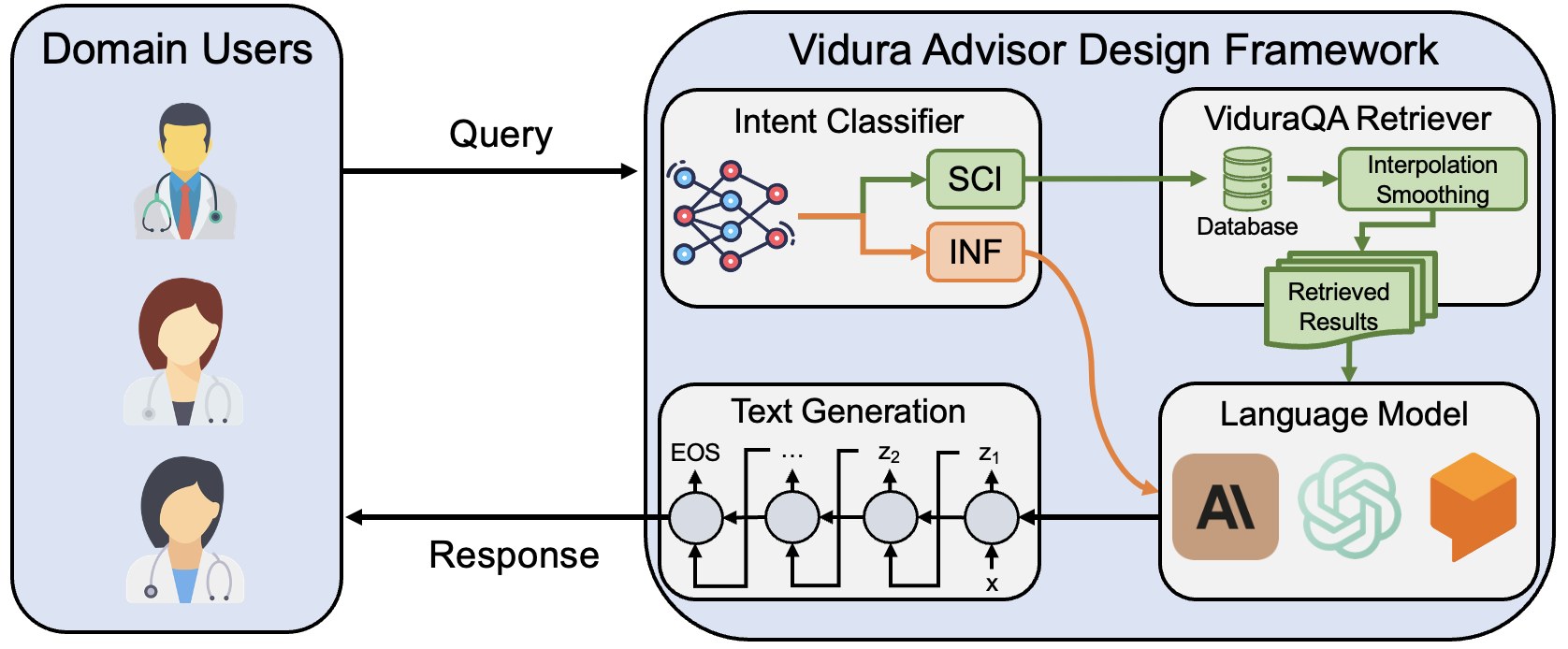}}
    \caption{The Vidura Advisor Design Framework architecture.}
    \label{fig:vadf_arch}
\end{figure}

In this section, we take the expert feedback from our pilot study to develop the \textit{Vidura Advisor Design Framework (VADF)} that improves human performance on knowledge discovery tasks over data archives. Figure~\ref{fig:vadf_arch} shows the end-to-end QA process between the domain user and chatbot dialog for pertinent response outputs. VADF discerns between multiple user intents such as scientific (SCI) and informative (INF) queries and generates a response with candidate publication archives and/or text generated from the language model. In the following, we detail the components of the VADF including the query intent classifier, ViduraQA retriever, and language model for text generation.

\subsubsection{Query Intent Classifier}
The query intent classifier shown in Figure~\ref{fig:vadf_arch} is a natural language understanding (NLU) module that discerns between user intents (i.e., queries) using a classification scheme. The goal of the NLU module within our VADF design process is to map the type of question a user is asking to enable the chatbot to provide more pertinent responses.

We build a dataset to allow our NLU to handle a diverse set of query intents in domain specific application settings. Specifically, we build our dataset around five major intent classes: \textit{informative}, \textit{scientific}, \textit{application-specific}, \textit{application-resource}, as well as \textit{chit-chat} (e.g., greetings). An informative intent is a query that seeks known factual information about emerging topics such as the COVID-19 pandemic response. An example of an informative COVID-19 related question could include –~\textit{What are the origin and reason for the name of coronavirus disease 2019?} A scientific intent is a question type that yields on-going research findings from one or multiple publications on that topic. An example of a scientific COVID-19 query may include –~\textit{What is the efficacy of lopinavir in COVID-19 treatment?} Application-specific and resource intents relate to questions about the application such as website navigation and tools/methodologies to assist domain users, respectively.

We construct our multi-class dataset by collecting a set of informative/scientific questions from the COVID Question-Answering (COVID-QA) Dataset~\citep{moller2020covidqa} and a set of chit-chat questions from the ChatterBot Language Training Corpus~\citep{chatterbot}. A total of 867 questions were collected from both datasets. The dataset was split 80/20 in terms of 80\% of samples (650 sample questions) in the train set and 20\% of samples (217 sample questions) in the test set. We evaluated our NLU model by leveraging a pre-trained BERT model~\citep{devlin-etal-2019-bert} for intent classification. The BERT model was trained over 10 epochs using the AdamW optimizer and learning rate of $\mathrm{5e-5}$. The results report a 92\% accuracy (with a standard deviation of $\mathrm{\pm} 0.01 $) averaged over five runs with different seeds.

\subsubsection{Question-Answering for Information Retrieval}
We propose a technique viz., ViduraQA retriever to apply linear interpolation smoothing for information retrieval tasks. From a user perspective, scientific queries typically are represented as complex research questions on emerging topics and are prevalent in scientific literature. In the context of topics such as COVID-19, a scientific question could include e.g., \textit{What is the in vitro comparison of antiviral activity of Chloroquine (CQ) and Hydroxychloroquine (HCQ) against COVID-19?} In the following, we describe the process of the smoothing technique motivated by~\citep{jelinek1980interpolated} for retrieving relevant articles according to users' queries.
 
Formally, we define $D = \{d_1, ..., d_n\}$ and $Q = \{q_1, ..., q_m\}$ as the set of collected documents and queries, respectively. Each document $d$ in the literature corpus has a length of $N_d$ total tokens, and can be represented as a word occurrence using the bag-of-words technique. Based on this representation, each document is constructed as a unigram language model by calculating the probability distribution of terms within a document that is independent from other terms. The aim for information retrieval is to find the probability of generating a query $q \in Q$ given a document $d$, which can be denoted as $P(q|d)$. The estimation of $P(q|d)$ can be computed as follows:

\begin{align*}
    P(q|d) = \prod^{N_q}_{i=0} P(q_i|d) = \prod^{N_q}_{i=0} \frac{tf_{q_i, d}}{N_d},
\end{align*}

\textcolor{black}{where, $tf_{q_i, d}$ is the term frequency of the $i^{th}$ query term in document $d$ obtained from the bag-of-words representation, $N_d$ is the length of the document, and $N_q$ is the length of the query.} A common challenge in the above equation occurs when a given set of query terms are not present in a given document. This in turn creates a zero probability of a query success. \textcolor{black}{To alleviate this issue, we apply linear interpolation smoothing, inspired by the work in~\citep{jelinek1980interpolated}, to calculate both the probability of a word in a given document and the corpus.} Linear interpolation smoothing is a technique that mitigates the zero probability issue by building a language model for the whole corpus. Given a corpus $C$ as a collection of documents, we calculate the probability of a query word with respect the corpus as $P(q|C)$. Thus, the calculation of $P(q|d)$ is computed as follows:

\begin{align*}
    P(q|d) = \prod^{N_q}_{i=0} \Biggl[\alpha P(q_i|d) + (1 - \alpha) P(q_i|C) \Biggr] \nonumber \\
    = \prod^{N_q}_{i=0} \Biggl[\alpha \frac{tf_{q_i, d}}{N_d} + (1 - \alpha) \frac{tf_{q_i, C}}{N_C} \Biggr]
\end{align*}

\textcolor{black}{where, $tf_{q_i, C}$ is the term frequency of the $i^{th}$ query in the corpus, $N_C$ is the total number of tokens in the corpus, and $\alpha$ is a hyperparameter term.} This in turn makes the information retrieval technique more robust when handling query terms that are not present within a given document. Hence, this ViduraQA retriever can improve the information retrieval performance of scientific literature documents.

\subsubsection{Language Modeling for Text Generation}
As indicated in Figure~\ref{fig:vadf_arch}, the VADF can incorporate various large language models for text generation such as ChatGPT~\citep{chatGPT}, Claude~\citep{claude}, as well as small language models. \textcolor{black}{In our usability study, we integrate Google Dialogflow~\citep{sabharwal2020introduction}, which is a conversational intelligence service that uses NLP techniques to perform question-answering over user queries.} It features four main attributes: \textit{intents}, \textit{entities}, \textit{actions \& parameters}, and \textit{fulfillments}. Intents aim to identify the type of query provided by the user, in which variations of these questions are trained to provide one or more predefined responses. Entities create a key-value pair between a word and its corresponding value based on similarity. Actions \& parameters are used to filter intents for generating a query format using important query terms. Fulfillments are dynamic and application-specific responses to user queries through API calls.
 
We trained Google Dialogflow over a set of questions from the COVID-QA dataset to enable responses for informative questions. For increasing human-likeness of our VADF, Google Dialogflow enables a built-in ``small talk'' feature that initiates conversations with greetings and provides fallback responses to unrecognizable utterances. We further enhance the robustness of the small talk feature by training it over the ChatterBot Language Training Corpus. Google Dialogflow is trained on various intent scenarios to match the users' inputs provided by a rule-based grammar approach capable of restructuring, then categorizing syntactic structure of a sentence or query, while using ML matching algorithms for pertinent responses. These intended outcomes in the from the response generation module include answers to general questions on emerging topics such as COVID-19 e.g., \textit{Define the Levels of Evidence Pyramid.} or \textit{In what city did SARS-COV-2 originate?} This enables VADF to effectively respond to users' queries regarding general information on pandemic related topics and the domain-specific science gateway.

\subsubsection{Measuring Application Utility}
\begin{figure}
    \centering
    \centerline{\includegraphics[width=0.80\linewidth]{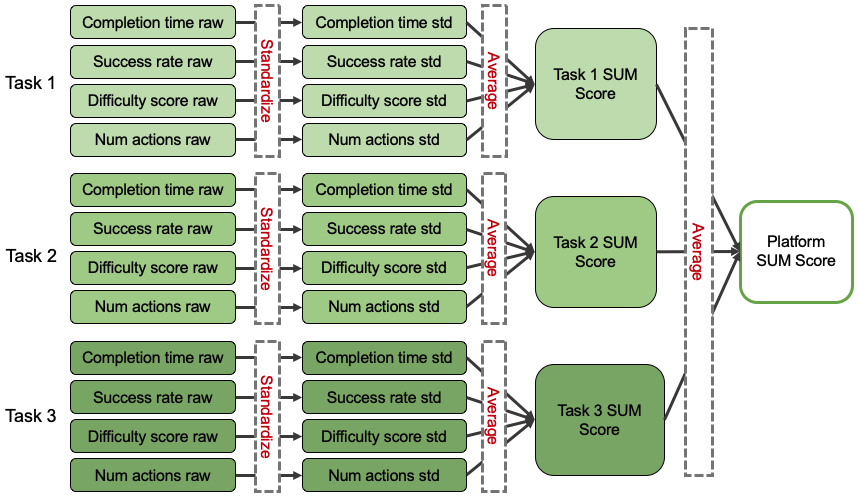}}
    \caption{Single usability measurement framework to calculate $z$-scores of a given application.} 
    \label{fig:sum_framework}
\end{figure}

Measuring the overall usefulness of chatbot dialog designs for science gateway applications is crucial in understanding human performance, and consequently, the diffusion of these technologies among scientific communities. In this section, we adopt a utility measurement methodology that leverages a set of application usability metrics to calculate a single utility score using the Single Usability Metric (SUM) framework~\citep{sauro2005method}. Figure~\ref{fig:sum_framework} shows the end-to-end process of the SUM framework from raw usability metric scores to task and application scores. In the following, we detail the calculation of the SUM framework applied on applications in diverse environments assisted by the VADF and also formally define the metrics for application utility.

\subsubsection{Utility Measurement for Human Performance} 
The SUM framework examines a set of usability metrics that are mapped to effectiveness, efficiency, and satisfaction. SUM's four major components (time on task, number of errors, completion success, and average satisfaction) have been found to be moderately and significantly correlated across almost 3000 observations, making it a powerful summative tool for reporting these measures in an easy to understand score~\citep{sauro2005using}. These metrics can be represented as either discrete or continuous. In terms of usability studies, each metric is collected in its raw form and converted, or \textit{standardized}, through a $z$-score calculation. The calculation of $z$-scores (or normal deviation) pertains to how much a data point deviates from the mean or a specification point. The conversion of these scores allows for quantitative comparisons of application utility between product versions. $z$-scores can be calculated as:

\begin{equation*}
    z_{m} = \frac{x_{m} - \bar{x}_{m}}{\sigma_{m}},
    \label{eq7}
\end{equation*}

where $x_{m}$ is the mean value of a given quantitative metric $m$ collected from an application, $\bar{x}_{m}$ is the specification limit of a given metric $m$, and $\sigma_m$ is the standard deviation of the metric $m$.

Based on the framework in Figure~\ref{fig:sum_framework}, we create three tasks scenarios for our proposed study with domain users where their performance on those tasks are recorded. These scores get standardized through a $z$-score calculation and converted to percentage based scores through a $z$-score table look-up, where all metrics can be averaged for a given task on the product or application. As a result, the SUM tasks scores can then be averaged to calculate the overall product/application score, or the Platform SUM Score.

\subsubsection{Usability Metrics for Measuring Application Utility}
In the context of usability studies, the measurements of application utility, standardized by the International Organization for Standardization (ISO), include effectiveness, efficiency, and satisfaction~\citep{frokjaer2000measuring, jeng2005usability}. The usability standards have been adopted to develop benchmark frameworks such as the system usability scale (SUS)~\citep{brooke1996sus} and SUM. In the following, we provide formal definitions for each metric: \textit{Success Rate}, \textit{Completion Time}, \textit{Difficulty Score}, and \textit{Number of Actions}.
 
\begin{itemize}
    \item \textbf{Success Rate}: This refers to the user's ability to complete a given task. We simply measure the success rate via binary indication $(Y = 1, N = 0)$ of whether the user successfully completes the task at hand.
    \item \textbf{Completion Time}: This is the duration (in seconds) of a participant completing a task. We simply calculate this metric by subtracting the recorded end time from the start time of a given task. The specification limit for this measure is calculated by adapting Sauro’s and Kinlund's bootstrapping method~\citep{sauro2005howlong}.
    \item \textbf{Difficulty Score}: While previous studies have utilized SUM to measure satisfaction~\citep{sauro2005using}, we utilize this as a measure of difficulty on a task-by-task basis. We quantify difficulty by using an 8-point scale (rated from 1 to 5 at every 0.5 decimal point) that is reverse-coded when calculating the SUM score, with specification limit of 4.
    \item \textbf{Number of Actions}: This is the number of events and interactions initiated by a user on an application. We define actions over a given task $A_{T} = \sum{a} $, where $a$ is the set of valid actions on a platform as given by $(a_{1}, a_{2}, ..., a_{n})$. These actions include clickable links, completed search queries, switching between tabs, and enabling/disabling the chatbot interface. The specification limit for this measure is calculated by adapting Sauro and Kinlund's bootstrapping method~\citep{sauro2005howlong}.
\end{itemize}

\subsection{Implementation of VADF in KnowCOVID-19}
In this section, we detail the process of integrating the VADF on applications in diverse environments. Herein, we show how such applications (e.g., science gateways) with CI/CD pipeline for continuously ingesting data archives such as publications can enable a chatbot agent using the VADF for in-depth knowledge discovery for domain users. We then demonstrate our approach on an exemplar publication analytics science gateway viz., KnowCOVID-19~\citep{oruche2021evidence}, and detail the website functionality that improves medical user performance on knowledge discovery tasks.

\begin{figure}
    \centering
    \centerline{\includegraphics[width=0.80\linewidth]{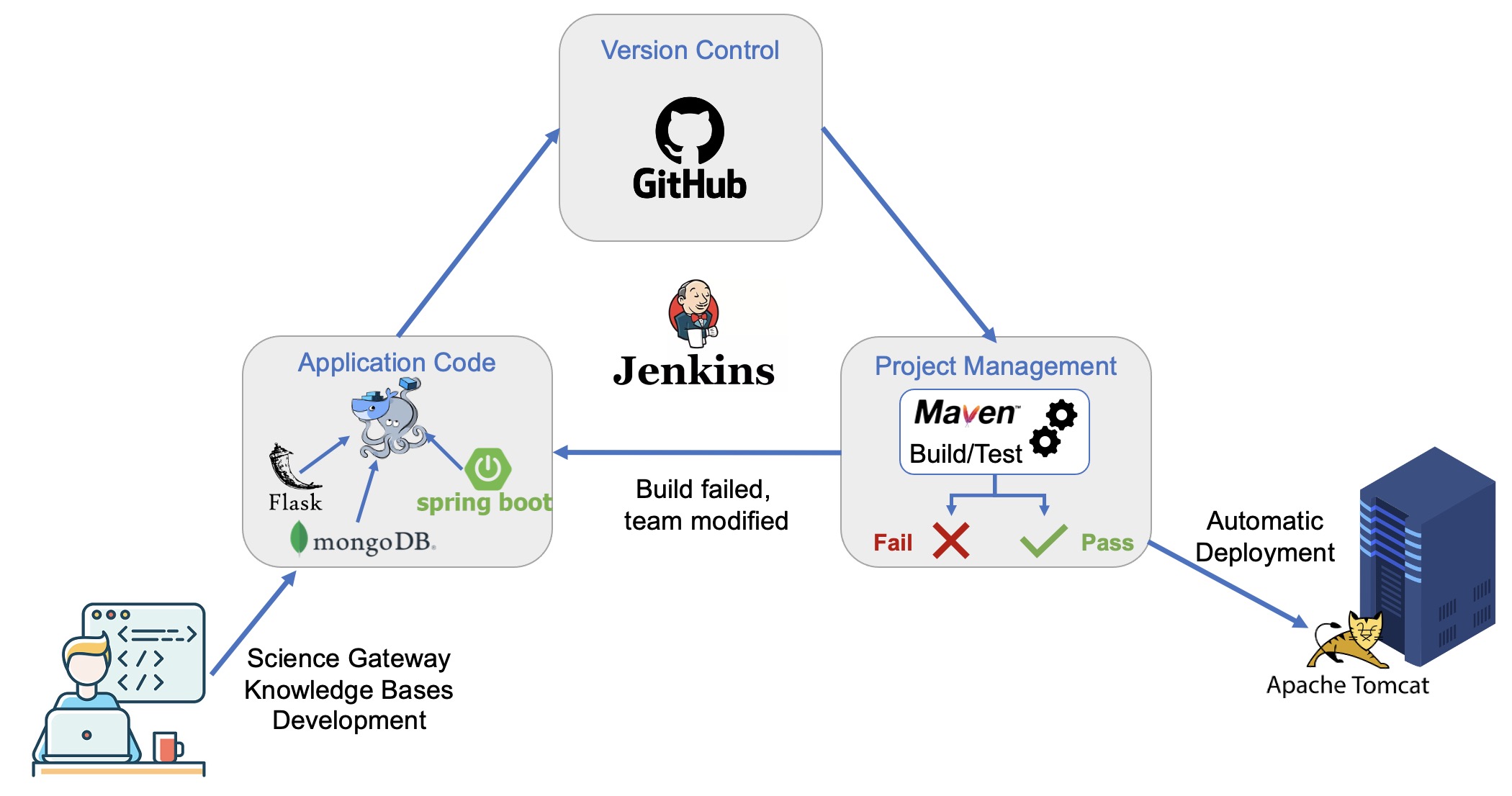}}
    \caption{Jenkins CI/CD architecture over KnowCOVID-19 science gateway for automated deployment and safely ingesting new literature archives. 
    } 
    \label{fig:jenkins_arch}
\end{figure}

\subsubsection{Data Pipeline and Orchestration}
Facilitating a chatbot dialog design framework such as our VADF on applications in diverse environments requires the continuous collection and processing of data archives in a timely manner. The VADF supports the continuous ingestion of various data archives such as publications, domain-specific QA forums, as well as application code templates for scientific simulations. This is done by using web APIs (e.g., PubMed in the context of medical literature search) or web-crawling tools (e.g., Selenium) over data archives distributed across the web and stored in a cloud server database. Then, we implement a background scheduler that routinely collects new documents at 24 hour intervals. Depending on the application and downstream task of the chatbot agent, pre-processing steps of these collected data archives can include but are not limited to: removing punctuation/URLs/stop words, lowering, tokenization, and word stemming.

As shown in Figure~\ref{fig:vadf_arch}, the intent classifier is trained over domain user intents collected from public or private datasets via ML algorithms such as Support Vector Machines and Decision Trees, as well as DL algorithms such as DNNs and transformer models such as BERT~\citep{devlin-etal-2019-bert}. Depending on the user intent, a generated response can provide either informative information about the scientific application/domain, or scientific information using the ViduraQA retriever. The ViduraQA retriever uses the stored data archives from the database and retrieves the most relevant information based on the user intent. A (pre-trained) language model is utilized on top of the ViduraQA retriever to provide scientific responses to the user. With the rise of transformer-based language models, the VADF can support such popular language models including ChatGPT~\citep{chatGPT}, Claude~\citep{claude}, and Google Dialogflow~\citep{sabharwal2020introduction}. These models can be fine-tuned over a specific application to provide pertinent responses to users, while performing in-depth knowledge discovery.

In addition, the VADF can support applications with CI/CD processes for automated deployment. In our use case, we utilize the Jenkins~\citep{Jenkins} software toolkit, the leading open source automation server for adopting CI/CD. In this process, we use Jenkins to combine both the code and remote service to run the website, as shown in Figure~\ref{fig:jenkins_arch}. As the target scientific application and its support features are updated onto a version control application (i.e., GitHub), the Jenkins program will detect the new version code and build a new version code automatically. In this process, if the building result is successful, the code for running the remote service will be updated. On the contrary, if the building fails, it will report errors which can help in debugging. After this step, the online website automatically updates according to the new version code. This orchestration of automatically building and deploying software presents an intuitive and time-saving process in providing medical users faster functionality inputs for knowledge discovery.

\begin{figure}
  \centering
  \includegraphics[width=0.80\linewidth]{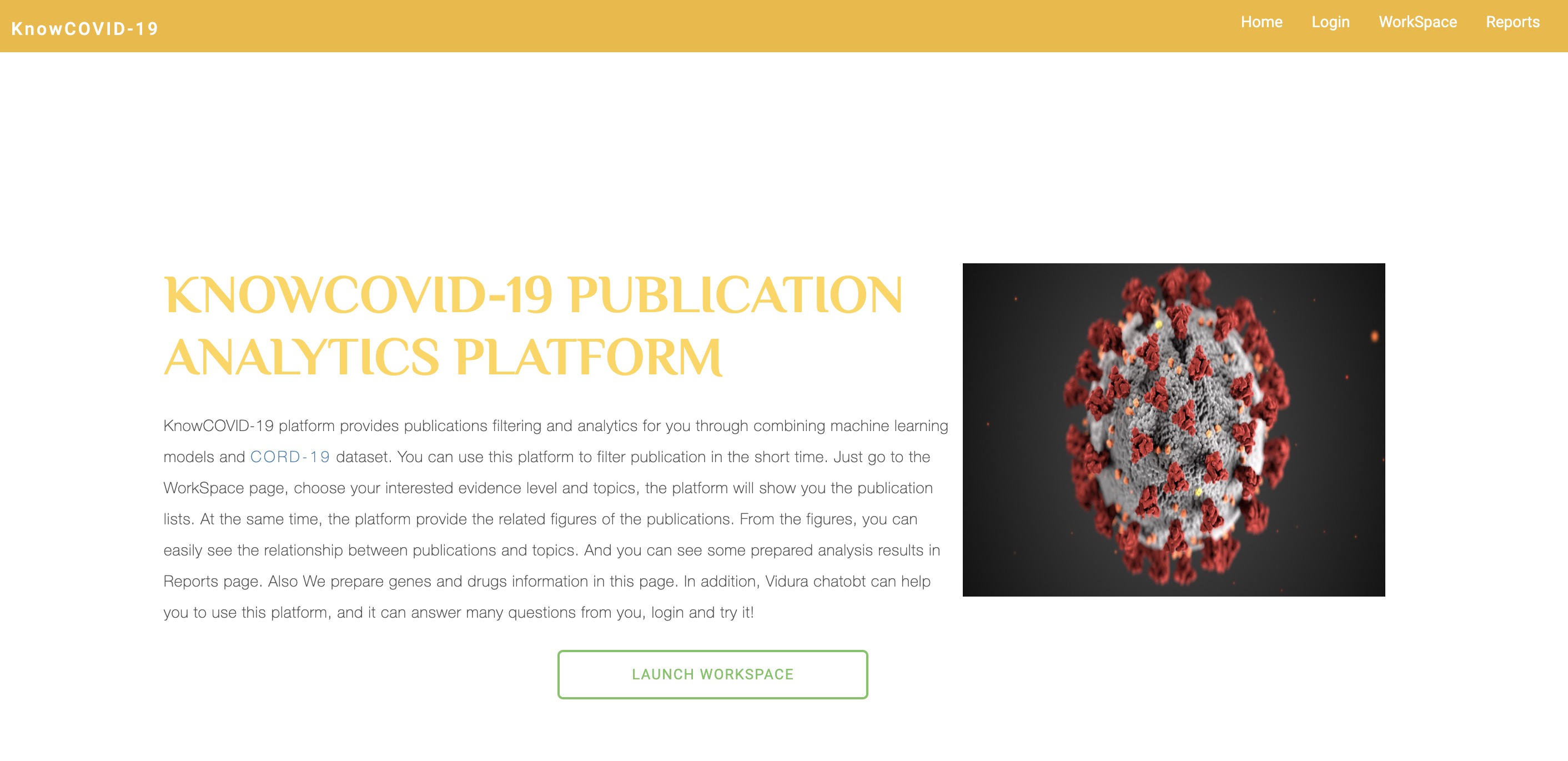}  
  \caption{Dashboard capability.}
  \label{fig:sub-first1}
\end{figure}

\begin{figure}
  \centering
  \includegraphics[width=0.80\linewidth]{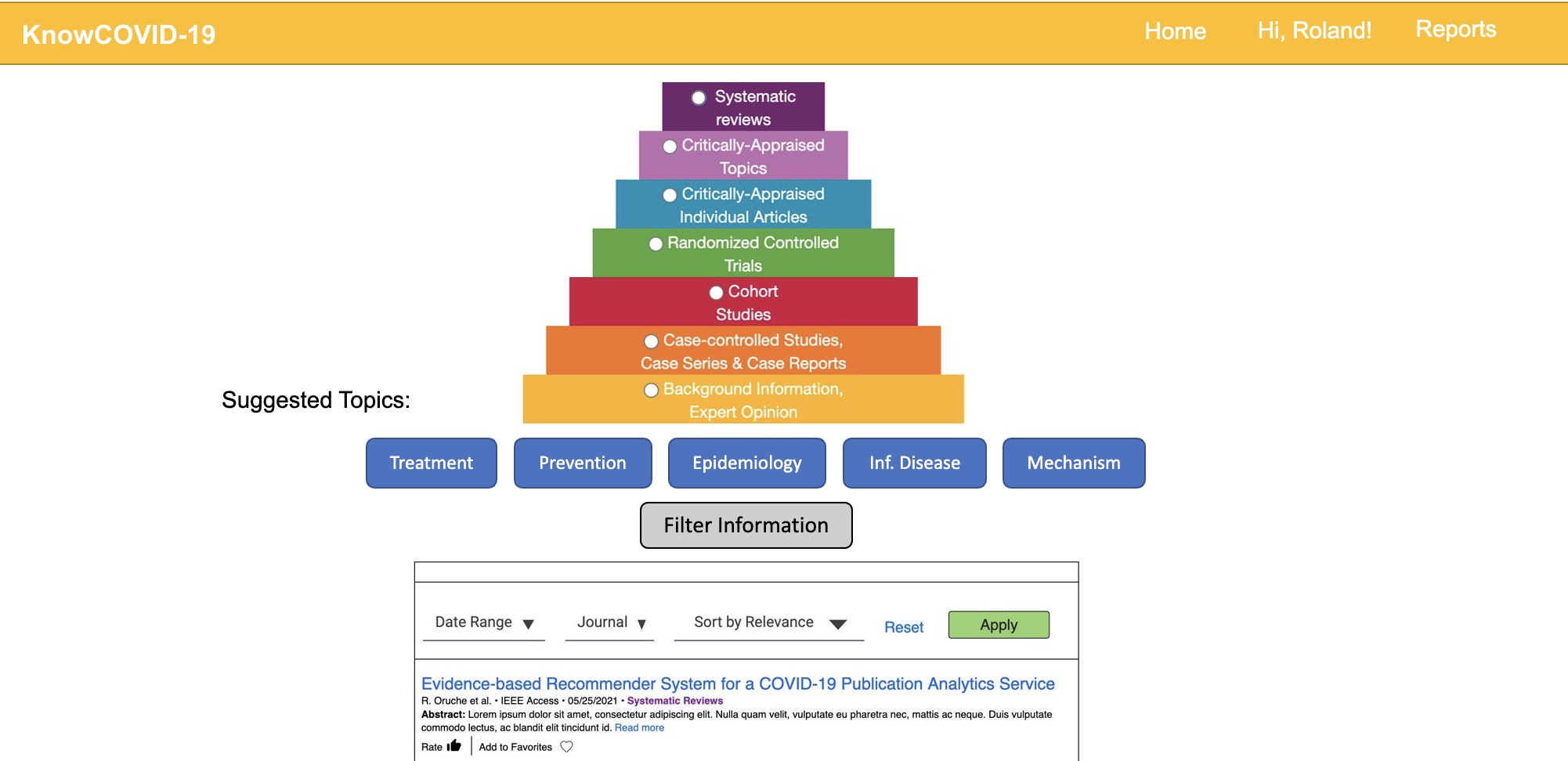}  
  \caption{Topic Filtering capability.}
  \label{fig:sub-second}
\end{figure}
    
\begin{figure}
  \centering
  \includegraphics[width=0.80\linewidth]{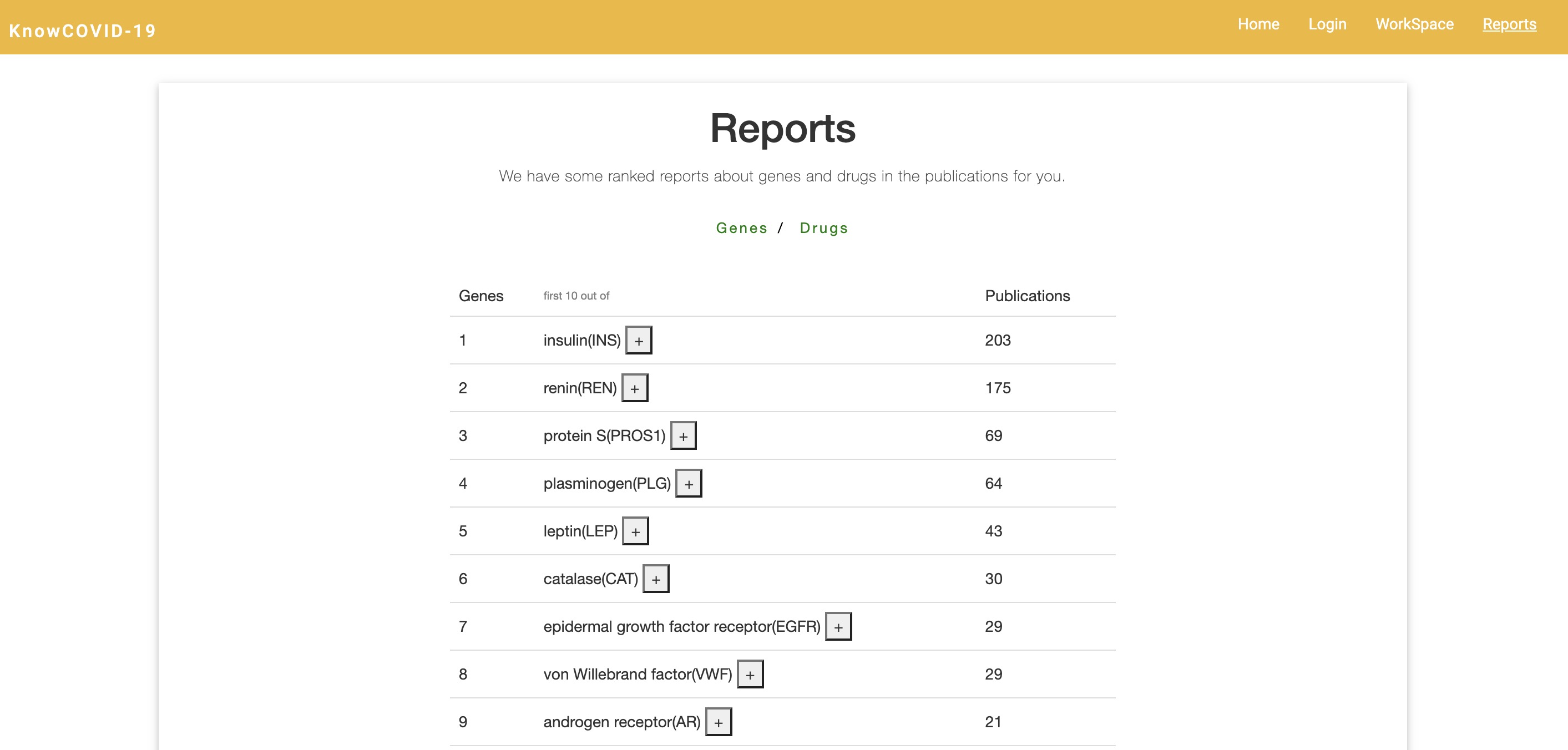}  
  \caption{Reports capability.}
  \label{fig:sub-third}
\end{figure}

\subsubsection{KnowCOVID-19 Science Gateway}
We exemplify our VADF on an exemplar application viz., KnowCOVID-19~\citep{oruche2021evidence}, that helps medical users (e.g., clinicians, researchers) to automatically apply filters on the latest articles on the COVID-19 pandemic to obtain reliable information based on the Levels of Evidence Pyramid~\citep{timm2006evidence}. The source code and related datasets of VADF implemented for KnowCOVID-19 are openly available at~\citep{knowcovid19}. KnowCOVID-19 ingests and processes documents over the COVID-19 Open Research Dataset (CORD-19)~\citep{CORD}, which comprises of more than 1,000,000 scholarly articles from peer-reviewed journals (e.g., New England Journal of Medicine, The Lancet Journal) as well as pre-prints (e.g., medRxiv, bioRxiv) about the novel coronavirus. The science gateway application uses the Java Spring Boot~\citep{Spring} back-end development framework, which is pre-configured and pre-sugared with a set of technologies that drastically minimize the manual efforts of configuration compared to conventional frameworks. In addition, KnowCOVID-19 is built using a microservices oriented-architecture with Flask~\citep{Flask}, which is a lightweight WSGI web application framework for seamless connection to the back-end Java application powered by Spring Boot.

The KnowCOVID-19 science gateway includes two important features along with an informative dashboard (see Figure~\ref{fig:sub-first1}) to enable users in effectively finding literature related to their clinical queries in a timely and automated manner. Herein, we detail each of the main features:

\begin{itemize}
    \item \textbf{Workspace Page}: This page (shown in ~\ref{fig:sub-second}) enables users to filter literature based on the Levels of Evidence. Based on our previous work in~\citep{oruche2021evidence}, we used an \textit{evidence-based filtering} method that uses the Domain-Specific Topic Model (DSTM)~\citep{zhang2021domain} to find latent topics in the CORD-19 corpus and relevant drugs and gene terms.
    \item \textbf{Reports Page}: As shown in Figure~\ref{fig:sub-third}, this page provides users with a text mining report on the amount or frequency of articles for drug and gene term occurrences. We organize the genes and drugs information to present a resultant set of documents to help users find which genes and drugs commonly appear in literature.
\end{itemize}
 
The VADF is integrated on the KnowCOVID-19 science gateway interface to further improve medical users performance on literature search tasks. Upon invoking the chatbot dialog agent feature, the VADF starts a conversation with welcoming greetings and human-like responses to user responses. For knowledge discovery tasks, medical users have the option to either find a publication using the features on KnowCOVID-19 or directly asking the chatbot dialog agent. Selecting the chatbot for literature search can be crucial when users have personalized queries that the KnowCOVID-19 science gateway cannot handle. For example, medical users can inquire about COVID-19 vaccine boosters if the KnowCOVID-19 science gateway does not have that information in the pre-generated topics. In addition, the VADF not only provides publications to medical users but also provides guidance on navigating the science gateway and definitions on terminology.

\subsection{Performance Evaluation}
In this section, we present a set of experiments to test our VADF approach on the KnowCOVID-19 science gateway over scientific literature corpora. The following experiments are related to: (a) use of the chatbot design engine for information retrieval and question-answering, (b) usability study of our proposed framework implementation and SUM on the KnowCOVID-19 science gateway, and (c) perception study of Diffusion of Innovations.

\subsubsection{Chatbot Design Engine for Information Retrieval}
\textcolor{black}{We test the ViduraQA retriever over a set of benchmark datasets for information retrieval~\citep{vorhees2020trec, boteva2016}. In the following, we detail our experimental setup which includes datasets, metrics, and state-of-the-art neural retriever baselines for zero-shot document re-ranking.}

\subsubsection{\textcolor{black}{Datasets \& Baselines}}
We test our ViduraQA retriever on two publicly available and widely used large-scale datasets namely, TREC-COVID~\citep{vorhees2020trec}, and NFCorpus~\citep{boteva2016}, specifically designed for information retrieval and document re-ranking. The TREC-COVID dataset is a collection of 50 test queries and 171,332 test documents that consists of scientific articles related to COVID-19 and other coronavirus diseases. The dataset includes articles from various sources, such as PubMed Central, bioRxiv, and other relevant preprint archives. The NFCorpus dataset is a collection of 3,244 queries and 9,964 documents totaling news articles collected from various online news sources. The dataset covers multiple languages and includes rich metadata, such as publication date, source, and topic labels. In our zero-shot retrieval experiment, we use a test set of 325 test queries and 3162 test documents.

We compare the ViduraQA sparse retriever against BM25 that has been utilized in previous works to retrieve a subset of the top $N$ documents from a corpus for downstream tasks such as document re-ranking. In this experiment, test the performance of our ViduraQA retriever as well as the ViduraQA when applied with a set of neural models for document re-ranking and compare it to BM25. Specifically, we utilize a set of cross-encoder models such as monoBERT~\citep{nogueira2019multi} and monoT5~\citep{nogueira2020document}, as well as a set of bi-encoder models including SentenceBERT/SentenceRoBERTa~\citep{reimers-gurevych-2019-sentence}, ColBERTv2~\citep{santhanam-etal-2022-colbertv2} and DPR (Dense Passage Retrieval)~\citep{karpukhin-etal-2020-dense}. 

\subsubsection{Implementation Details}
In terms of the sparse retrievers, we retrieve the top $N = 1000$ documents for each query. In our ViduraQA retriever approach, we experimented with by tuning the hyperparameter $\alpha \in \{0.01, 0.05, 0.10, 0.25, 0.50\}$ and set $\alpha = 0.25$ over the TREC-COVID dataset and $\alpha = 0.10$ over the NFCorpus dataset. For BM25, we set the hyperparameters to $k1=1.50$ and $b=0.75$ over both datasets. Regarding the neural retrievers for zero-shot document re-ranking, we leverage the checkpoints of each model from HuggingFace Transformers~\citep{wolf-etal-2020-transformers} that was fine-tuned over the MS-MARCO dataset~\citep{nguyen2016msmarco}, which contains a vast collection of real-world queries and corresponding web documents. Upon inference, we use the neural retrieval models to compute the relevance scores of the top 1000 documents (provided by the ViduraQA sparse retriever) for each query, which is then used to evaluate the performance of the predicted scores based on a set of metrics. \textcolor{black}{Specifically, we evaluate each model with the ground truth retrieved documents in terms of Precision (P), Normalized Discounted Cumulative Gain (NDCG), and Mean Reciprocal Rank (MRR) at $K = 10$.}

\begin{table}
\centering

\scalebox{.93}{
\begin{tabular}{l|l|c|c|c}
\hline
 &  & \multicolumn{3}{c}{\textbf{Evaluation Metrics}} \\ \hline
\textbf{Dataset} & \textbf{Retriever} & \textbf{P@10} & \textbf{NDCG@10} & \textbf{MRR@10} \\ 
\hline
\multirow{8}{*}{TREC-COVID} & \textbf{BM25} (Sparse) & 0.622 & 0.581 & 0.790 \\
& \textbf{ViduraQA} (Sparse) & 0.550 & 0.520 & \textbf{0.814} \\
\cline{2-5}
& \textbf{monoBERT}+VQA & 0.566 & 0.513 & 0.721 \\
& \textbf{monoT5}+VQA & \textbf{0.668} & \textbf{0.607} & \underline{0.806} \\
& \textbf{sBERT}+VQA & \underline{0.652} & \underline{0.586} & 0.799  \\
& \textbf{sRoBERTa}+VQA & 0.441 & 0.368 & 0.628  \\
& \textbf{DPR}+VQA & 0.070 & 0.145 & 0.700 \\
& \textbf{ColBERTv2}+VQA & 0.474 & 0.429 & 0.673 \\
\hline 
\hline
\multirow{8}{*}{NFCorpus} & \textbf{BM25} (Sparse) & 0.226 & 0.295 & 0.514 \\
& \textbf{ViduraQA} (Sparse) & 0.216 & 0.285 & 0.497 \\
\cline{2-5}
& \textbf{monoBERT}+VQA & 0.236 & \underline{0.318} & \underline{0.552} \\
& \textbf{monoT5}+VQA & \textbf{0.262} & \textbf{0.344} & \textbf{0.574} \\
& \textbf{sBERT}+VQA & \underline{0.241} & 0.313 & 0.537 \\
& \textbf{sRoBERTa}+VQA & 0.191 & 0.242 & 0.457 \\
& \textbf{DPR}+VQA & 0.042 & 0.114 & 0.415 \\
& \textbf{ColBERTv2}+VQA & 0.130 & 0.156 & 0.310 \\
\hline
\end{tabular}
} 
\caption{\textcolor{black}{Information retrieval results for the ViduraQA retriever (VQA), neural models with VQA, and BM25 over the TREC-COVID and NFCorpus datasets using Precision (P), Normalized Discounted Cumulative Gain (NDCG), and Mean Reciprocal Rank (MRR) at $K = 10$. The first and second highest scores are \textbf{boldfaced} and \underline{underlined}, respectively.}}
\label{tab:ir_results}
\end{table}
 
\subsubsection{Information Retrieval Results} 
\textcolor{black}{Table~\ref{tab:ir_results} shows the information retrieval performance results over the TREC-COVID and NFCorpus datasets. In terms of TREC-COVID, the ViduraQA retriever consistently outperforms BM25 in MRR at $K = 10$, while showing comparable results in terms of Precision and NDCG. In addition, the results show that the MRR scores of the ViduraQA retriever outperforms the neural models when ViduraQA is applied, which suggests the linear interpolation smoothing is effective at presenting relevant documents at the top of a limited results set. When applying ViduraQA on neural models such as monoT5 and sBERT for zero-shot retrieval on TREC-COVID, the results show a relatively high increase ($\mathrm{\uparrow}$) in performance compared to BM25 across nearly all metrics, particularly showing the highest performance gains in P@10 ($\mathrm{\uparrow}$ 0.046). Overall, monoT5 consistently either outperformed or showed comparable performance against all other baselines across each metric.}

\textcolor{black}{The ViduraQA retriever shows comparable results to BM25 on the NFCorpus dataset. Upon further inspection of the dataset, the relatively low results compared to the TREC-COVID dataset were due to some query terms that were not present in both the document and corpus. Despite this, the BM25 retriever only showed marginal improvements over ViduraQA, particularly in NDCG@10 ($\mathrm{\uparrow}$ 0.010). On the other hand, applying ViduraQA on the neural retriever models, mainly monoT5 and monoBERT, consistently displayed the first and second highest scores among other baselines, respectively. Specifically, monoT5 applied with the ViduraQA retriever consistently outperformed BM25 in terms of P@10 ($\mathrm{\uparrow}$ 0.036), NDCG@10 ($\mathrm{\uparrow}$ 0.049), and MRR@10 ($\mathrm{\uparrow}$ 0.060).}

On both datasets, neural retrieval models such as sRoBERTa, DPR, and ColBERTv2 displayed lower performance against the ViduraQA and BM25 retriever. Previous studies such as in~\citep{ren-etal-2023-thorough} have indicated that neural retrieval models can perform worse than lexical and sparse retrieval models such as BM25 in zero-shot settings (as shown in Table~\ref{tab:ir_results}). These findings yield further investigation into developing more robust IR-based transfer learning techniques using transformer models. Nevertheless, these results indicate the potential and influence ViduraQA has in performance gain of the neural retrievers for zero-shot IR in scientific applications.

\begin{table}
\centering
\scalebox{1.00}{
\begin{tabular}{l|c|c|c|c|c}
\hline
\textbf{Model} & \textbf{ROUGE-1} & \textbf{ROUGE-L} & \textbf{BLEU} & \textbf{F1} & \textbf{EM\textsuperscript{\textdagger}} \\
\hline
\hline
GPT-3.5 Turbo & 0.17 & 0.15 & 0.03 & 0.16 & 0.16 \\
\hline
VADF & \textbf{0.41} & \textbf{0.39} & \textbf{0.19} & \textbf{0.41} & \textbf{0.59} \\
\hline
\end{tabular}} 
\caption{\textcolor{black}{Question-answering results for VADF and GPT-3.5 Turbo (ChatGPT) over the COVID-QA dataset using ROUGE-1, ROUGE-L, BLEU, F1, and Exact Match (EM\textsuperscript{\textdagger}). ``\textdagger'' denotes EM scores for short answers with at most 3 words.}}
\label{tab:main_qa_results}
\end{table}

\subsubsection{\textcolor{black}{Chatbot Design Engine for Question-Answering}}
\textcolor{black}{We test our VADF approach for question-answering on the COVID-QA~\citep{moller2020covidqa} dataset against a pre-trained large language model. In the following, we detail our experimental setup which includes dataset, metrics, and implementation details of our baseline models for QA.}

\subsubsection{\textcolor{black}{Datasets \& Baselines}}
\textcolor{black}{We test our VADF approach for QA performance on the COVID-QA dataset~\citep{moller2020covidqa}, which consists of 2,019 questions created from the CORD-19 dataset and is related to COVID-19 and similar infectious diseases. Each answer in the question-answer pair in the COVID-QA dataset is manually annotated by volunteer biomedical experts. We test our approach against OpenAI's GPT-3.5 Turbo~\citep{gpt35}, which is commonly used in commercialized products such as ChatGPT. ChatGPT has shown impressive capability of answering a wide range of questions in QA settings, including questions on COVID-19, due to pre-training over large text corpora and large parameter size (i.e., 175B).
}

\subsubsection{\textcolor{black}{Implementation Details}}
\textcolor{black}{We use GPT-3.5 Turbo and the ViduraQA retriever as the QA chatbot for our VADF approach. For each query, we leverage our ViduraQA retriever to retrieve a set of candidate articles from the CORD-19 dataset as context to the LLM. We set a constant temperature parameter to $\tau=1$ and set our ViduraQA retriever parameter to $\alpha=\text{1e-7}$. We utilize a set of metrics commonly used in QA evaluation to test the performance of each model which includes: Recall-Oriented Understudy for Gisting Evaluation (ROUGE)-1 and ROUGE-L (Longest Common Subsequence)~\citep{lin-2004-rouge}, Bilingual Evaluation Understudy (BLEU)~\citep{papineni2002bleu}, F1, and Exact Match (EM). To demonstrate the performance on short answers obtained from the ground truth, we denote EM to EM\textsuperscript{\textdagger}, where ``\textdagger'' represents EM scores for short answers that are 3 words or fewer.
}

\begin{figure}
  \centering
  \includegraphics[width=.80\linewidth]{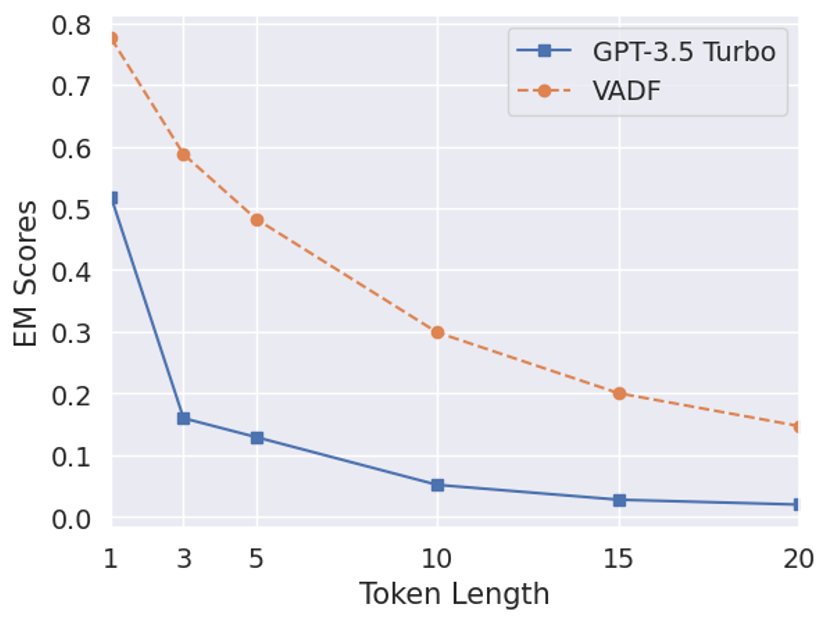}  
  \caption{\textcolor{black}{EM results at different token lengths.}}
  \label{fig:em-scores}
\end{figure}

\begin{figure}
  \centering
  \includegraphics[width=.80\linewidth]{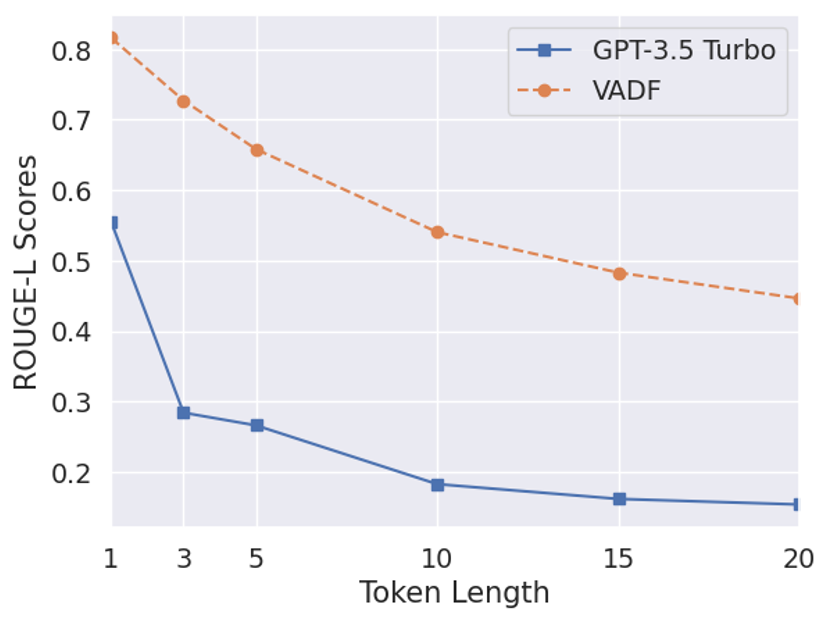}  
  \caption{\textcolor{black}{ROUGE-L results at different token lengths.}}
  \label{fig:rougeL-scores}
\end{figure}

\subsubsection{\textcolor{black}{Question-Answering Results}}
\textcolor{black}{The main results are shown in Table~\ref{tab:main_qa_results}. Our VADF approach consistently outperforms GPT-3.5 Turbo (i.e., ChatGPT) across all metrics (i.e., ROUGE-1, ROUGE-L, BLEU, F1, and EM\textsuperscript{\textdagger}) on the COVID-QA dataset. In terms of short answer evaluation, VADF excels against ChatGPT (EM\textsuperscript{\textdagger} of 0.59 vs 0.16), showing its ability to answer complex COVID-19 questions in a direct and precise manner. We also evaluate the performance of each model at different token lengths to measure the accuracy and precision of answers from the CORD-19 dataset. Figure~\ref{fig:em-scores} and Figure~\ref{fig:rougeL-scores} displays the results of each model using the EM\textsuperscript{\textdagger} (Figure~\ref{fig:em-scores}) and ROUGE-L (Figure~\ref{fig:rougeL-scores}) metrics. VADF consistently outperforms ChatGPT across all token lengths (i.e., \{1, 3, 5, 10, 15, 20\}), demonstrating the advantage of our approach in effectively managing complex queries using context retention over the retrieved documents obtain from our ViduraQA retriever. In contrast, ChatGPT exhibits a significant decline for both EM\textsuperscript{\textdagger} and ROUGE-L when the answer token length exceeds 1, suggesting challenges in maintaining accuracy and coherence in more extended responses.}

\textcolor{black}{Table~\ref{tab:examples} provides illustrations on generated responses over given sample queries obtained from the COVID-QA dataset. Similar to results in Table~\ref{tab:main_qa_results}, our VADF shows consistent response accuracy, as represented in blue bold text. This is due to our pipeline (shown in Figure~\ref{fig:vadf_arch}) that enhances the responses of language models by retrieving relevant articles as context for answering scientific queries. VADF excels in handling numerical data and historically anchored questions, as seen in its precise answers about the Spanish Influenza timeline and pandemic death tolls. Contrarily, while GPT-3.5 Turbo (ChatGPT) Turbo can provide related responses, it frequently responds with vague or factual errors, as shown in red bold text. This is largely due to the reliance of parametric knowledge, which often causes hallucination~\citep{ji2023survey}. This in turn is insufficient in literature search applications where the precision of results is critical for obtaining accurate information on emerging scientific topics. These results demonstrate the enhanced capability of our VADF approach in delivering factual answers to COVID-related questions, especially for scientific literature domains for guided knowledge discovery. 
}


\begin{table*}
\scalebox{0.9}{
\centering
\begin{tabular}{p{3cm}|p{3.5cm}|p{3.5cm}|p{3.5cm}}
\hline
\textbf{Question} & \textbf{Ground Truth} & \textbf{GPT-3.5 Turbo (ChatGPT)} & \textbf{VADF} \\
\hline
\hline
What has been correlated with the pathogenicity of the H5N1 infection? & caspase-dependent apoptosis in airway cells & The presence of \textcolor{red}{\textbf{specific genetic mutations}}. & \textcolor{blue}{\textbf{Caspase-dependent apoptosis in airway cells}} has been correlated with the pathogenicity of the H5N1 infection. \\
\hline
When did the first wave of the H1N1 swine flu (Spanish Influenza) occur? & a ﬁrst or spring wave began in March 1918 and spread unevenly through the United States, Europe, and possibly Asia over the next 6 months. & The first wave of the H1N1 swine flu (Spanish Influenza) occurred in the \textcolor{red}{\textbf{spring of 2009.}} & The first wave of the H1N1 swine flu (Spanish Influenza) occurred in \textcolor{blue}{\textbf{1918}}. \\
\hline
When was the first tissue culture system developed? & 1907 & The first tissue culture system was developed in the \textcolor{blue}{\textbf{early 20th century}}. & In \textcolor{blue}{\textbf{1907}} \\
\hline
Approximately how many people died during the 1918-1919 influenza pandemic? & During the 1918-1919 influenza pandemic, between 21 and 25 million people died of influenza worldwide. & An estimated \textcolor{red}{\textbf{50 million people died \underline{during}}} the 1918-1919 influenza pandemic. & Between \textcolor{blue}{\textbf{21 and 25 million people died \underline{during}}} the 1918-1919 influenza pandemic. \\
\hline
\end{tabular}
}
\caption{\textcolor{black}{Examples of generated outputs from our VADF approach compared to GPT-3.5 Turbo over the COVID-QA dataset. The \textcolor{blue}{\textbf{blue bold text}} displays correct responses based on the ground truth, while the \textcolor{red}{\textbf{red bold text}} shows incorrect responses.}}
\label{tab:examples}
\end{table*}

\subsubsection{Usability Study of Implementation of Chatbot and SUM in the KnowCOVID-19 Science Gateway}
An experiment relating to the usability of the VADF in comparison to KnowCOVID-19 was conducted. For literature search over our KnowCOVID-19 application, we collect a set of 10,000 documents from the CORD-19~\citep{wang2020cord} dataset and leveraged our ViduraQA retriever to return a set of candidate documents upon each user query input. The experiment was carried out among 20 participants who were mostly graduate students from a university located in the Midwest and another university located in the Southwest of the United States. The majority of the participants’ majors were in the fields of the medical field, media and communication studies, and computer science. Roughly 10 participants were assigned to use one search tool out of two conditions which were KnowCOVID-19 and KnowCOVID-19 with ViduraQA. 

\subsubsection{Procedure}
All participants of the study involved in the study used the Zoom technology. Consent was obtained from each participant by interviewer(s) of the study and participants’ screen activities were recorded and stored in password-protected devices and cloud storage units. Thus, future analysis and coding of research data became more accessible. Participants were first introduced to the concept of the Levels of Evidence pyramid and given a webpage link where they could go back to, in case they needed a refresher of the Levels of Evidence to accomplish their tasks. Then participants were asked to perform the same three tasks regardless of the conditions that they were assigned. The difficulty of tasks gradually increased from easy to medium and to hard. For the easy, medium, and hard tasks, participants were given 3 minutes, 5 minutes, 7 minutes to complete it, respectively. Failure to complete these tasks on time resulted in an $N = 0$ for completion rate. In turn, the metrics and SUM framework were used to calculate the scores of the participants for each task and for each condition. The three tasks are shown below:
 
\begin{itemize}
    \item \textbf{Task 1}: Find one article that is labeled as a case-control study. (Easy)
    \item \textbf{Task 2}: Find the most recent information regarding COVID-19 vaccine booster where lower level of evidence was accepted. (Medium)
    \item \textbf{Task 3}: Find high level of evidence about medicinal treatment of COVID-19 excluding vaccines. (Hard)
\end{itemize}

\begin{table}
\centering
\scalebox{0.7}{
\begin{tabular}{|r|ccc|ccc|}
\hline
\multicolumn{1}{|l|}{} &
  \multicolumn{2}{c|}{\textbf{KnowCOVID-19}} &
  \multicolumn{2}{c|}{\textbf{KnowCOVID-19+VADF}} \\ \hline \hline
\multicolumn{1}{|l|}{\textbf{Tasks}} &
  \multicolumn{1}{p{1.75cm}|}{\textbf{Scores}} &
  \multicolumn{1}{l|}{\textbf{SUM}} &
  \multicolumn{1}{p{1.75cm}|}{\textbf{Scores}} &
  \multicolumn{1}{l|}{\textbf{SUM}} \\ \hline
\multicolumn{1}{|l|}{\textbf{\textit{Task 1}}} &
  \multicolumn{1}{l|}{} &
  \multicolumn{1}{l|}{\textbf{58.1}} &
  \multicolumn{1}{l|}{} &
  \multicolumn{1}{l|}{52.0} \\ \hline
\multicolumn{1}{|l|}{\textit{Success $\mathrm{\uparrow}$}} &
  \multicolumn{1}{p{1.75cm}|}{0.78 $(\pm 0.4)$} &
  \multicolumn{1}{l|}{\textbf{77.8}} &
  \multicolumn{1}{p{1.75cm}|}{0.60 $(\pm 0.5)$} &
  \multicolumn{1}{l|}{60.0} \\ \hline
\multicolumn{1}{|l|}{\textit{Difficulty (-) $\mathrm{\uparrow}$}} &
  \multicolumn{1}{p{1.75cm}|}{3.50 $(\pm 1.0)$} &
  \multicolumn{1}{l|}{31.2} &
  \multicolumn{1}{p{1.75cm}|}{3.85 $(\pm 1.2)$} &
  \multicolumn{1}{l|}{\textbf{45.2}} \\ \hline
\multicolumn{1}{|l|}{\textit{Time $\mathrm{\downarrow}$}} &
  \multicolumn{1}{p{1.75cm}|}{248.8 $(\pm 92.8)$} &
  \multicolumn{1}{l|}{\textbf{71.9}} &
  \multicolumn{1}{p{1.75cm}|}{262.9 $(\pm 103)$} &
  \multicolumn{1}{l|}{64.8} \\ \hline
\multicolumn{1}{|l|}{\textit{Actions $\mathrm{\downarrow}$}} &
  \multicolumn{1}{p{1.75cm}|}{14.34 $(\pm 9.6)$} &
  \multicolumn{1}{l|}{\textbf{51.6}} &
  \multicolumn{1}{p{1.75cm}|}{17.78 $(\pm 9.8)$} &
  \multicolumn{1}{l|}{37.8} \\ \hline \hline
\multicolumn{1}{|l|}{\textbf{\textit{Task 2}}} &
  \multicolumn{1}{l|}{} &
  \multicolumn{1}{l|}{10.1} &
  \multicolumn{1}{l|}{} &
  \multicolumn{1}{l|}{\textbf{38.0}} \\ \hline
\multicolumn{1}{|l|}{\textit{Success $\mathrm{\uparrow}$}} &
  \multicolumn{1}{p{1.75cm}|}{0.00 $(\pm 0.0)$} &
  \multicolumn{1}{l|}{0.00} &
  \multicolumn{1}{p{1.75cm}|}{0.60 $(\pm 0.5)$} &
  \multicolumn{1}{l|}{\textbf{60.0}} \\ \hline
\multicolumn{1}{|l|}{\textit{Difficulty (-) $\mathrm{\uparrow}$}} &
  \multicolumn{1}{p{1.75cm}|}{1.56 $(\pm 0.5)$} &
  \multicolumn{1}{l|}{0.00} &
  \multicolumn{1}{p{1.75cm}|}{2.65 $(\pm 1.1)$} &
  \multicolumn{1}{l|}{\textbf{11.1}} \\ \hline
\multicolumn{1}{|l|}{\textit{Time $\mathrm{\downarrow}$}} &
  \multicolumn{1}{p{1.75cm}|}{361.4 $(\pm 109)$} &
  \multicolumn{1}{l|}{31.9} &
  \multicolumn{1}{p{1.75cm}|}{287 $(\pm 130)$} &
  \multicolumn{1}{l|}{\textbf{57.1}} \\ \hline
\multicolumn{1}{|l|}{\textit{Actions $\mathrm{\downarrow}$}} &
  \multicolumn{1}{p{1.75cm}|}{44.0 $(\pm 23.1)$} &
  \multicolumn{1}{l|}{8.53} &
  \multicolumn{1}{p{1.75cm}|}{32.8 $(\pm 28.6)$} &
  \multicolumn{1}{l|}{\textbf{23.9}} \\ \hline \hline
\multicolumn{1}{|l|}{\textbf{\textit{Task 3}}} &
  \multicolumn{1}{c|}{} &
  \multicolumn{1}{l|}{65.0} &
  \multicolumn{1}{l|}{} &
  \multicolumn{1}{l|}{\textbf{70.3}} \\ \hline
\multicolumn{1}{|l|}{\textit{Success $\mathrm{\uparrow}$}} &
  \multicolumn{1}{p{1.75cm}|}{0.67 $(\pm 0.5)$} &
  \multicolumn{1}{l|}{55.6} &
  \multicolumn{1}{p{1.75cm}|}{0.80 $(\pm 0.4)$} &
  \multicolumn{1}{l|}{\textbf{80.0}} \\ \hline
\multicolumn{1}{|l|}{\textit{Difficulty (-) $\mathrm{\uparrow}$}} &
  \multicolumn{1}{p{1.75cm}|}{3.72 $(\pm 0.7)$} &
  \multicolumn{1}{l|}{\textbf{33.7}} &
  \multicolumn{1}{p{1.75cm}|}{2.70 $(\pm 0.8)$} &
  \multicolumn{1}{l|}{5.59} \\ \hline
\multicolumn{1}{|l|}{\textit{Time $\mathrm{\downarrow}$}} &
  \multicolumn{1}{p{1.75cm}|}{269.6 $(\pm 124)$} &
  \multicolumn{1}{l|}{94.8} &
  \multicolumn{1}{p{1.75cm}|}{248.1 $(\pm 126)$} &
  \multicolumn{1}{l|}{\textbf{96.2}} \\ \hline
\multicolumn{1}{|l|}{\textit{Actions $\mathrm{\downarrow}$}} &
  \multicolumn{1}{p{1.75cm}|}{21.56 $(\pm 15.1)$} &
  \multicolumn{1}{l|}{76.1} &
  \multicolumn{1}{p{1.75cm}|}{13.60 $(\pm 7.3)$} &
  \multicolumn{1}{l|}{\textbf{99.5}} \\ \hline
\multicolumn{1}{|l|}{\textbf{Total SUM}} & &
  \multicolumn{1}{|l|}{44.4} & & 
  \multicolumn{1}{l|}{\textbf{53.4}} \\ \hline \hline
\multicolumn{1}{|l|}{\textbf{SUS Platform}} &
  \multicolumn{1}{p{1.75cm}|}{62.2 $(\pm 0.2)$} &
  \multicolumn{1}{l|}{N/A} &
  \multicolumn{1}{p{1.75cm}|}{\textbf{65.8} $(\pm 0.2)$} &
  \multicolumn{1}{l|}{N/A} \\ \hline
\multicolumn{1}{|l|}{\textbf{SUS Chatbot}} &
  \multicolumn{1}{l|}{N/A} &
  \multicolumn{1}{l|}{N/A} &
  \multicolumn{1}{p{1.75cm}|}{76.0 $(\pm 0.1)$} &
  \multicolumn{1}{l|}{N/A} \\ \hline
\end{tabular}
}
\caption{SUM and SUS scores (in \%) by platform and task for the KnowCOVID-19 and KnowCOVID-19 + VADF applications, with difficulty reverse-coded (-) to align with satisfaction. Up arrows ($\mathrm{\uparrow}$) and down arrows ($\mathrm{\downarrow}$) for each metric indicate desirable task scores.}
\label{usabilitymetric}
\end{table}

As shown in Table~\ref{usabilitymetric}, the total SUM scores were consistently higher in the KnowCOVID-19 with VADF condition when compared to the KnowCOVID-19 condition without the chatbot. This was especially true in Task 2 where participants were unable to successfully complete the task with the platform alone, whereas 60\% were able to complete the task with the help of the chatbot. Exceptions to this trend are apparent in Task 1, where participant usability was higher in the platform-only condition, perhaps due to the simple nature of the first task (i.e., the help of the chatbot was not always necessary). Further, while overall usability was higher with the VADF condition in Task 3, the KnowCOVID-19 only condition was rated as comparatively less difficult.
 
Looking more specifically at the SUM measures, t-tests revealed participants who used KnowCOVID-19 with VADF ($M= 0.6$, $SD = 0.52$) outperformed KnowCOVID-19 ($M = 0$, $SD = 0$) significantly in terms of successfully accomplishing the task, $t(17) = -3.48$, $p < 0.001$. Participants who used KnowCOVID-19 with VADF ($M = 21.56$, $SD = 0.52$) also outperformed participants who used KnowCOVID-19 ($M = 13.6$, $SD = 0.52$) by having significantly less number of actions, $t(17) = 1.49$, $p < 0.01$. These results are promising, as they appear to show that the use of a chatbot aided in the completion of more complex tasks and reduced the amount of actions necessary in completing these tasks.
 
Regarding the SUS scores shown in Table~\ref{usabilitymetric}, no statistically significant difference was found between the two conditions. This can be attributed to inadequate sample sizes of each condition, as the general trend of the chatbot condition having a higher usability mean than the KnowCOVID-19 only condition continued to manifest at face value. Examining the SUS scores themselves, it has been found that 68\% is the benchmark, with anything above this score being above average, and anything below being below average~\citep{sauro2011practical}. Bearing this in mind, the SUS scores for the KnowCOVID-19 platform in both conditions (62.2\% and 65.8\%) would then be below average, whereas the SUS score for the chatbot at 76\% is above average.
 
Lastly, based on comments during the usability trials, participants' attitudes towards the chatbot, VADF, were generally positive. Once users grasped how the chatbot worked, they were generally pleased by VADF's ability to offer ten relevant articles in response to their queries. A couple of errors were noted, however. First, VADF has shown to be case and plural-sensitive to a number of query utterances. Secondly, several of the article links retrieved by the chatbot were broken due to data pre-processing issues with the archive files, requiring participants to copy and paste the article information into Google Scholar manually in order to view the articles in full. It is also worth noting that users often had to be reminded a few times that the chatbot was available for them to use, with many initially choosing to use only the platform functions. This could be because the first task was designed to be the easiest task, thus apparently not necessitating the extra help of the chatbot. This may have given participants an inflated sense of confidence on using only the platform in the next two tasks where the chatbot's help was predicted to be more vital to complete the task quickly and effectively.

\renewcommand{\arraystretch}{1.2}
\begin{table}
\centering
\scalebox{0.7}{
\begin{tabular}{|p{3cm}|p{5cm}|}
\hline
\multicolumn{2}{|c|}{\textbf{Platform Usability Measures}} \\ 
\hline 
\hline
\textit{\textbf{Adapted Measures}} & \textit{\textbf{Conceptual Definition}} \\
\hline
\multicolumn{1}{|l|}{\textbf{USE Questionnaire} \citep{lund2001measuring}} &
   \\ \hline
\multicolumn{1}{|l|}{\textit{Usefulness}} &
  The utility of the platform. \\ \hline
\multicolumn{1}{|l|}{\textit{Ease of Use}} &
  How user-friendly the platform is. \\ \hline
\multicolumn{1}{|l|}{\textit{Ease of Learning}} &
  How quickly users can learn to use the platform. \\ \hline
\multicolumn{1}{|l|}{\textit{Satisfaction}} &
  Whether the user is happy with their experience with the platform and would recommend it to others. \\ \hline \hline
\multicolumn{1}{|l|}{\textbf{DOI Measures} \citep{moore1991development}} &
   \\ \hline
\multicolumn{1}{|l|}{\textit{Voluntariness}} &
  The degree to which users have a choice in using the platform at work. \\ \hline
\multicolumn{1}{|l|}{\textit{Relative Advantage}} &
  Whether the platform improves the efficiency of the user’s workflow. \\ \hline
\multicolumn{1}{|l|}{\textit{Compatibility}} &
  Whether the platform would fit into a user’s work style and routine. \\ \hline
\multicolumn{1}{|l|}{\textit{Image}} &
  The degree to which the use of the platform improves one’s prestige at work. \\ \hline
\multicolumn{1}{|l|}{\textit{Simplicity/Ease of Use}} &
  The facility and comprehensibility of the platform. \\ \hline
\multicolumn{1}{|l|}{\textit{Result Demonstrability}} &
  How clear and explicable the outcomes of using the platform are. \\ \hline
\multicolumn{1}{|l|}{\textit{Visibility}} &
  To what degree the platform is known and used in one’s organization. \\ \hline \hline
\multicolumn{2}{|c|}{\textbf{Chatbot Usability Measures}} \\ \hline \hline
\multicolumn{1}{|l|}{\textit{\textbf{Adapted Measures}}} &
  \textit{\textbf{Conceptual Definition}} \\ \hline
\multicolumn{1}{|l|}{\textbf{SASSI} \citep{hone2000towards}} &
   \\ \hline
\multicolumn{1}{|l|}{\textit{System Response Accuracy}} &
  To what degree and how often the chatbot responds correctly. \\ \hline
\multicolumn{1}{|l|}{\textit{Likeability}} &
  How pleasant and easy the interaction with the chatbot is. \\ \hline
\multicolumn{1}{|l|}{\textit{Cognitive Demand}} &
  The level of stress and concentration experienced by the user while interacting with the chatbot. \\ \hline
\multicolumn{1}{|l|}{\textit{Annoyance}} &
  Whether interacting with the chatbot was repetitive, boring, or irritating in any way. \\ \hline
\multicolumn{1}{|l|}{\textit{Habitability}} &
  The confidence and level of understanding experienced by the user while interacting with the chatbot. \\ \hline 
\end{tabular}
}
\caption{\textcolor{black}{Usability questionnaires and their conceptual definitions for measuring the perception of participants across metrics and user adoption at the individual level.}}
\label{tab:questionnaires}
\end{table}

\subsubsection{Perception Study of Diffusion of Innovations}
The third contribution of the current study is to examine the adoption of the chatbot among its users under the theoretical framework of the Diffusion of Innovations \citep{rogers2003diffusion} (DOI). Motivated by the DOI challenges among scientific communities, the goal of perception study is to gauge the perceived usability and willingness of medical users for adoption of KnowCOVID-19 assisted with the VADF. Therefore, upon finishing the given tasks and interview of the study, a survey questionnaire was sent to each participant where they answered questions about the potential for diffusion of the system for the condition they were assigned during the experiment. To assess the roles of DOI among the implications of the conditions in the study, participants also answered questions regarding usefulness, satisfaction, and ease of use (USE) \citep{lund2001measuring}. Furthermore, participants who were assigned to use KnowCOVID-19 with VADF answered additional questions about chatbot usability~\citep{hone2000towards} which were utilized for the specific examination of potential relationships between DOI and chatbot usability. All survey questions were answered on 5-point scales.

The measures of the user perception questionnaire are described in Table~\ref{tab:questionnaires}, in which we present the mean and standard deviation calculations from the measurements of the questionnaire. Cronbach’s Alpha was used to check the internal consistency of each measurement. While most measures passed, trialability and speed did not meet the recommended alpha coefficient which needs to be 0.65 or higher~\citep{Goforth2015Chronbach's}, and thus were excluded from the results and further analysis.

Independent t-tests demonstrated no statistically significant differences of measurements of USE and DOI between KnowCOVID-19 and KnowCOVID-19 with VADF. As mentioned in previous sections, however, these results should be interpreted as pilot due to a small number of participants in each section. As for SASSI measures of the chatbot, it has been argued that a score of 4/5 is sufficient for a new technology to gain acceptance among most people~\citep{hone2000towards}. Among the scores of SASSI for KnowCOVID-19 with VADF, although no mean of any measure was higher than four, the score of the cognitive demand did approach this number (3.92). This is promising as it indicates that the chatbot's functionality was not mentally difficult for participants to operate when entering their queries.

\begin{table}
\centering
\begin{tabular}{|r|cc|cc|cc|}
\hline
\multicolumn{1}{|l|}{} &
  \multicolumn{1}{c|}{\textbf{KnowCOVID-19}} &
  \multicolumn{1}{c|}{\textbf{\begin{tabular}[c]{@{}c@{}}KnowCOVID-19 \\ + VADF\end{tabular}}}
 \\ \hline \hline
\multicolumn{1}{|l|}{\textit{\textbf{Platform Measurements}}} &
  \multicolumn{2}{c|}{\textit{\textbf{Platform Scores}}} \\ \hline
\multicolumn{1}{|l|}{\textit{USE - Usefulness}} &
  \multicolumn{1}{c|}{3.42 $(\pm 1.01)$} &
  \multicolumn{1}{c|}{\textbf{3.88} $(\pm 1.01)$} \\ \hline
\multicolumn{1}{|l|}{\textit{USE - Ease of Use}} &
  \multicolumn{1}{c|}{2.86 $(\pm 1.15)$}  &
  \multicolumn{1}{c|}{\textbf{3.15} $(\pm 1.10)$} \\ \hline
\multicolumn{1}{|l|}{\textit{USE - Ease of Learning}} &
  \multicolumn{1}{c|}{3.44 $(\pm 1.11)$} &
  \multicolumn{1}{c|}{\textbf{3.47} $(\pm 1.21)$} \\ \hline
\multicolumn{1}{|l|}{\textit{USE - Satisfaction}} &
  \multicolumn{1}{c|}{2.78 $(\pm 1.09)$} &
  \multicolumn{1}{c|}{\textbf{2.88} $(\pm 1.07)$} \\ \hline \hline
\multicolumn{1}{|l|}{\textit{DOI - Voluntariness}} &
  \multicolumn{1}{c|}{\textbf{4.72} $(\pm 0.57)$} &
  \multicolumn{1}{c|}{3.95 $(\pm 1.04)$} \\ \hline
\multicolumn{1}{|l|}{\textit{DOI - Relative Advantage}} &
  \multicolumn{1}{c|}{3.11 $(\pm 1.44)$} &
  \multicolumn{1}{c|}{\textbf{3.42} $(\pm 1.22)$} \\ \hline
\multicolumn{1}{|l|}{\textit{DOI - Compatibility}} &
  \multicolumn{1}{c|}{2.82 $(\pm 1.44)$} &
  \multicolumn{1}{c|}{\textbf{2.93} $(\pm 1.28)$} \\ \hline
\multicolumn{1}{|l|}{\textit{DOI - Image}} &
  \multicolumn{1}{c|}{2.30 $(\pm 0.75)$} &
  \multicolumn{1}{c|}{\textbf{2.60} $(\pm 0.84)$} \\ \hline
\multicolumn{1}{|l|}{\textit{DOI - Simplicity/Ease of Use}} &
  \multicolumn{1}{c|}{3.03 $(\pm 1.24)$} &
  \multicolumn{1}{c|}{\textbf{3.25} $(\pm 1.13)$} \\ \hline
\multicolumn{1}{|l|}{\textit{DOI - Result Demonstrability}} &
  \multicolumn{1}{c|}{\textbf{3.63} $(\pm 0.74)$} &
  \multicolumn{1}{c|}{3.58 $(\pm 0.87)$} \\ \hline
\multicolumn{1}{|l|}{\textit{DOI - Visibility}} &
  \multicolumn{1}{c|}{\textbf{2.50} $(\pm 0.79)$} &
  \multicolumn{1}{c|}{2.45 $(\pm 1.01)$} \\ \hline \hline
\multicolumn{1}{|l|}{\textit{\textbf{Chatbot Measurements}}} &
  \multicolumn{2}{c|}{\textit{\textbf{Chatbot Scores}}} \\ \hline
\multicolumn{1}{|l|}{\textit{SASSI - Response Accuracy}} &
  \multicolumn{1}{c|}{N/A} &
  \multicolumn{1}{c|}{3.03 $(\pm 1.08)$} \\ \hline
\multicolumn{1}{|l|}{\textit{SASSI - Likeability}} &
  \multicolumn{1}{c|}{N/A} &
  \multicolumn{1}{c|}{3.71 $(\pm 0.83)$} \\ \hline
\multicolumn{1}{|l|}{\textit{SASSI - Cognitive Demand}} &
  \multicolumn{1}{c|}{N/A} &
  \multicolumn{1}{c|}{3.92 $(\pm 0.60)$} \\ \hline
\multicolumn{1}{|l|}{\textit{SASSI - Annoyance}} &
  \multicolumn{1}{c|}{N/A} &
  \multicolumn{1}{c|}{2.44 $(\pm 0.98)$} \\ \hline
\multicolumn{1}{|l|}{\textit{SASSI - Habitability}} &
  \multicolumn{1}{c|}{N/A} &
  \multicolumn{1}{c|}{2.88 $(\pm 1.00)$} \\ \hline \hline
\multicolumn{1}{|l|}{\textit{USE - Satisfaction}} &
  \multicolumn{1}{c|}{N/A} &
  \multicolumn{1}{c|}{3.26 $(\pm 1.13)$} \\ \hline
\end{tabular}
\caption{Average results of user perception measurements (with standard deviations) calculated over the candidate applications: KnowCOVID-19 and KnowCOVID-19 with VADF.}
\label{tab:user-perception}
\end{table}

\section{Discussion}
In this section, we provide a detailed discussion on our VADF capabilities. First, we provide a detailed analysis on the KnowCOVID-19 usability study when applying our VADF in the form of a correlation analysis to show the relationship between the usability performance and the perception study. Lastly, we detail the design challenges of the VADF when integrating our framework to a real-world application.

\subsubsection{Correlation Study}
To examine the relationships between the usability performance and the user perceptions, we performed a correlation study among SUM, USE, DOI, and SASSI. When correlation coefficient $r$ greater than 0.5 in value, the relationships are considered strong~\citep{baxter2003basics}. Pearson correlations revealed the Difficulty usability metric was also strongly and negatively correlated with SUS. Indeed, difficulty was also significantly and negatively correlated with most attributes of the DOI such as perceived relative advantage [$r(17), = -0.708$, $p < 0.01$], simplicity/ease of use [$r(17), = -0.813$, $p < 0.01$], and result demonstrability [$r(17), = -0.697$, $p < 0.01$]. The strong yet negative correlations suggest that a system that is hard to use hinders usability of the technology and the prospect of such technology becoming well accepted and diffused among its users \citep{rogers2003diffusion}.

Contrarily, compatibility from DOI perspective was strongly and positively correlated with attributes of USE viz., perceived usefulness [$r(17), = 0.817$, $p < 0.01$], ease of use [$r(17), = 0.909$, $p < 0.01$], ease of learning [$r(17), = 0.815$, $p < 0.01$], and satisfaction [$r(17), = 0.886$, $p < 0.01$]. Most metrics of USE had positive and significant correlations with some attributes of DOI, namely, relative advantage, simplicity, and result demonstrability. Furthermore, SUS was strongly and positively correlated with some attributes of the DOI, including compatibility [$r(17), = 0.866$, $p < 0.01$], relative advantage [$r(17), = 0.837$, $p < 0.01$], simplicity [$r(17), = 0.968$, $p < 0.01$], and result demonstrability [$r(17), = 0.903$, $p < 0.01$]. These strong and positive correlations indicated that when improving usability of a system, designers may need to put more considerations regarding if their system is compatible with potential users’ prior experience and how simple their systems are when compared to other designs~\citep{moore1991development}.

When adding metrics from SASSI into the correlation analysis of KnowCovid-19 with VADF, system response accuracy of the chatbot was strongly and positively correlated with metrics of USE, specifically, perceived usefulness [$r(8), = 0.664$, $p < 0.05$], ease of use [$r(8), = 0.769$, $p < 0.01$], ease of learning [$r(8), = 0.668$, $p < 0.05$], and satisfaction [$r(8), = 0.687$, $p < 0.05$].. System response accuracy was also strongly and positively correlated with two attributes of DOI, simplicity [$r(8), = 0.799$, $p < 0.01$], and result demonstrability [$r(8), = 0.772$, $p < 0.01$]. Among the correlations between SASSI and DOI, most metrics of SASSI were strongly and positively correlated with simplicity and result demonstrability. Lastly, likability from SASSI also had strong and positive correlations with USE and DOI. Such correlation patterns further bolster the fact that ensuring a system is simple to use and its results are easy to comprehend~\citep{rogers2003diffusion} is crucial for usability improvement~\citep{lund2001measuring}. More specifically for chatbots, how accurately the chatbot can respond to its users and the frequency of such accuracy \citep{hone2014usability} could have positive impacts on how users perceive the simplicity and clarity of the chatbot, which in part, could partially influence how well the system is received and adopted by its users \citep{rogers2003diffusion}.

\subsubsection{Socio-Technical Challenges in our VADF}
In the following, we detail the socio-technical challenges of designing our VADF and integrating it into applications in diverse environments, which include \textit{scalability}, \textit{understanding scientific community needs}, and \textit{verifiable scientific evidence}.

\noindent \textbf{Scalability.} Scalability can become a significant challenge in chatbot dialog design when recruiting participants with domain expertise for design considerations and usability studies, especially in niche scientific areas. Such participants may be unavailable due to numerous time conflicts or inaccessible due to the limited number of members/practitioners of a niche scientific community. In our target user phase for collecting dialog design considerations, the number of participants was not abundant in the target population (8) and the research/work background of participants was not coherent. While having diverse input is necessary for building chatbot dialog systems, the diversity of input should be met with sufficient knowledge around the application domain. The lack of design inputs from an insufficient number of participants may hinder the full capabilities of the chatbot. Furthermore, in the context of DOI, this can also hinder the utility and widespread user adoption of a chatbot in a real-world application. 

\noindent \textbf{Understanding Scientific Community Needs.} Scientific communities are immersed in specialized knowledge and intricate concepts. For instance, medical users on KnowCOVID-19 have distinct needs, and the VADF can be purposefully customized when integrated with KnowCOVID-19 to assist medical users for knowledge discovery by catering to those specific requirements. In the context of DOI theory and widespread chatbot adoption, previous work have studied role of chatbot designs in sciences gateways~\citep{kee2021role}, where the scientific community seeks references to support their inquiries rather than seeking straightforward answers from the chatbot~\citep{oruche2022science}. This necessitates chatbot designers to take into account the technical and subject knowledge of the users. However, a significant challenge lies in the lack of comprehensive knowledge about the scientific community and their specific technical and domain expertise. To ensure widespread adoption of the chatbot, it must effectively address the unique concerns of the scientific community. A potential solution could be allowing the chatbot to ask users specific questions and make assumptions about the scientists' needs prior to usage. By doing so, the chatbot can offer more precise and task-oriented services to its users.

\noindent \textbf{Verifiable Scientific Evidence.} With the new advancements and discoveries that constantly change the conventional knowledge in scientific domains, there presents a challenge for designing chatbots that can identify and convey verifiable evidence based on scientific claims to further improve knowledge discovery for domain users. In addition, while chatbot dialogs are able to provide responses for domain users that guide them in knowledge discovery tasks, generative models such as LLMs have shown to be prone to hallucination~\citep{ji2023survey} by providing falsehoods or misspeaking on user intents. In this work, we have demonstrated how the VADF can to support LLMs such as ChatGPT~\citep{chatGPT} and Claude~\citep{claude} and can reduce hallucination by updating their internal states with world knowledge and retrieved information using the ViduraQA retriever. However, LLM-based chatbots are still challenged with providing users with the latest and most truthful information over a constantly evolving topic such as the COVID-19 pandemic. In the context of DOI theory, this can result in low human perception, and hence, a lack of adoption in the scientific communities.

In this paper, we present an ML-based chatbot dialog design viz., \textit{Vidura Advisor Design Framework} (VADF), that enhances human performance on knowledge discovery tasks and quantifies application utility applications in diverse environments. We formalized a set of chatbot design requirements based on expert feedback to develop VADF that features ML-based models to distinguish between query intents and provide domain users knowledge from relevant publication archives. The VADF framework also features a utility measurement methodology based on a set of usability metrics and computes a utility score when integrated on applications in diverse environments using the Single Usability Metric. Our socio-technical approach demonstrates the effectiveness of the VADF in engaging a community of users in adopting innovative technologies through the Diffusion of Innovations theory for continuous knowledge discovery.

As part of future work, we aim to study human-in-the-loop neural dialog design methods that enable our VADF to foster a smoother dialog between medical users and the chatbot to improve the adoption at the individual and community levels. In particular, we seek to handle dynamic dialog state tracking and out of domain utterances.
\chapter{Efficient Human-in-the-Loop Dialogs}
\label{CH_Efficient}
In this section, we present a set of approaches for Efficient Human-in-the-Loop Dialogs. Specifically, we create some novel query sampling approaches in active learning (AL), in which it learns to filter out-of-distribution (OOD) instances in an unlabeled that would otherwise waste the annotation budget and hinder the in-distribution (IND) classification performance. We first introduce DeCAL, which uses distance-based confidence scores to filter OOD instances from the unlabeled. Next we discuss AOSAL, which alleviates the limitations of DeCAL by adding a distance-based adaptive threshold for filtering OOD instances through detection. We demonstrate the IND classification performance of our AOSAL approach on benchmark NLP datasets related to intent/topic classification and sentiment analysis. Our results demonstrate improved classification performance against traditional and state-of-the-art AL baselines and also mitigates the waste of the annotation budget of the human annotator (oracle).

\section{Deep Contrastive Active Learning}
\begin{figure}
    \centering
    \centerline{\includegraphics[width=\linewidth]{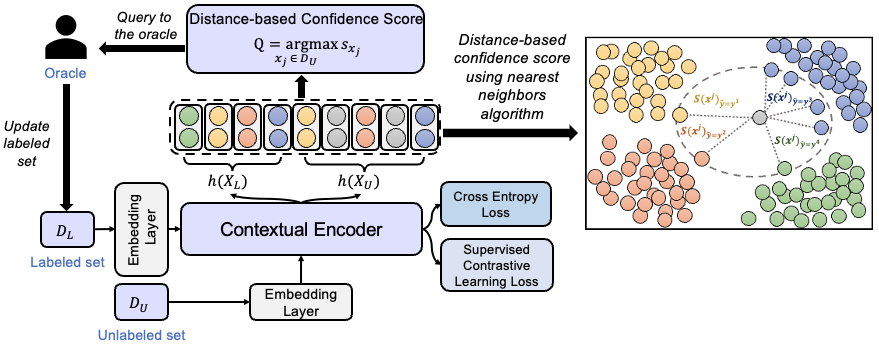}}
    \caption{DeCAL main architecture.}
    \label{fig:decal_arch}
\end{figure}

In this section, we detail our proposed novel AL framework viz., \underline{De}ep \underline{C}ontrastive \underline{A}ctive \underline{L}earning (DeCAL), which can filter out OOD instances during query acquisition through distance-based confidences scores for task-oriented dialog systems, as shown in Figure~\ref{fig:decal_arch}. In the following, we first formulate the problem of AL and address the challenges of OOD samples in task-oriented dialog systems. We then provide details on our solution approach for query sampling.

\noindent \textbf{DeCAL Problem Formulation.} We consider a pool-based active learning setting for a $\LagrK$-class classification problem over an input data space $\LagrX$ and an output labeled space $\LagrY \in \{1,..., \LagrK\}$. We denote an initial labeled training set $\LagrD_L = \{(x_i, y_i)\}_{i=1}^{N_L}$, where $N_L$ is the length of the initial labeled training set, which are $i.i.d$ samples from the data space $\LagrD = \LagrX \times \LagrY$. A larger unlabeled set is represented as $\LagrD_U = \{(x_j, y_j)\}_{j=1}^{N_U}$, where $N_U$ is the length of the unlabeled set, and we denote the significant difference between the labeled and unlabeled set as $N_L \ll N_U$. Furthermore, given the $j$-th unlabeled sample $x_{j}$, there is no guarantee that the label space is present within the known distribution of the initial labeled set $\LagrD_L$.

In a typical deep active learning setting, a deep learning model $\LagrM_\theta$ is either initialized or pre-trained on the initial labeled set $\LagrD_L$. An acquisition function selects a batch of instances of size $b$ to form a query set $Q$ to feed to the oracle for labeling, where $\LagrD_L$ gradually increases and $\LagrM_\theta$ is re-trained over the newly acquired samples. This active learning cycle is repeated until the number of queries has reached the oracle's labeling budget, denoted as $B$. A salient challenge when leveraging active learning for real-world contexts comes when the AL model assumes the distribution of the unlabeled pool is similar to that in the labeled training set.

\subsection{Solution Overview} 
The architecture of our DeCAL approach is shown Figure~\ref{fig:decal_arch}. We first use a contextual encoder to train over $\LagrD_L$ using a supervised contrastive learning loss. Then, we calculate the confidence scores of each unlabeled sample $x_j \in \LagrD_U$ using a distance-based method based on its nearest neighbors in the labeled dataset. Finally, the $b$ samples with the highest confidence scores in $D_U$ are queried to the oracle for labeling. This process gets repeated until the learner has reached the oracle's labeling budget $B$. In the following subsections, we detail our DeCAL components.

\noindent \textbf{Supervised Contrastive Learning.} We employ contrastive learning~\citep{gunel2021supervised} learn suitable feature representations over a labeled set with limited samples. Compared to self-supervised contrastive learning approaches in which a model learns over the loss in comparisons between positive samples using data augmentation techniques~\citep{chen2020simple,misra2020self}, we perform the contrastive loss in a fully-supervised fashion by leveraging the label information from IND in the training set.
\textcolor{black}{We omit training with OOD instances due to the difficult and time-intensive task of collecting such instances which is difficult practice~\citep{winkens2020contrastive, xu2023contrastive}. In our work, we leverage supervised contrastive learning to learn suitable representations for open-set recognition~\citep{scheirer2012toward} of OOD instances in the unlabeled pool.}
Given a $\LagrK$-class classification problem for the initial labeled training set $\LagrD_L$ with an IND sample $x_i$ and its corresponding label $y_i$, the overall loss is computed as:

\begin{equation*}
    \LagrL = (1-\lambda)\LagrL_{CE} + \lambda \LagrL_{SCL},
\end{equation*}

where $\LagrL_{CE}$ is the categorical cross entropy loss over $\LagrK$ classes and $\lambda$ is a weighted-scalar hyperparameter term. $\LagrL_{SCL}$ is the supervised contrastive loss that is formulated as:

\begin{align*}
    \LagrL_{SCL} = & \sum_{i=1}^{N} - \frac{1}{N_{y_i} - 1} \sum_{p=1}^{N}\boldsymbol{\mathbbm{1}}_{i \neq p}\boldsymbol{\mathbbm{1}}_{y_i = y_p}  \\ 
    & \mathrm{log} \frac{\mathrm{exp}(\phi(x_i) \cdot \phi(x_p)/\tau)}{\sum_{n=1}^{N}\boldsymbol{\mathbbm{1}}_{i \neq n} \mathrm{exp}(\phi(x_i) \cdot \phi(x_n)/\tau)} \nonumber,
\end{align*}

where $N_{y_i}$ is the set of batched samples that belong to the same class as $y_i$, $\phi(x)$ is an encoder model that maps sample $x$ into a feature space, 
$\tau$ is the temperature factor, and $\boldsymbol{\mathbbm{1}}$ is an indicator function. Note that, for transformer models as the base encoder, this would be the output embeddings of the penultimate layer (e.g., last layer before softmax). In our study context, we evaluate the performance for intent classification accuracy and AL sampling using $\mathrm{MEAN}$ pooling. The contrastive learning loss is optimized to increase the cosine similarity of similar points together in the embedding space while pushing apart dissimilar clusters. We apply supervised contrastive learning on a base model over the initial labeled set $\LagrD_L$ for IND training. In our experiments, we set the temperature $\tau$ to 0.3 and scaling parameter $\lambda$ to 0.05.

\noindent \textbf{Distance-based Confidence Score.} Given a set of samples in the unlabeled pool, we aim to select a subset of instances that are most likely to fall within a class in the IND domain. Specifically, we employ a distance-based scoring function to represent the ``confidence'' of a given unlabeled sample belonging to a particular IND class. 

\textcolor{black}{To compute the distances between an unlabeled sample and all samples in the labeled training set, we employ a nearest neighbors algorithm to compute the confidence scores.} Formally, we denote $A(x_j) = \{(x_i, y_i)\}_{i=1}^{k}$ as the set of $k$ nearest neighbors from $\LagrD_L$ of $j$-th sample in $\LagrD_U$. Specifically, we use cosine similarity to retrieve the set of $k$ nearest neighbors from $\LagrD_L$. Then, a distance method scores the sample w.r.t. the classes of its nearest neighbors. The generalized scoring function is expressed as: 

\begin{align*}
    S(x_j) = d(x_j, A(x_j)),
\end{align*}
where $x_j$ is the $j$-th sample in $\LagrD_U$. Herein, we present two distance-based confidence scores that acquire candidate samples from the unlabeled pool based on its nearest neighbors, namely local density estimation~\citep{mandelbaum2017distance} and Mahalanobis distance~\citep{lee2018simple,podolskiy2021revisiting}. \\
\noindent \textbf{Local Density Confidence Score.} We leverage local density estimation~\citep{mandelbaum2017distance} to select a set of samples from $\LagrD_U$ by computing the local density based on the Euclidean distance between a point in the feature space and its $k$ nearest neighbors. A confidence score for the assignment of $x_j$ to a class $\hat{y}$ is computed as:

\begin{align*}
    S(x_j) = \frac{\sum_{i=1, y_i=\hat{y}}^{k} \mathrm{exp}(-||\phi(x_j)-\phi({x_i})||_2)}{\sum_{i=1}^{k} \mathrm{exp}(-||\phi(x_j)-\phi({x_i})||_2)}, 
    \\ \nonumber
\end{align*}

where $\phi(\cdot)$ is the embedding of labeled sample $x_i$ and unlabeled sample $x_j$. The interval of $S(x)$ is [0, 1], where scores closer to 1 indicate higher confidence that a sample point belongs to a given class. In our experiments, we denote DeCAL with local density confidence score as $\mathrm{DeCAL}_{\mathrm{DEN}}$. \\
\noindent \textbf{Mahalanobis Distance Confidence Score.} We implement the Mahalanobis distance confidence score~\citep{podolskiy2021revisiting}. Similar to the local density confidence score, we leverage cosine similarity to retrieve the top $k$ nearest neighbors from $\LagrD_L$ to create a set $A$. Then, the Mahalanobis distance confidence score is computed by:

\begin{align*}
    S(x_j) = \min_{y \in \LagrK}(\phi(x_j) - \hat{\mu}_y)^\top \hat{\Sigma}^{-1} (\phi(x_j) - \hat{\mu}_y),
\end{align*}

where $\hat{\mu}_y$ is the mean of the multivariate Gaussian distribution of class $y \in \{1, ..., \LagrK\}$ and $\hat{\Sigma}$ is the covariance matrix. The calculations of $\hat{\mu}_y$ and $\hat{\Sigma}$ are computed as:

\begin{align*}
    \begin{split}
    \hat{\mu}_y = \frac{1}{N_y} \sum_{y} \phi(x), 
    \end{split} \\
    \begin{split}
    \hat{\Sigma} = \frac{1}{N_L} \sum_{y} \sum_{i \in y} (\phi(x_i) - \hat{\mu}_y) (\phi(x_i) - \hat{\mu}_y)^{\top},
    \end{split}
\end{align*}

where $N_{y}$ is the number of training samples belonging to class $y$ and $N_{L}$ is the total number of training samples in the labeled set. In our experiments, we denote DeCAL with the Mahalanobis confidence score as $\mathrm{DeCAL}_{\mathrm{MAHA}}$. Since this score computes the embedding of samples in the penultimate layer of the encoder model, this approach can more appropriately avoid selecting large amounts of OOD instances during each AL iteration.

\noindent \textbf{DeCAL Sampling Procedure.} The overview of our DeCAL sampling procedure steps is detailed in Algorithm~\ref{alg:decal}. We first fine-tune a pre-trained model $M_{\theta}$ on a labeled dataset $\mathcal{D}_L$ with the weighted loss functions of cross entropy $\LagrL_{CE}$ and supervised contrastive learning $\LagrL_{SCL}$. We denote our the initial model at iteration $t=0$ as $M_{\theta_{t}}$. Within our DeCAL AL loop, we compute the nearest neighbors of each encoded sample $x_j$ from $\LagrD_U$ with all encoded labeled samples in $\LagrD_L$. We then leverage a distance-based measure from either Local Density Estimation or Mahalanobis Distance to compute the confidence scores of all unlabeled instances. Based on this, we acquire a batch of $b$ samples from $\LagrD_U$ with the highest confidence scores to form a query set $Q$ to feed to the oracle. The labeled set $\LagrD_L$ then gets updated with IND instances and discards the OOD instances. This process gets repeated with iteration of the model $M_{\theta_{t}}$ updated at $t = t+1$ until the total labeling $B$ exceeds the total query set $Q$. Finally, the final version of model $M_{\theta_{t}}$ is returned and performs intent classification on the unseen test set.

\begin{algorithm}[t]
\caption{DeCAL: Deep Contrastive Active Learning}
\begin{algorithmic}[1]
\Require Labeled set $\LagrD_L$, unlabeled pool $\LagrD_U$, model $\LagrM_\theta$, model encoder function $\phi(\cdot)$ acquisition size $b$, number of neighbors $k$, labeling budget $B$, total query set $Q$, current iteration $t$
\State Train a model $\LagrM_{\theta_{t=0}}$ on $\LagrD_L$ over the loss functions $\LagrL_{CE}$ and $\LagrL_{SCL}$
\While{$Q < B$}
    \For{$x_j$ in $\LagrD_U$}
        \State $A(x_j) \gets$ KNN$(\phi(x_j), \phi(\LagrD_L), k)$ \Comment{Compute nearest neighbors of $x_j$ in $\LagrD_L$.}
        \State $s_{x_j} \gets S(x_j)$  \Comment{Compute confidence score.}
    \EndFor
    \State $Q \gets \underset{x_j \in \LagrD_U}{\mathrm{argmax} s_{x_j}}, |Q| = b$ \Comment{Select $b$ instances with highest confidence scores.}
    \State $\LagrD_L \gets \LagrD_L \cup \{Q \setminus \LagrD_U\}$  \Comment{Update labeled set with newly acquired samples.}
    \State Train model $\LagrM_{\theta_{t+1}}$ on $\LagrD_L$ over $\LagrL_{CE}$ and $\LagrL_{SCL}$
    \State $t \gets t + 1$ \Comment{Update the AL iteration $t$.}
\EndWhile
\end{algorithmic}
\Return $\LagrM_{\theta_{t}}$ \Comment{Return an updated model for classification.}
\label{alg:decal}
\end{algorithm}

\subsection{Discussion and Challenges}
\noindent \textbf{Noise in Acquisition Phase.} A potential concern for filtering and detecting OOD samples is when there is a lot of \textit{noise} in the unlabeled pool. Specifically, noise can occur when OOD samples have similar embeddings to that of the IND labeled set. For example, if a task-oriented dialog system has a knowledge base to answer questions on the COVID-19 pandemic such as ``What is the treatment of Lopinavir/Ritonavir on the COVID-19 virus?", the embeddings of a query from another medically inclined topic such as HIV, which uses drugs such as Lopinavir/Ritonavir as a treatment mechanism, can fool or confuse the model into over confidently scoring the sample as IND in the feature space. Furthermore, the authors in~\citep{zhang-etal-2022-pre-trained} discussed the vulnerability of pre-trained Transformer models on IND-OOS tasks and empirically studied this challenge by constructing the BANKING77-OOS dataset. We remark that this can be extended for future works to determine effective methods for detecting OOD samples in the context of AL learning. 

\noindent \textbf{Large Unlabeled Pools.} Successful collaborations between humans and AI models (e.g., dialog systems) often requires timely and efficient processes. In the case of AL, creating acquisition functions to query the minimum amount of unlabeled samples that are also high quality to the human oracle is crucial for reducing the annotation budget and human workload. In real-world settings, however, large unlabeled pools are a general concern for acquisition functions when processing over all unlabeled and/or labeled samples. In our experiments, we observed that diversity and hybrid-based deep AL methods such as K-Means and BADGE, respectively, as well as DeCAL (at large values of $k$) take a longer time to compute during the acquisition phase compared to uncertainty based approaches. This requires practitioners to reproduce such methods on a GPU if time is a constraint. Furthermore, this forces human annotators to wait for long periods of time which could negatively affect their engagement and labeling experience.

\section{Adaptive Open-Set Active Learning}
\begin{figure}
    \centering
    \centerline{\includegraphics[width=\linewidth]{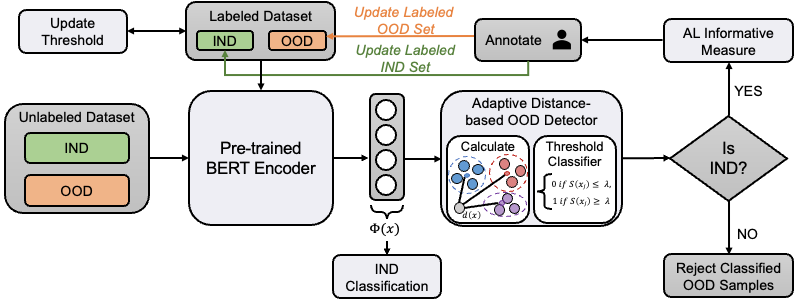}}
    \caption{Main Architecture of our AOSAL framework.}
    \label{fig:aosal_arch}
\end{figure}

In this section, we present our novel adaptive open-set AL (AOSAL) framework for robust task-oriented dialog systems (TODS) that couples an adaptive distance-based OOD detector with informativeness measures for efficient query sampling in the unlabeled pool. We display our main architecture in Figure~\ref{fig:aosal_arch}. In the following, we detail the problem formulation and the components of our AL framework.

\noindent \textbf{Problem Formulation.} We define a TODS problem for identifying user intents as a $\mathcal{K}$-class classification task. An IND labeled dataset $\mathcal{D}_L$ has an input space \(\mathcal{X}\) and a corresponding output label space \(\mathcal{Y} \in \{1, \dots, \mathcal{K}\}\) of \(\mathcal{K}\) IND classes, which are independently and identically distributed (i.i.d.) from $\mathcal{D}_L$. The full dataset is defined as $\mathcal{D}_L = \{(x_i, y_i)\}_{i=1}^{N_L}$, where $N_L$ is the length of the initial labeled training set. 

We denote an unlabeled dataset as $\mathcal{D}_U$ for the purposes of re-training the TODS over newly collected user intents. Formally, the unlabeled dataset is defined as $\mathcal{D}_U = \{(x_j)\}_{j=1}^{N_U}$, where $N_U$ is the length of the unlabeled set. We also denote $N_L << N_U$, highlighting the substantially larger pool of unlabeled dataset $\mathcal{D}_U$ compared to $\mathcal{D}_L$. In real-world AL scenarios, there often presents a distribution mismatch in the unlabeled pool due noisy, OOD class samples. Thus, we define our problem to an open-set AL in a pool-based setting, where the unlabeled pool contains a both IND and OOD input samples (i.e., $\mathcal{D}_U = \mathcal{X}^{IND} \cup \mathcal{X}^{OOD}$) with a label space $\mathcal{Y}^{IND}$ and $\mathcal{Y}^{OOD}$, respectively, and $\mathcal{Y}^{IND}$  $\cap$  $\mathcal{Y}^{OOD} = \emptyset$. In simple terms, a sample $x_j \in \mathcal{D}_U$ may belong to an IND or OOD class in the unlabeled dataset. 

Within the AL loop, an AL strategy queries a batch of samples of size $b$ from $\mathcal{D}_U$ to form into a query set $Q$, which can consist a mixture of IND and OOD samples (i.e., $Q = \mathcal{D}_{U}^{IND} \cup \mathcal{D}_{U}^{OOD}$). This query set is then fed to the human annotator (i.e., oracle) for labeling and updating the initial training set $\mathcal{D}_L$.

\subsection{Distance-based OOD Detector.} To address the challenge of efficiently utilizing annotation resources in AL contexts, we have developed a distance-based OOD detector. This detector classifies an unlabeled sample \( x_j \) as either in-distribution (IND) or out-of-distribution (OOD) based on an adaptive threshold. The classification decision is made according to the following rule:

\begin{align*}
    \text{Classify}(x_j) = 
    \begin{cases} 
    \text{\textbf{accept},} & \text{if } S(x_j) \leq \lambda, \\
    \text{\textbf{reject},} & \text{if } S(x_j) > \lambda
    \end{cases}
\end{align*}

where, \( \lambda \) is the threshold in the range [0, 1] and \( x_j \) denotes the \( j \)-th unlabeled sample in \( \mathcal{D}_U \).
The threshold separates IND samples, which score at or below the threshold, from OOD samples, which score above it. The scoring function \( S(x_j) \) is designed to measure the proximity of \( x_j \) to the nearest class in the labeled dataset \( \mathcal{D}_L \).

The scoring function \( S(x_j) \) is conceptualized to enhance the selection of IND samples from the unlabeled dataset \( \mathcal{D}_U \) by calculating the minimal distances between \( x_j \) and each class represented in \( \mathcal{D}_L \). It is defined as:

\begin{align*}
    S(x_j) = \min_{k \in \mathcal{K}} d(x_j, \mu_{x_k}),
\end{align*}

where, \( \mu_{x_k} \) represents the mean feature vector of class \( k \) from the set of classes \( \mathcal{K} \) in \( \mathcal{D}_L \). This approach ensures that the scoring function remains adaptable across various distance metrics, each potentially having different mathematical properties and score ranges.

To facilitate uniformity in classification regardless of the absolute scale of distance values, we normalize the scores to a [0, 1] range:

\begin{align*}
    S(x_j) = \frac{S(x_j)}{\max_{x_j \in \mathcal{D}_U}(S(x_j))}.
\end{align*}

This normalization not only standardizes the score across various distance metrics but also aligns with the thresholding approach to identify between IND and OOD samples. In our experiments, we utilize the Mahalanobis distance~\citep{podolskiy2021revisiting} and Wasserstein distance~\citep{frogner2015learning} to compute \( S(x_j) \), which are chosen for their robustness in capturing the geometric nuances of data distributions.

\noindent \textbf{Mahalanobis Distance.} The Mahalanobis distance has shown to be useful for classifying detecting OOD instances without the reliance on accessing OOD instances for training~\citep{podolskiy2021revisiting}. This distance method is a way to determine the closeness of a data sample to a set of data samples that belongs to a class $k$.

Given an unlabeled sample $x_j$ from $\mathcal{D}_U$, the Mahalanobis distance can be calculated as:

\begin{align*}
    d(x_j) = \min_{k \in \mathcal{K}}(\Phi(x_j) - \mu_{x_k})^\top \Sigma^{-1} (\Phi(x_j) - \mu_{x_k}), 
\end{align*}
where $\Phi(x_j)$ is the embedding of the unlabeled sample $x_j$, $\mu_{x_k}$ is the mean of the multivariate Gaussian distribution of class $k \in \{1, ..., \mathcal{K}\}$, and $\Sigma$ represents the covariance matrix. The calculations of $\mu_k$ and $\Sigma$ are computed as:

\begin{align*}
    \begin{split}
    \mu_{x_k} = \frac{1}{N_k} \sum_{k} \Phi(x), 
    \end{split} \\ 
    \begin{split}
    \Sigma = \frac{1}{N_L} \sum_{k} \sum_{i \in k} (\Phi(x_i) - \mu_{x_k}) (\Phi(x_i) - \mu_{x_k})^{\top},
    \end{split} 
\end{align*}
where $N_{k}$ is the number of training samples the class $k$ and $N_{L}$ is the total number of training samples in the labeled set. While the range of distances of the Mahalanobis distance is [0, $\infty$], we transform the ranges to [0, 1] using our normalization method.

\noindent \textbf{Wasserstein Distance.} 
Similarly, the Wasserstein distance calculates the minimal cost of transporting mass from the distribution of \(x_j\) to that of each class distribution $k$ where the cost is defined by the ground distance between the distributions ~\citep{frogner2015learning}.
Given an unlabeled sample $x_j$ from $\mathcal{D}_U$, the Wasserstein distance can be calculated as:

\begin{flalign*}
    S(x_j) = \arg \min_{k \in \mathcal{K}} W(\Phi(x_j), \mu_{x_k})
\end{flalign*}

\begin{align*}
    W(\Phi(x_j), \mu_k) &= \inf_{\gamma \in \Gamma(P_{\Phi(x_j)}, P_{\mu_{x_k}})} \\ \nonumber
    &\quad \int \|\Phi(x_j) - \mu_k\|_{2} \, d\gamma(\Phi(x_j), \mu_{x_k})\nonumber
\end{align*}

Here, \(\Phi(x_j)\) is the feature vector of \(x_j\), \(P_{\Phi(x_j)}\) and \(P_{\mu_k}\) represent the empirical distributions of \(x_j\) and class \(k\), respectively, and \(\Gamma(P_{\Phi(x_j)}, P_{\mu_k})\) contains all feasible joint distributions \(\gamma\) where the marginals are \(P_{\phi(x_j)}\) and \(P_{\mu_k}\). Wasserstein distances have a non-negative range [0, $\infty$], where 0 represents perfect similarity between distributions. These distances can be normalized to the range [0, 1].

\subsection{Adaptive Threshold}
Classifying OOD instances using a constant threshold value creates significant challenges in maintaining high OOD accuracy in real-world settings. This is particularly evident in newly collected unlabeled data in TODS applications, where IND and potential OOD samples can cause a distribution shift. Consequently, this can lead to high false positives (i.e., detecting OOD samples as IND) and ultimately negatively impact the annotation budget as more OOD samples are naturally acquired.
 
To address this, we implement an adaptive threshold mechanism controlled by a predefined false positive rate (FPR), which is essential for maintaining classification integrity under varying data conditions. The FPR is defined as the ratio of IND instances mistakenly classified as OOD to the total number of true negative instances. It is calculated as:

\begin{align*}
FPR = \frac{FP}{FP + TN},
\end{align*}
where $FP$ is the number of false positives, (i.e., IND samples incorrectly classified as OOD), and $TN$ is the number of true negatives, IND (i.e., samples correctly classified as IND).

To maintain system accuracy and adapt to new data, the adaptive threshold \( \lambda \) is adjusted based on the FPR, which is calculated as:
\begin{align*}
\lambda = FPR(\mathcal{D}_{\text{val}}, \alpha)
\end{align*}
where, $\mathcal{D}_{\text{val}}$ the validation set with a mixture of labeled IND and OOD samples (i.e., $\mathcal{D}_{\text{val}} = \mathcal{D}_{L}^{IND} \cup \mathcal{D}_{L}^{OOD}$), and \( \alpha \) is the predetermined FPR rate. The benefit of ensuring an adaptive threshold is consistent with the pre-defined FPR that mitigates the risk of the OOD detector from producing high false positives on the unlabeled dataset during AL acquisition. Furthermore, \( \lambda \) is dynamically calibrated to ensure that the proportion of false positives does not exceed \( \alpha \). This dynamic adjustment is conducted through a meticulous analysis of the model’s scoring outputs on each validation sample $x_{\text{val}} \in \mathcal{D}_{\text{val}}$. The threshold \( \lambda \) is then set such that:
\begin{align*}
    \alpha = \frac{|\{x_{val} \in \mathcal{D}_L : S(x_{\text{val}}) > \lambda \text{ and } y_{\text{val}} = 0\}|}{|\{x_{\text{val}} \in \mathcal{D}_L : y_{\text{val}} = 0\}|}, 
\end{align*}
where \( S(x_{\text{val}}) \) is the score function applied to each validation sample, and \( y_{val} \) indicates the sample's label, with a label of 0 signifying an IND sample. 

The validation set plays a crucial role in accurately updating the adaptive threshold for effective OOD detection in TODS. The informativeness metric derived from calculating uncertainty or diversity on the validation set is utilized to fine-tune the model and threshold. Furthermore, the validation set is continuously updated with newly annotated OOD samples, ensuring that the OOD detector remains up-to-date and capable of handling evolving data patterns. This mechanism enhances the robustness and reliability of TODS, enabling them to maintain high accuracy in OOD detection under varying situations and adapt to dynamic data shifts.

\begin{algorithm}[ht]
\caption{Adaptive Open-Set Active Learning with Distance-Based OOD Detection}
\begin{algorithmic}[1]
\Require Labeled IND dataset $D_L^{IND}$, labeled OOD dataset $D_L^{\text{OOD}}$, unlabeled pool $D_U$, validation set $D_{\text{val}}$, model $M_\theta$, encoder function $\Phi$, acquisition size $b$, labeling budget $B$, total query set $Q$, threshold function $FPR$, informativeness measure $U$, current iteration $t$.

\State Train $M_{\theta_{t=0}}$ on $\mathcal{D}_{L}^{IND}$ for multi-classification
\State $\lambda_{t=0} \gets FPR(D_{\text{val}}, \alpha)$ \Comment{Set initial threshold}

\While{$|Q| < B$}
    \For{each $x_j$ in $D_U$}
        \State $ \mu_{x_k} \gets \Phi(x_k)$, $k=\{1,...,\mathcal{K}\}$
        \State $s_{x_j} \gets S(\Phi(x_j), \mu_{x_k})$ 
        \If{$s_{x_j} \leq \lambda$} \Comment{IND label}
            \State  $A \gets \{(x_{j}^{IND}, \hat{y}_{j}^{IND})\}$
        \EndIf
    \EndFor
    \For{each $x_j$ in $A$}
        \State $Q \gets \underset{x_j \in U}{\mathrm{argmax}} U(x_j), |Q| = b$ \Comment{Select $b$ instances with highest informative scores.}
    \EndFor
    \State $D_L^{IND} \gets D_L^{IND} \cup \{Q^{IND} \setminus D_U\}$ \Comment{Update train set with acquired IND samples}
    \State $D_{\text{val}}^{\text{OOD}} \gets D_{\text{val}}^{\text{OOD}} \cup \{Q^{OOD} \setminus D_U\}$ \Comment{Update validation set with acquired OOD samples}
    \State Train the model $M_{\theta_{t+1}}$ on $D_L^{\text{IND}}$
    \State Update $\lambda$ on updated $D_{\text{val}}$
    \State $t \gets t + 1$
\EndWhile
\State \Return $M_{\theta_t}$, $\lambda_t$ \Comment{Return updated model and threshold}
\end{algorithmic}
\label{alg:aosal}
\end{algorithm}
\normalsize 

\noindent \textbf{AOSAL Sampling Procedure.} The overall AL sampling process for our proposed AOSAL framework is shown in Algorithm~\ref{alg:aosal}. We start by training a deep learning model $M_{\theta}$ on $\mathcal{D}_L$ at the initial iteration $t=0$ to obtain $M_{\theta_{t}}$. During the validation, we leverage our distance-based OOD detector that computes a score over samples on the validation set.  The normalized scores from the OOD detector are then used to set the initial threshold $\lambda_{t}$ based on a predefined FPR $\alpha$ over the validation set $\mathcal{D}_{\text{val}}$.

Within our AL loop, we extract the features for each unlabeled sample in $\mathcal{D}_U$ computed by $M_{\theta_{t}}$ as input to our OOD detector using a normalized distance-based function that computes the distance based scores for classification. After classifying the samples, we ignore the  classified OOD samples and focus on acquiring IND samples using informative measures (e.g., uncertainty, diversity). Following this, human annotators refine these classifications, and the resulting samples consisting of both IND and potential OOD are updated in either the IND train set or the OOD validation set.

The iteration of the model is updated at $t = t+1$, and the threshold is adjusted using the OOD detector with a controlled false positive rate (FPR) at $\alpha$. This process is repeated until the annotation budget $B$ is exhausted, ensuring continuous refinement of the model's performance and the threshold.

\section{User Intent Classification in Task-Oriented Dialog Applications}
In this section, we provide our experimental setup for open-set AL on benchmark NLP datasets and provide the main results of our AOSAL approach against baseline AL datasets.

\subsection{Experimental Setup}
In this section, we detail the experimental results of our AOSAL approach. In the following, we detail the dataset, baseline, and implementation details.

\subsubsection{Dataset Details}
We validated our AOSAL framework over NLP datasets related to topic classification and sentiment analysis. The statistics of these datasets are shown in Table~\ref{tab:dataset-statistics}. These datasets are integral for validating the model's efficacy in handling both IND and OOD samples within varied textual contexts. For topic classification, we test over the CLINC-Full~\citep{larson2019evaluation} dataset with 150 classes and Real Out-of-distribution Sentences From Task-Oriented Dialog (ROSTD)~\citep{gangal2020likelihood} dataset with 12 classes, which both include OOD samples. For sentiment analysis, we utilize the Stanford Sentiment Treebank (SST)-2~\citep{aslam2020novel} dataset with only 2 classes each for the positive and negative sentiments. Herein, we provide a detailed description of each dataset. 

\begin{table*}[ht]
\centering
\begin{tabular}{l c c c}
\hline
\textbf{Statistic} & \textbf{CLINC-Full} & \textbf{ROSTD}  & \textbf{SST-2}  \\ 
\hline \hline
Train & \multicolumn{1}{r}{16950} & \multicolumn{1}{r}{25218}  & \multicolumn{1}{r}{54577} \\ 
\hline
Valid & \multicolumn{1}{r}{2700} & \multicolumn{1}{r}{3537}  & \multicolumn{1}{r}{6822} \\ 
\hline
Test & \multicolumn{1}{r}{4050} & \multicolumn{1}{r}{5304}  & \multicolumn{1}{r}{6822} \\ 
\hline
\begin{tabular}[c]{@{}l@{}} OOD \\ samples \end{tabular}  & \multicolumn{1}{r}{1200}   & \multicolumn{1}{r}{4590}  & \multicolumn{1}{r}{0}  \\ 
\hline
\begin{tabular}[c]{@{}l@{}} \% of OOD samples \\ in unlabeled pool \end{tabular}  & \multicolumn{1}{r}{7.87\%} & \multicolumn{1}{r}{20.22\%} & \multicolumn{1}{r}{0\%}  \\ 
\hline
\begin{tabular}[c]{@{}l@{}} IND \\ classes \end{tabular} & \multicolumn{1}{r}{150} & \multicolumn{1}{r}{12} &  \multicolumn{1}{r}{2}   \\ 
\hline
\end{tabular}
\caption{Dataset statistics for CLINC-Full, ROSTD and SST-2.}
\label{tab:dataset-statistics}
\end{table*}

\noindent \textbf{CLINC-Full.} The CLINC-Full dataset was introduced by~\citep{larson2019evaluation} which is designed for intent classification across multiple domains such as banking, home, travel, and business. It contains a total of 23,700 queries, out of which 22,500 are in-distribution (IND) queries spanning 150 classes for intent classification tasks, and 1,200 are out-of-distribution (OOD) samples for out-of-scope prediction. This dataset is crucial for assessing the model's capability to classify complex, real-world user intents and includes numerous OOD scenarios to evaluate robustness in model performance. 

\noindent \textbf{ROSTD.} The Real Out-of-domain Sentences From Task-Oriented Dialog (ROSTD) dataset, proposed by ~\citep{gangal2020likelihood}, is designed for training and evaluating intent classification models in task-oriented dialog systems with a focus on out-of-distribution robustness. It contains 34,059 queries across 12 classes, including in-distribution queries and an additional 4,590 out-of-distribution samples curated with human annotations. The dataset aims to facilitate the development of more robust dialog systems capable of handling out-of-distribution utterances effectively.

\noindent \textbf{SST-2.} The Stanford Sentiment Treebank (SST-2)~\citep{aslam2020novel} is another well-established benchmark for sentiment analysis, particularly for tasks that involve considering sentence structure and sentiment polarity. It consists of 67,314 sentences for training, 855 for validation, and 1,821 for testing, all derived from movie review sentences on Rotten Tomatoes. Each sentence is labeled as positive, negative, or neutral. 

In our experiments, we set one dataset to the IND class and the other dataset to the OOD class. For instances where CLINC-Full and ROSTD are assigned to the IND class, we join the remaining OOD samples along with the assigned OOD dataset. 

\subsubsection{Baselines and Implementation Details.} We compare our approach against five AL baselines that include state-of-the-art approaches for different query strategies. Specifically, we test an uncertainty sampling method, namely $\mathrm{Entropy}$~\citep{joshi2009multi}, for which samples with the lowest confidence in the model's predictive probability are selected. For diversity sampling, we test our approach against $\mathrm{BERT-KM}$ from the works of~\citep{yuan-etal-2020-cold}, where they performs $k$-means clustering over the L2-normalized $\mathrm{BERT}$ embeddings to select diverse samples in the unlabeled feature space. For hybrid sampling, we compare our approach against $\mathrm{BADGE}$~\citep{Ash2020Deep}, which is known to be an AL state-of-the-art method. In addition to state-of-the-art AL methods, we include $\mathrm{CAL}$~\citep{margatina2021active} that selects ``contrastive'' unlabeled samples based on their feature similarity and divergent predictive probability. Lastly, we include $\mathrm{Random}$ sampling as a baseline for randomly acquiring instances in the unlabeled pool.

\subsubsection{Model Implementation and Hyperparameters.} We implement our approach using a pre-trained $\mathrm{BERT}$ model~\citep{kenton2019bert} from the HuggingFace library~\citep{wolf-etal-2020-transformers}, as the backbone model for each approach in our experiments, and integrated it in our Python environment using PyTorch 2.0 and PyTorch Lightning. While we opted to use BERT due to its reliable performance on natural language understanding tasks, our AOSAL framework can be extended to multiple model architectures for intent classification~\citep{liu2019roberta, lan2019albert, he2021deberta}. We train BERT using a batch size of 32, learning rate of $5e-5$, AdamW optimizer epsilon $1e-6$ and weight decay of 0.001, and embedding dimension of 768. For all datasets, we used a maximum sequence length of 256. We pre-trained the base model over 5 epochs on CLINC-Full and 1 epoch on ROSTD and SST-2. In the AL cycle, we use the newly acquired samples from $\mathcal{D}_U$ to fine-tune BERT over the updated labeled set $\mathcal{D}_L$. We ensure fair comparison among each AL method by evaluating them 5 times using a different random seed. Each experiment is run on an Nvidia A100 80GB GPU. We use the open source materials from~\citep{Huang2021deepal,Ash2020Deep,margatina2021active} to implement the baseline AL methods from their respective source code repository on GitHub.

For each dataset, we use 10\% of the train set as our initial labeled set \(\mathcal{D}_L\) and use 10\% of OOD samples and label them in the validation set for OOD detection. In addition, we set the noise ratio (i.e., percentage of OOD samples in the unlabeled pool) to 30\%. This noise ratio presents a realistic consideration of the amount of noise that can be present in the unlabeled pool. During each AL iteration, we fine-tune \(\mathcal{D}_L\) with newly acquired IND samples from the unlabeled pool \(\mathcal{D}_U\). We set the oracle labeling budget $B$ to 25\% percent of \(\mathcal{D}_U\) for a total number of 5 AL rounds. We pre-trained the base model over 5 epochs on CLINC-Full for training. We run experiments for each AL method 5 times over each dataset and report the average IND accuracy and the percentage of IND/OOD samples in the acquisition size $|Q|$ for each AL iteration. 

\subsection{Experimental Results}
In this section, we provide the experimental results of our AOSAL approach. This includes the main results, as well as an analysis testing the robustness of our approach.

\subsubsection{Main Results}
\begin{figure}
    \centering
    {\includegraphics[width=0.9\linewidth]{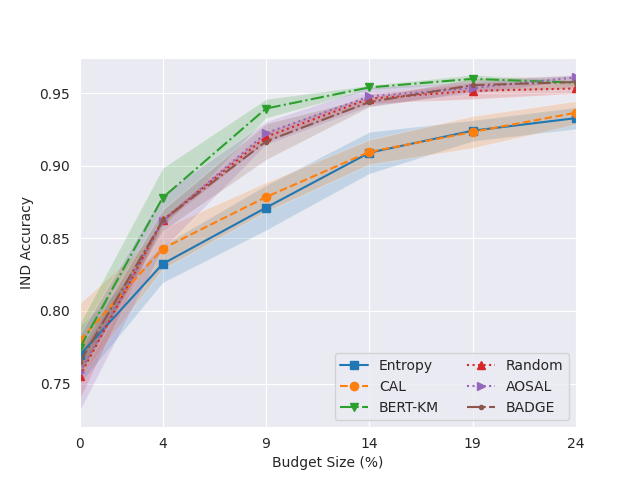}}
    \caption{CLINC (IND) and SST-2 (OOD) on IND test accuracy.}
    \label{fig:clinc-sst2-ind-acc}
\end{figure}

\begin{figure}
    \centering
    {\includegraphics[width=0.9\linewidth]{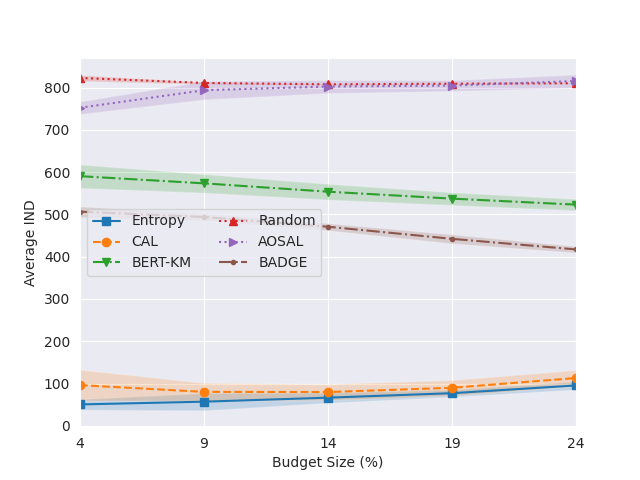}}
    \caption{CLINC (IND) and SST-2 (OOD) on acquired IND.}
    \label{fig:clinc-sst2-acq-ind}
\end{figure}

The main results over the CLINC-Full (IND) and the SST-2 (OOD) dataset are shown in Figures~\ref{fig:clinc-sst2-ind-acc} and~\ref{fig:clinc-sst2-acq-ind}. Figures~\ref{fig:clinc-sst2-ind-acc} and~\ref{fig:clinc-sst2-acq-ind} show the average test accuracy (90.1\% ($\pm 0.01$)) and the average acquired IND (661.38 ($\pm 6.66$)) of our AOSAL approach across all AL iterations compared to the baselines, respectively. When averaging across all AL budgets, our approach shows significant improvement in acquiring IND samples compared to Entropy (57.82 ($\pm 6.11$)). The relatively low test accuracy performance for uncertainty methods such as Entropy (87.3\% ($\pm 0.004$)) may be the result of selecting instances in the unlabeled pool that are least confident in its prediction, which causes Entropy to acquire more OOD instances, thus wasting the annotation budget.

In the scope of diversity- and hybrid-based methods, AOSAL shows comparable test accuracy performance to BADGE (90\% ($\pm 0.00$)) and BERT-KM (91.1\% ($\pm 0.01$)). While our AOSAL approach significantly shows higher acquired IND compared to BADGE (388.40 ($\pm 3.94$)) and BERT-KM (462.96 ($\pm 8.62$)), the high test accuracy results may indicate the benefit of acquiring a diverse set of samples in the unlabeled pool for improving model performance. In addition, CAL shows surprisingly low performance in both IND test accuracy (87.8\% ($\pm 0.01$)) and average acquired IND (76.56 ($\pm 10.65$)) when handling OOD instances from the SST-2 dataset.

Furthermore, AOSAL shows comparable results in acquired IND to Random sampling (676.71 ($\pm 2.32$)) and an improvement in IND test accuracy performance (89.8\% ($\pm 0.01$)). Since Random AL sampling follows a uniform distribution, it outperforms all baseline approaches when the amount of OOD instances in the unlabeled pool is considerably low (i.e., noise ratio at 30\%). Despite this, the acquired IND performance does not always translate to high IND test accuracy, as indicated in Figure~\ref{fig:clinc-sst2-ind-acc} (89.8\% ($\pm 0.01$)). This is because the samples acquired may not always be informative in terms of uncertainty and diversity for effectively improving model performance.

\begin{figure}
    \centering
    {\includegraphics[width=0.9\linewidth]{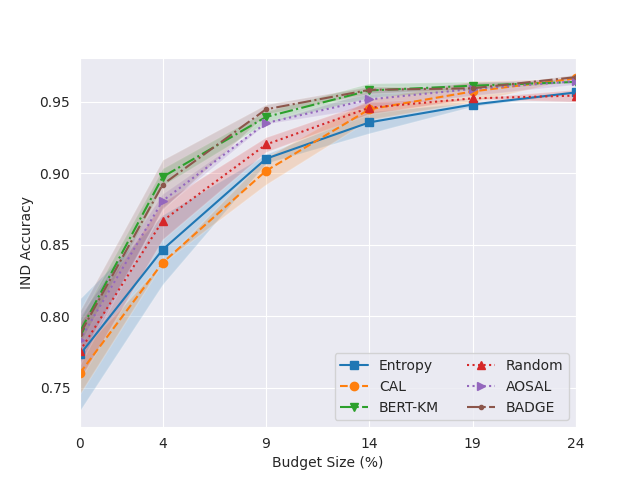}}
    \caption{CLINC (IND) and ROSTD (OOD) IND test accuracy.}
    \label{fig:clinc-rostd-ind-acc}
\end{figure}

\begin{figure}
    \centering
    {\includegraphics[width=0.9\linewidth]{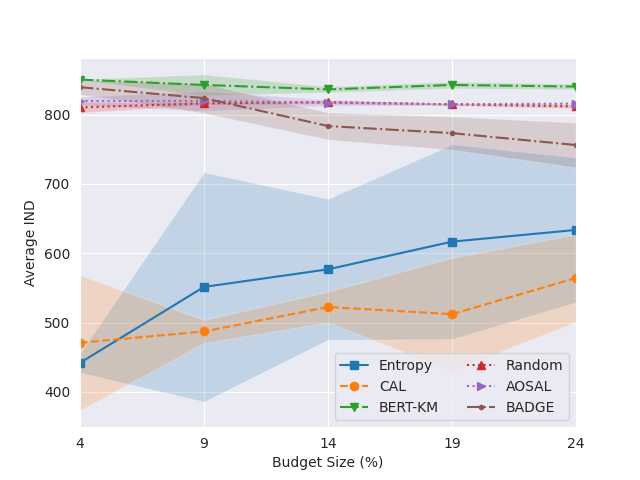}}
    \caption{CLINC (IND) and ROSTD (OOD) on acquired IND.}
    \label{fig:clinc-rostd-acq-ind}
\end{figure}

Similar results on the consistency of AOSAL are shown in Figure~\ref{fig:clinc-rostd-ind-acc} and Figure~\ref{fig:clinc-rostd-acq-ind}. AOSAL shows comparable average performance to the baselines across all AL iterations in terms of IND test accuracy (91.2\% ($\pm 0.01$)) in Figure~\ref{fig:clinc-rostd-ind-acc} and acquired IND (681.20 ($\pm 4.90$)) in Figure~\ref{fig:clinc-rostd-acq-ind}. Compared to the baselines such as Entropy (470.13 ($\pm 61.09$)), Random (678.52 ($\pm 2.28$)), and CAL (426.217 ($\pm 35.91$)), our AOSAL approach shows a higher amount of acquired IND averaged across all AL iterations. This in turn translates to comparable or higher accuracy on the IND test set. While the IND test accuracy results are comparable to other baselines such as BADGE (91.8\% ($\pm 0.01$)) and BERT-KM (91.8\% ($\pm 0.00$)), our AOSAL approach maintains a comparable accuracy as well as average acquired IND performance to BADGE (662.683 ($\pm 10.31$)) and BERT-KM (702.122 ($\pm 4.98$)) when encountering a variety of OOD instances in the unlabeled pool.

\subsubsection{Analysis} \label{sec:analysis}

\begin{figure}[ht]
    \centering
    \includegraphics[width=0.9\linewidth]{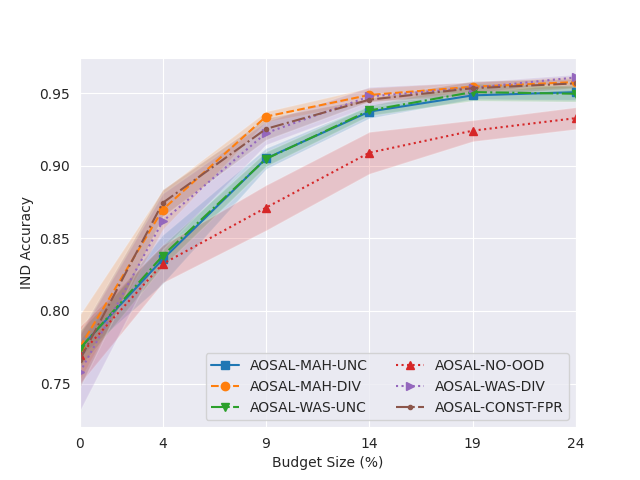}
      \caption{Ablation study on the IND test accuracy over the CLINC-Full (IND) and SST-2 (OOD) dataset using different AOSAL variants.}
      \label{fig:ablation}
\end{figure}

\noindent \textbf{Ablation Study.} We conduct an ablation study to check the AOSAL framework under varying budgets, analyzing how different distance metrics and OOD detection can influence IND accuracy. We compare six configurations of our framework, including AOSAL-CONST, which uses a constant threshold, and others such as AOSAL-NO-OOD, AOSAL-MAH-DIV, AOSAL-WAS-DIV, AOSAL-MAH-UNC, and AOSAL-WAS-UNC that use an adaptive FPR threshold, but differ in their application of Mahalanobis or Wasserstein distances and the incorporation of uncertainty and diversity metrics. To ensure fair and meaningful comparisons across all experimental settings, we utilize CLINC-Full as the IND data and SST-2 as the OOD data, with a fixed false positive rate (FPR) of 95\%. This standardization helps maintain consistent experimental conditions throughout the study. Figure~\ref{fig:ablation} shows that the configurations lacking OOD detection i.e., AOSAL-NO-OOD demonstrates a significant drop in the model's performance, highlighting the crucial role of effective OOD detection mechanisms in enhancing the overall accuracy of the system. This analysis confirms the robustness and versatility of our AOSAL framework in adapting to different operational constraints and validates the utility of advanced distance measures for OOD detection in the AL environment.

\subsubsection{Threshold Analysis}
We conducted a detailed threshold analysis to evaluate the impact of various FPR thresholds on IND accuracy. Our study systematically explored the performance implications of different FPR levels including 90\%, 95\%, and 97\% across multiple datasets. The dataset configurations, detailed in Table~\ref{tab:fpr}, included CLINC-Full as the IND dataset paired with ROSTD and SST-2 as OOD datasets. These combinations were selected to rigorously evaluate the robustness of our AOSAL approach across diverse scenarios. The results clearly indicate that the IND accuracy is sensitive to the FPR threshold set. For the CLINC-Full and ROSTD dataset configuration, the IND accuracy peaks at a 97\% FPR setting, suggesting a balanced threshold that avoids excessive false positives while maintaining a high detection rate of in-domain samples. Conversely, tightening the FPR to 95\% shows a slight dip in accuracy, which could imply an over-restriction misses some IND instances. A similar trend is observed in the CLINC-Full and SST-2 dataset configuration, reinforcing the importance of carefully calibrating the FPR threshold according to specific dataset characteristics and operational requirements. This analysis underscores the significance of the AOSAL's adaptability to different operational scenarios. By systematically evaluating various FPR thresholds, we can identify the optimal setting that balances the trade-off between maintaining high in-domain accuracy and minimizing false positives. 

\begin{table}[ht]
\centering
\scalebox{1.15}{
\begin{tabular}{c|c|c}
\hline
\multicolumn{1}{l|}{} & \multicolumn{2}{c}{\textbf{IND ACC (\%)}} \\
\hline
\multicolumn{1}{l|}{\textbf{FPR (\%)}} & \textbf{\begin{tabular}[c]{@{}c@{}}CLINC (IND)\\ ROSTD (OOD)\end{tabular}} & \textbf{\begin{tabular}[c]{@{}c@{}}CLINC (IND)\\ SST-2 (OOD)\end{tabular}} \\
\hline
\hline
\textbf{90} & 95.71 ($\pm 0.00$) & 95.28 ($\pm 0.01$) \\
\hline
\textbf{95} & 95.93 ($\pm 0.01$) & \textbf{96.14} ($\pm 0.01$) \\
\hline
\textbf{97} & \textbf{96.15} ($\pm 0.00$) & 95.31 ($\pm 0.00$) \\
\hline
\end{tabular}
}
\caption{IND accuracy at different FPR thresholds for CLINC-Full (IND), ROSTD (OOD), and SST-2 (OOD).}
\label{tab:fpr}
\end{table}

\section{Discussion}
\noindent \textbf{Sensitivity to Hyperparameters.} One of the key challenges of our AOSAL framework is its dependence on hyperparameter settings. The choice of hyperparameters such as adaptive threshold for FPR and informative parameters is critical for achieving maximal learning efficiency. However, reaching this balance is by nature difficult since this directly affects the framework’s performance in correctly distinguishing OOD samples. Getting the wrong values for hyperparameters leads to either underconfidence or overconfidence in OOD instances and hence the model's overall performance. Future works can be directed towards implementing more intelligent adaptive hyper-parameter tuning methods that are sensitive to changes in the data environment. 

\noindent \textbf{Model Performance with Sparse Data.} Another critical limitation arises when there is a lack of data availability. With few input data points, our framework cannot generate and calibrate the right distance metrics for OOD detection. This can hinder the accurate classification and enhancement of OOD detection, especially in the initial stages of training the model. There are potential ways to tackle these challenges, such as improving data augmentation methods and the use of synthetic data generation to help improve the model’s performance despite starting with minimal initial data.

\noindent \textbf{Scalability in Human-in-the-loop Setting.} While oracles enable AI models of TODS to train more efficiently with fewer samples via annotations, this process is not always scalable for annotators. This challenge in a human-in-the-loop setting is particularly evident when oracles provide a significant number of annotations for OOD samples within each AL round due to large unlabeled pools. Alternatively, previous works have created modeling approaches in other domains such as computer vision~\citep{ning2022active, yang2024not, safaei2024entropic} that train over both IND/OOD samples and AL sampling techniques for automatically extracting OOD samples in the unlabeled pool. Consequently, this effectively reduces the number of annotations the oracle provides.

In this section, we presented AOSAL which is an AL framework that aims to improve the efficiency and effectiveness of TODS. AOSAL combines a distance-based OOD technique with an adaptive FPR threshold and an informativeness measure based on uncertainty and diversity. This integration enables AOSAL to improve the classification of IND and OOD samples and thus focuses primarily on the most useful IND examples from an unlabeled data pool for training. The experimental analysis we have conducted shows that AOSAL is highly effective for dealing with complex datasets in comparison to traditional active learning techniques. These real-world applications have demonstrated the practical usefulness and effectiveness of the framework in enhancing not only the robustness but also the accuracy of intent classification in TODS by the AOSAL framework’s ability to selectively acquire high-value IND training samples.

In future work, one can investigate advanced data augmentation and synthetic data approaches to facilitate training in data-deficient scenarios and design adaptive hyperparameter optimization of the system’s responsiveness to data variability. 
\chapter{Trustworthy and Factual Dialogs}
\label{CH_Trustworthy}
\begin{figure}[t]
    \centering
    \includegraphics[width=0.8\textwidth]{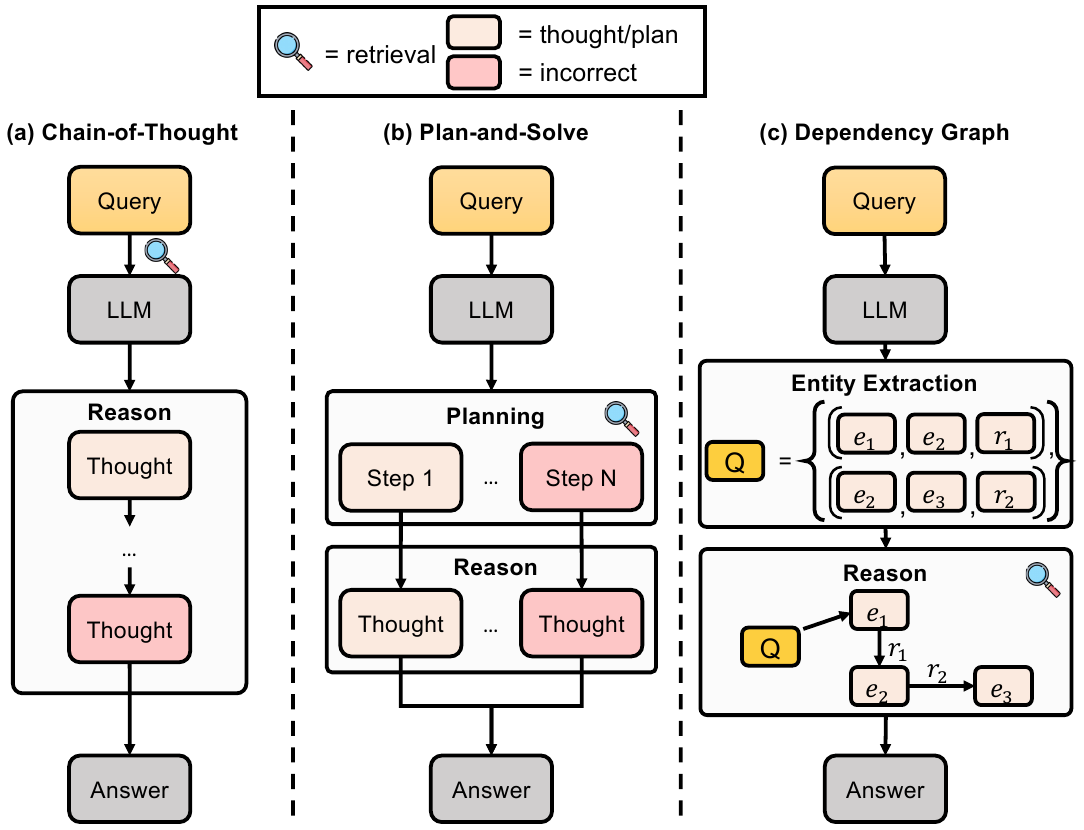}
    \caption{Comparison of the reasoning steps in multi-hop ODQA settings: Chain-of-Thought (a), Plan-and-Solve (b), and our proposed Multi-Hop Dependency Graph (c).}
    \label{fig:comparison}
\end{figure}

In this section, we present our solution approach for Trustworthy and Factual Dialogs. Herein, we study the major challenge of language models consistently providing factual responses, particularly in the application setting of multi-hop open-domain question answering (ODQA). To address this challenge, we present a prompting approach for query decomposition of complex queries viz., Multi-Hop Dependency Graph (MoDeGraph). Our MoDeGraph approach is designed for LLMs to extract and model the relationships between entities in complex questions for effective question decomposition. Figure~\ref{fig:comparison} shows the comparison of the Chain-of-Thought and Plan-and-Solve prompting approaches with our MoDeGraph approach, where we utilize the entity relationships generated from the LLMs in the form of triples to construct an acyclic dependency graph. The LLM then utilizes this graphical dependency structure to perform coherent and human-like multi-step reasoning.

Our MoDeGraph approach is inspired by the works of~\cite{lewis1993defining} that describes the human cognitive process of higher-order thinking for identifying entity relationships in complex tasks. Based on the dependency graph, our approach creates an efficient multi-hop QA pipeline that interleaves a retriever with entity pairs for retrieving and answering over non complex subqueries. We demonstrate our approach against conventional prompting approaches such as Chain-of-Thought (CoT)~\citep{wei2022chain} on several benchmark multi-hop ODQA datasets. In the following, we detail the main components of our MoDeGraph approach.

\section{Multi-Hop Dependency Graph}
\begin{figure*}[ht]
    \centering
    \includegraphics[width=\textwidth]{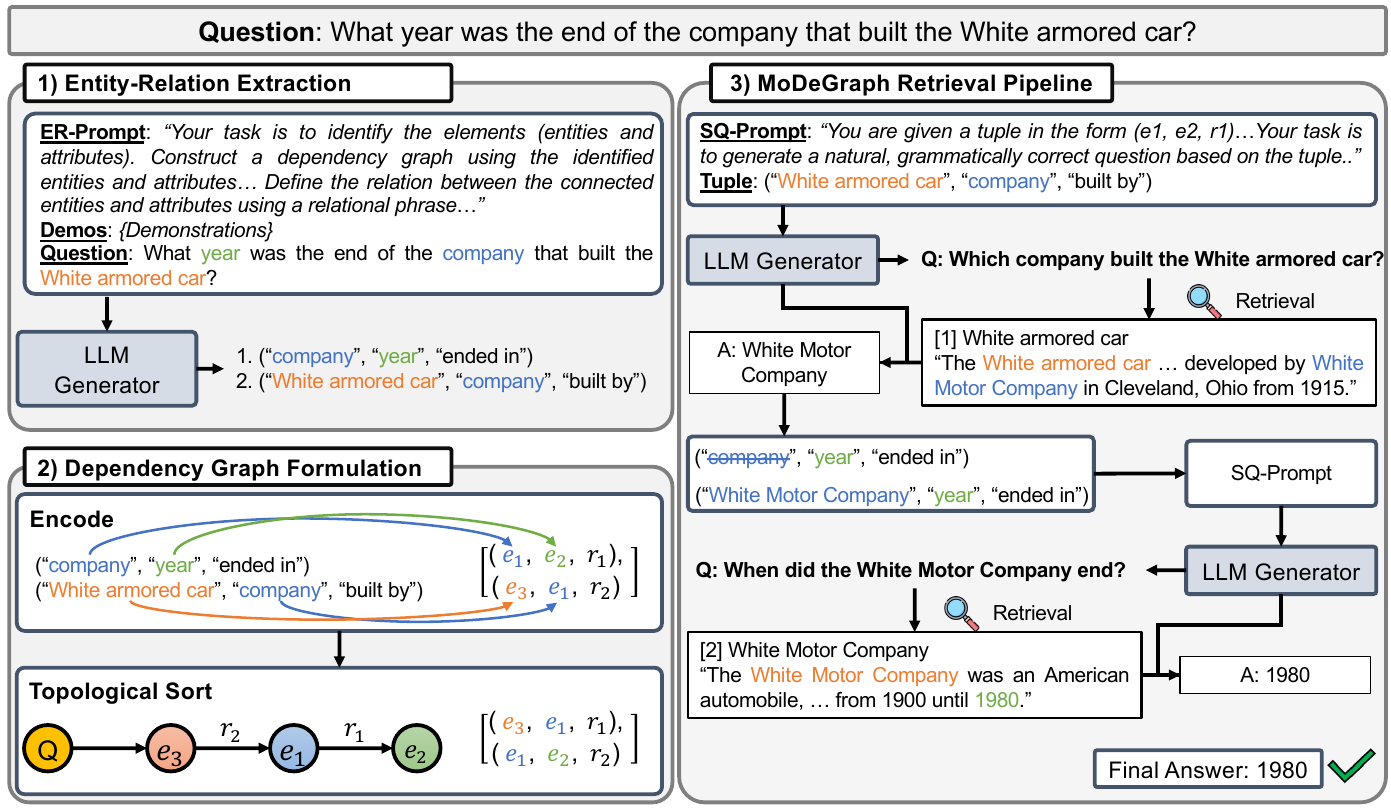}
    \caption{Main architecture of our MoDeGraph approach. In (1), we prompt the LLM to identify and extract entity-relations in the form of a dependency graph. A dependency graph is then formalized in (2) via textual encoding of entities and relations, then sorted using topological sort for sequential multi-step reasoning. Our MoDeGraph pipeline in (3) aims to perform retrieval over the decomposed queries until a final answer is reached.}
    \label{fig:modegraph-arch}
\end{figure*}

In this section, we propose our novel prompting approach viz., MoDeGraph, that enables LLMs to extract and model the relationships between entities in complex queries in the form of an acyclic dependency graph. The overview of our MoDeGraph approach is outlined in Figure~\ref{fig:modegraph-arch}. In the following, we describe an overview of our approach, and detail the individual components of our MoDeGraph approach for disentangling multi-hop queries and providing factual answers in ODQA settings.

\subsubsection{Overview}
Given a zero-shot learning setting in the task of MHQA in open-domain settings, we aim to find a reasonable approach to decompose complex queries to generate a factual answer. Given a question $Q$, we first prompt the model to identify and extract relevant entities and relationships between entity pairs in the form of a dependency graph (Section~\ref{sec:er-extraction}). The intuition is that, when encountering complex tasks, humans naturally perform the cognitive process of higher-order thinking that goes beyond identifying explicit and implicit entity concepts and identifying relationships between them~\cite{lewis1993defining}. Thus, we aim to steer the model to generate a set of triples (i.e., (``entity-1'', ``entity-2'', ``relation'')) for decomposing the input question into subqueries suitable for single-hop QA. We then encode the set of the triplets that were generated from the model and formulate our dependency graph (Section~\ref{sec:dg-formulation}). By considering the order of subquestions, we perform topological sorting over the encoded entity-relation triplets to identify the sequential steps needed to solve the original question. After building our dependency graph that models the order of encoded triplets, we then perform a series of retrieval interleaved with each triplet (Section~\ref{sec:ir}). Specifically, we prompt the model to generate a valid subquery for each triplet. We then retrieve the top-$k$ set of documents and prompt the model to answer the given subquery. Lastly, we prompt the model with the original queries and set of intermediate subqueries and answers to generate a final answer. The overview of this process for our MoDeGraph approach for inference is shown in Algorithm~\ref{alg:modegraph-algo}.

\begin{algorithm}[t]
\caption{MoDeGraph Inference}
\begin{algorithmic}[1]
\Require Language Model $LM$, Retriever $R$ \\
\Input: Question $Q$, Subquery set $S$, Sub-answer set $A$, Entity-Relation Prompt $P_{ER}$, Subquery Generation Prompt $P_{SQ}$, Answer Prompt $P_{A}$ \\
\Output: Answer $Z$
\State $D \gets LM(P_{ER}, Q)$ \Comment Entity-relation extraction
\For{$d \in D$}
    \State $D' \gets encode$-$entities(d)$ \Comment{Encode entity-relations}
\EndFor
\State $G \gets topological$-$sort(D')$ \Comment{Topological sort}
\For{$g \in G$}
    \State $sq \gets LM(P_{SQ}, g)$
    \State $T_{sq} = R(sq, g, C)$
    \State $sq \gets LM(P_A, T_{sq}, sq)$
    \State $S \gets S \cup sq$,  $A \gets A \cup sa$ \Comment{Update sets}
\EndFor
\end{algorithmic}
\Return $Z \gets LM(P_{A}, Q, S, A)$ \Comment{Return final answer}
\label{alg:modegraph-algo}
\end{algorithm}

\subsubsection{Entity-Relation Extraction} \label{sec:er-extraction}
In the context of open-domain QA, where the task is answer a given question $Q$ from a vast collection of unstructured documents (e.g., Wikipedia), $Q$ entails a set of entities, denoted as $E = (e_1, e_2, ..., e_N)$, that is related to categorizes such as people, places, organizations, and time. Natural language queries are formed for humans/models to examine relationships between entities within a linguistic context, in which the set of relations is denoted as $R = (r_1, r_2, ..., r_M)$. For disentangling multi-hop queries with multiple entity-pair relationships, we construct an entity-relation prompt $P_{ER}$ for enabling the model to extract entities related to the given question and derive relationships between them in the form of $(e_1, r_1, e_2)$. For example, a simple question such as ``\textit{Who is the mother of Stevie Wonder?}'' can have the form of (``\textit{Stevie Wonder}'', ``\textit{son of}'', ``\textit{mother}''), where ``\textit{Stevie Wonder}'' and ``\textit{mother}'' are the entities $e_1$ and $e_2$, respectively, and ``\textit{son of}'' is the relationship $r_1$ between $e_1$ and $e_2$. For complex questions that require multi-hop reasoning, we denote a dependency graph $D = LM(P_{ER}, Q)$, that is the LLM function call that returns the relevant entity-pair relation triples needed for answering the original question.

\subsubsection{Dependency Graph Formulation} \label{sec:dg-formulation}
Given a dependency graph $D$ that is comprised of a set of entity-pair relationships, we aim to encode the entities and relations and construct an acyclic directed graph (DAG) $G$. First, each triplet $d \in D$ is encoded a with a unique entity and relation ID to form a set $D'= \{(e,r,e') | e, e' \in E, r \in R\}$, where $e$ and $e'$ are the set of source and target entities, respectively, and $r$ is the set of relational phrases connecting the two entities (e.g., is in, was in, compared to). We then perform topological sort over $D$ for planning the sequence of steps (subqueries) provided to the model for solving the original question. This aims to reduce erroneous (or redundant) reasoning step during intermediate model generation. The construction of our dependency graph forms an acyclic graph where each entity has either in-degree or out-degree edges (relationships). The dependency graph is formalized as: $G = Q \rightarrow e_1 \xrightarrow{r_1} e_2 \xrightarrow{r_2} ... \xrightarrow{r_M} e_N$. Given the broad range of natural language queries in ODQA, we consider some questions which may have a disjoint (i.e., no common edges or nodes in the graph), such as ``\textit{Which started first, Arthur's Magazine or First for Women?}''. The dependency graph will be in the form of: $G = Q \rightarrow e_1 \xrightarrow{r_1} e_2, Q \rightarrow e_3 \xrightarrow{r_2} e_4$. Questions which may have disjoint DAGs such as comparing two entities presents no particular ordering, which enables the topological sort to perform well on both.

\subsubsection{MoDeGraph Retrieval Pipeline} \label{sec:ir}
Given a triple $g$ from an acyclic depdendency graph $G$, we aim to perform single-hop QA by retrieving a set of relevant documents from a corpus $C$ using natural language queries. We first prompt the model to generate a logical subquery, computed as: $sq = LM(P_{SQ}, g)$, that is reflective of the relationship between entities in a given triple $g$. We then integrate a retrieval augmented generation model (RAG) in which the retriever interleaves the with triple $g$ and natural language subquery $sq$ for answering the subquestion. The retriever model $R$ returns top-$k$ most relevant documents to $sq$, which is computed as: $T_{sq} = R(sq, g, C)$. The model is then prompted with the concatenated context from $T_{sq}$ and subquery to compute a sub-answer such as the following: $sa = LM(P_A, T_{sq}, sq)$. The set of subqueries and sub-answers are updated in sets $S$, and $A$, respectively. Considering the sequence of $G$, we update the answer from the target entity in a given subquery triplet $g$ to the proceeding triples with matching source entities. This structure ensures ``latent'' entities are answered for solving the proceeding subquery with sufficient information. For instance, if we consider the example acyclic dependency graph $G=$ [(``\textit{White armored car}'', ``\textit{company}'', ``\textit{built by}''), (``\textit{company}'', ``\textit{year}'', ``\textit{ended in}'')] from Figure~\ref{fig:modegraph-arch}, the subanswer of the latent target entity ``\textit{company}'' (Sub-answer is: ``\textit{White Motor Company}'') in the first tuple updates the source entity in the second tuple to take the form: (``\textit{White Motor Company}'', ``\textit{year}'', ``\textit{ended in}''). This process is repeat until our MoDeGraph approach has traversed through the dependency graph. Finally, a final answer is generated using the set of intermediate subquestions $S$ and sub-answers $A$ as well as the original question $Q$ to compute: $Z = LM(P_{A}, Q, S, A)$. The full pipeline of our MoDeGraph prompt approach is shown in Figure~\ref{fig:modegraph-arch}.

\section{Factual Answering in Multi-hop QA Scenarios}
In this section, we validate our MoDeGraph prompt approach for multi-hop QA. We first detail our experimental setup related to datasets, evaluation metrics, baseline prompts, as well as base models and implementation details. We then present our main results across all model sizes and benchmark QA datasets.

\subsection{Experimental Setup}
\noindent \textbf{Datasets and Evaluation Metrics.}
We evaluate our proposed MoDeGraph approach across four widely used benchmarks for multi-hop and knowledge-intensive QA: HotpotQA~\cite{yang2018hotpotqa}, 2WikiMultiHopQA~\cite{ho-etal-2020-constructing}, and MuSiQue~\cite{trivedi2022musique}. In addition, we also evaluate MoDeGraph and other prompting methods on the NaturalQuestions~\cite{kwiatkowski2019natural} single-hop QA dataset. These datasets collectively span diverse reasoning phenomena—ranging from compositional subquestion resolution and entity linking to abstract strategy inference. To ensure consistency in evaluation and to control for inference cost, we randomly sample 500 validation instances per dataset. We report two main metrics: \textbf{Exact Match (EM)} for holistic answer evaluation and \textbf{F1 Score} for fine-grained answer evaluation. EM evaluates whether the predicted answer string exactly matches any reference answer. F1 score computes the harmonic mean of precision and recall, which both calculates the word overlap between the predicted and reference answers, providing a finer assessment of predicted answer quality compared to simple metrics. 

\noindent \textbf{Baselines.} 
We compare MoDeGraph (MDG) against a comprehensive suite of prompting-based baselines commonly used in multi-hop and open-domain QA tasks. We solely focus on testing our approach with techniques that do not require language model re-training or fine-tuning. These include Direct Prompting (DP) that performs a standard zero-shot QA~\cite{brown2020large}. For instruction prompt approaches that elicit reasoning from LLMs, we utilize Zero-Shot CoT (ZS-CoT)~\cite{kojima2022large} and Plan-and-Solve (PS)~\cite{wang-etal-2023-plan} with retrieval. ZS-CoT prompting entails instructing the LLM to ``think step-by-step'', while PS prompting instructs the LLM to first ``understand the problem and devise a plan to solve the problem'', then ``carry out the plan and solve the problem step by step.'' We also compare our MoDeGraph approach against prompt approaches for question decomposition, namely Self-Ask (SA)~\cite{press-etal-2023-measuring}. The SA prompt follows in-context demonstrations of asking decomposed follow-up questions with immediate answers until the final answer has been reached. In our experiments, we set the number of demonstrations to four across all datasets.

\noindent \textbf{Models and Implementation Details.} In our experiments, we follow the ``retrieve-then-read'' pipeline for knowledge intensive tasks by implementing a two-stage setup consisting of document retrieval given either the original query or subquery and answer generation. For document retrieval, we build a FAISS~\cite{douze2024faiss} search index using Sentence-BERT~\cite{reimers-gurevych-2019-sentence} embeddings to compute dense similarity scores between questions and document passages. At inference time, we retrieve the top-$k$ documents per question/subquestion, where $k{=}3$. For each dataset, we use the corresponding Wikipedia snapshot released by prior work, ensuring fair retrieval under dataset-specific constraints. For answer generation, we evaluate MoDeGraph along with the aforementioned prompt baselines using multiple LLMs as back-end generators which include LLaMA-3~\cite{grattafiori2024llama} 8B-Instruct and 70B-Instruct. We performed greedy decoding sampling by setting the temperature $T{=}0$ for all baselines and variants. All models are prompted to return a final answer as a short phrase or single word to align with the evaluation format of multi-hop QA datasets.

\noindent \textbf{Prompt Examples}
We use the prompts shown in Figures~\ref{fig:dg-prompt}, \ref{fig:query-prompt}, and~\ref{fig:answer-prompt}. The prompt used to generate a dependency graph first identifies the entities and attributes from the input question. A dependency graph is then generated with these entities and attributes, and each dependency is represented as a triple (element 1, element 2, relation). For each dependency in the graph, a subquery is generated. The prompt used for this task explicitly asks the model to generate a clear and concise question from the entity-relation triple. Finally, the subquery answering prompt asks the model to answer the query from the given input context.

\begin{figure}[!ht]
    \centering
    \noindent\fbox{%
        \parbox{0.95\linewidth}{%
            \textit{You are given a question. Your task is to identify the elements (entities and attributes). Construct a dependency graph using the identified elements and considering their logical order in answering the question. Define the relation between the connected elements using a relational phrase (e.g., is in, was in, compared to, etc). Represent each dependency as a triple in the form ('element 1', 'element 2', 'relation'). Output only a Python list D of triples.\\ \\
            Demonstrations:\\
            \{demos\}\\ \\
            Question: \{question\}\\
            Answer:
        }
    }
    }
    \caption{The prompt used to extract entity relationships and create a dependency graph.}
    \label{fig:dg-prompt}
\end{figure}

\begin{figure}[!ht]
    \centering
    \noindent\fbox{%
        \parbox{0.95\linewidth}{%
            \textit{You are given a tuple in the form (e1, e2, r1), where: e1 is an entity, r1 is the relationship between e1 and e2, and e2 is a general category. Your task is to generate a natural, grammatically correct question based on the tuple. The question should ask about e2, using the information from e1 and r1. Keep the wording clear and concise. If needed, slightly rephrase the relationship (r1) to make the question sound natural. Only output the question — no explanations, comments, or reasoning. \\
            T: \{tuple\} \\
            Question: 
        }
    }
    }
    \caption{The prompt used to generate a subquery (subquestion) for a dependency in the graph. It takes a triple of entity-relationships as input.}
    \label{fig:query-prompt}
\end{figure}

\begin{figure}[!ht]
    \centering
    \noindent\fbox{%
        \parbox{0.95\linewidth}{%
            \textit{Answer the question based on the context below. Keep the final answer short and concise. Use only one word or short phrase answers. \\
            Context: \{context\} \\
            Question: \{sub query\} \\
            Answer: 
        }
    }
    }
    \caption{The prompt used to answer a subquery. The inputs are the retrieved context and the subquery to be answered.}
    \label{fig:answer-prompt}
\end{figure}

\renewcommand{\arraystretch}{1.2}
\begin{table}[!ht]
\centering
\scalebox{0.7}{
\begin{tabular}{p{7em}lcccccc} 
\toprule
&{\bf Dataset } &  DP & ZS-CoT & SA & PS & MDG \\
\toprule
\multirow{5}{*}{\begin{tabular}[c]{@{}l@{}}\bf LLaMA-3-8B-  \\ \bf Instruct\end{tabular}} & HotpotQA & 23.40/36.50 & 23.80/35.70 & 8.20/15.50 & 20.60/35.00 & \textbf{25.40}/\textbf{37.40} \\
& MuSiQue & \textbf{7.80}/\textbf{15.40} & 7.40/14.20 & 6.00/13.20 & 6.80/14.10 & 6.20/12.40 \\
& 2WikiMultiHopQA & 13.60/18.50 & 15.20/20.60 & 18.60/21.80 & 10.20/16.60 & \textbf{21.80}/\textbf{29.80} \\
& NaturalQuestions & 14.80/36.00 & 14.00/35.30 & 9.60/20.10 & 13.20/\textbf{36.80} & \textbf{18.60}/35.60 \\
\cmidrule{2-7}
& Average & 14.90/26.95 & 15.10/26.45 & 10.60/17.65 & 13.90/25.62 & \textbf{18.00}/\textbf{28.80} \\
\midrule
\multirow{5}{*}{\begin{tabular}[c]{@{}l@{}}\bf LLaMA-3-70B-  \\ \bf Instruct\end{tabular}} & HotpotQA & \textbf{31.20}/\textbf{45.00} & 28.40/42.60 & 21.00/35.70 & 27.80/40.90 & 30.20/40.40 \\
& MuSiQue & 11.80/20.40 & 11.60/18.70 & 11.00/23.20 & 9.60/17.00 & 7.60/12.50 \\
& 2WikiMultiHopQA & 25.40/32.30 & 17.40/22.90 & 30.60/36.20 & 13.60/19.10 & \textbf{43.00}/\textbf{47.30} \\
& NaturalQuestions & 18.40/\textbf{41.10} & 17.80/40.20 & 16.40/31.70 & 20.00/46.30 & \textbf{22.20}/38.30 \\
\cmidrule{2-7}
& Average & 21.70/\textbf{34.70} & 18.80/31.10 & 19.75/31.70 & 17.75/30.82 & \textbf{25.75}/34.63 \\
\bottomrule
\end{tabular}
}
\caption{Comparison of baseline prompting approaches and our MoDeGraph (MDG) approach using EM and F1 scores (in \%) across the HotpotQA, MuSiQue, 2WikiMultiHopQA, and NaturalQuestion datasets, and the average scores among them.} 
\label{tab:main-results}
\end{table}

\subsection{Experimental Results}
The main results are presented in Table~\ref{tab:main-results}. Our MoDeGraph approach (MDG) consistently outperforms the other prompt approaches on all multi-/single-hop datasets, showing an increase in average QA performance of +2.90/+1.85 to the highest average EM/F1 across the other baselines. Specifically, our MDG approach on LLaMA-3-8B-Instruct nearly outperforms all baseline methods for EM/F1, while showing competitive performance on LLaMA-3-70B-Instruct. The results allude to the effectiveness of our approach to decomposing complex questions and performing reasoning via multi-hop dependency graphs. Although traditional prompt approaches such as DP may perform well on QA tasks for larger model sizes (70B-Instruct), as evident on datasets such as HotpotQA (EM/F1) and NaturalQuestions (F1), the low performance on smaller models may indicate LLMs struggle to capture sub-context and overall comprehend the underlying question. Similar findings are shown for prompt approaches such as ZS-CoT, SA, PS, in which the lack of dominating QA performance may stem from erroneous and redundant intermediate steps for solving the underlying question. 

Furthermore, retrieval context plays a crucial component in the performance of ODQA. Approaches such as DP, ZS-CoT, and PS leverage retrieval over the original, complex input question. This presence of noisy context in the form of external documents could affect the multi-hop reasoning abilities of the LLM. While the baselines remain competitive performance, these results might shed light on the inconsistencies in EM/F1 scores across datasets. Our MDG approach shows that by modeling entity-relations that are pertinent for solving the original question, this could enable the model to produce more factual responses.

We present a case study that demonstrates the multi-step reasoning ability of our MoDeGraph approach in Table~\ref{tab:qa-generations}. Specifically, we utilize LLaMA-3-70B-Instruct over two examples from the 2WikiMultiHopQA dataset to display the performances across all baselines. We highlight correct responses in \textcolor{blue}{\textbf{blue text}} and incorrect responses in  \textcolor{red}{\textbf{red text}}. Our MoDeGraph prompt approach demonstrates the ability to effectively decompose complexes in a human-like manner, as compared to ZS-CoT, Self-Ask, and Plan-and-Solve. The generated responses and/or reasoning steps form Direct Prompt, ZS-CoT, and Plan-and-Solve imply the answer cannot be solved from the external document context. This suggests that the retriever does not properly return the relevant set of documents due to the complexity of the input question. By generating natural language queries from our dependency graph, our MoDeGraph approach mitigates this issue to effectively perform retrieval on manageable subquestions.

\renewcommand{\arraystretch}{1.2}
\begin{table*}[!ht]
\centering
\scalebox{0.55}{
\begin{tabular}{p{8em} p{1.50\textwidth}} 
\toprule
\textbf{Question \#1:} & Where did the director of film Desolation Angels (1995 Film) graduate from? \\
\midrule
\textbf{A:} & State University of New York at Purchase \\
\midrule
\textbf{Direct Prompt:} & A: \textcolor{red}{\textbf{Unknown}} \\
\midrule
\textbf{ZS-CoT:} & Let's think step by step! The text doesn't mention the director's education or alma mater. It only provides information about the film, its premiere, and its awards. Therefore, we cannot determine where the director of the film Desolation Angels (1995) graduated from based on the provided text. \\ & A: \textcolor{red}{\textbf{Unknown}} \\
\midrule
\textbf{Self-Ask:} & Are follow up questions needed here: Yes. Follow up: Who directed the film Desolation Angels (1995 Film)? (Waiting for intermediate answer...) \\ & A: \textcolor{red}{\textbf{N/A}} \\
\midrule
\textbf{Plan-and-Solve:} & I think there may be a misunderstanding here! The text doesn't provide any information about the director's education or where they graduated from. The text only provides information about the film \"Desolation Angels\" and its festival appearances. So, unfortunately, we can't answer the question about where the director graduated from because that information is not provided. \\ & A: \textcolor{red}{\textbf{Unknown}} \\
\midrule
\textbf{MoDeGraph:} & Who is the director of the 1995 film Desolation Angels?: Tim McCann. What school did Tim McCann graduate from?: SUNY Purchase \\ & A: \textcolor{blue}{\textbf{SUNY Purchase}} \\
\midrule
\midrule
\textbf{Question \#2:} & Was Marcos Renan De Mattos Ceschin or Perng Shaw-Jiin born first? \\
\midrule
\textbf{A:} & Perng Shaw-Jiin \\
\midrule
\textbf{Direct Prompt:} & A: \textcolor{red}{\textbf{Unknown}} \\
\midrule
\textbf{ZS-CoT:} & Let's think step by step! We know that Shaikh Muhammad bin Hamad bin Abdullah bin Jassim bin Muhammed Al Thani was born in 1929. We don't have any information about the birth year of Marcos Renan De Mattos Ceschin or Perng Shaw-Jiin. But we do know that the person mentioned in the first sentence was born in Shinagawa, Tokyo, Japan. We don't know their birth year either, but we can infer that it's not 1929 because that's already taken by Shaikh Muhammad. So, we can't determine who was born first between Marcos Renan De Mattos Ceschin, Perng Shaw-Jiin, and the person born in Shinagawa, Tokyo, Japan, because we don't have enough information. \\ & A: \textcolor{red}{\textbf{We can't determine.}} \\
\midrule
\textbf{Self-Ask:} & Are follow up questions needed here: Yes, follow-up questions are needed here. Follow-up: When was Marcos Renan De Mattos Ceschin born? Intermediate answer: (awaiting response) Follow-up: When was Perng Shaw-Jiin born? Intermediate answer: (awaiting response)\ Once we have the birth dates, we can determine who was born first. \\ & A: \textcolor{red}{\textbf{N/A}} \\
\midrule
\textbf{Plan-and-Solve:} & It seems like we have a few unrelated statements here! Let's break them down: 1. ``He was born in Shinagawa, Tokyo, Japan.'' - This sentence is incomplete, as it doesn't specify who ``he'' is. 2. ``Shaikh Muhammad bin Hamad bin Abdullah bin Jassim bin Muhammed Al Thani was born in 1929.'' - This sentence tells us the birth year of a specific person. 3. ``His real name is.'' - This sentence is also incomplete, as it doesn't specify whose real name we're talking about or what the real name is. 4. The question ``Was Marcos Renan De Mattos Ceschin or Perng Shaw-Jiin born first?'' - This question asks us to compare the birth years of two individuals. 5. The answer ``Let's first understand the problem and devise a plan to solve the problem. Then, let's carry out the plan to solve the problem step by step.'' - This is a generic response that doesn't provide a specific answer to the question. To answer the question, we would need more information about the birth years of Marcos Renan De Mattos Ceschin and Perng Shaw-Jiin. \\ & A: \textcolor{red}{\textbf{Unknown}} \\
\midrule
\textbf{MoDeGraph:} & In what year was Marcos Renan De Mattos Ceschin born?: 1985 In what year was Perng Shaw-Jiin born?: 1957 \\ & A: \textcolor{blue}{\textbf{Perng Shaw-Jiin}} \\
\bottomrule
\end{tabular}
}
\caption{Example LM responses generated using different prompt augmentation techniques over the 2WikiMultiHopQA dataset. \textcolor{blue}{\textbf{blue text}} displays correct responses based on the ground truth, while the \textcolor{red}{\textbf{red text}} shows incorrect responses.}
\label{tab:qa-generations}
\end{table*}

\section{Analysis} 
In this section, we provide additional experiments to investigate the efficacy and robustness of our MoDeGraph approach across multiple viewpoints. For examining the performance in difficult multi-hop QA settings, we analyze our approach over 500 random samples on random MuSiQue dataset using LLaMA-3-8B-Instruct and LLaMA-3-70B-Instruct.

\subsection{Ablation Study}
\begin{figure}[t]
    \centering
    \includegraphics[width=0.7\textwidth]{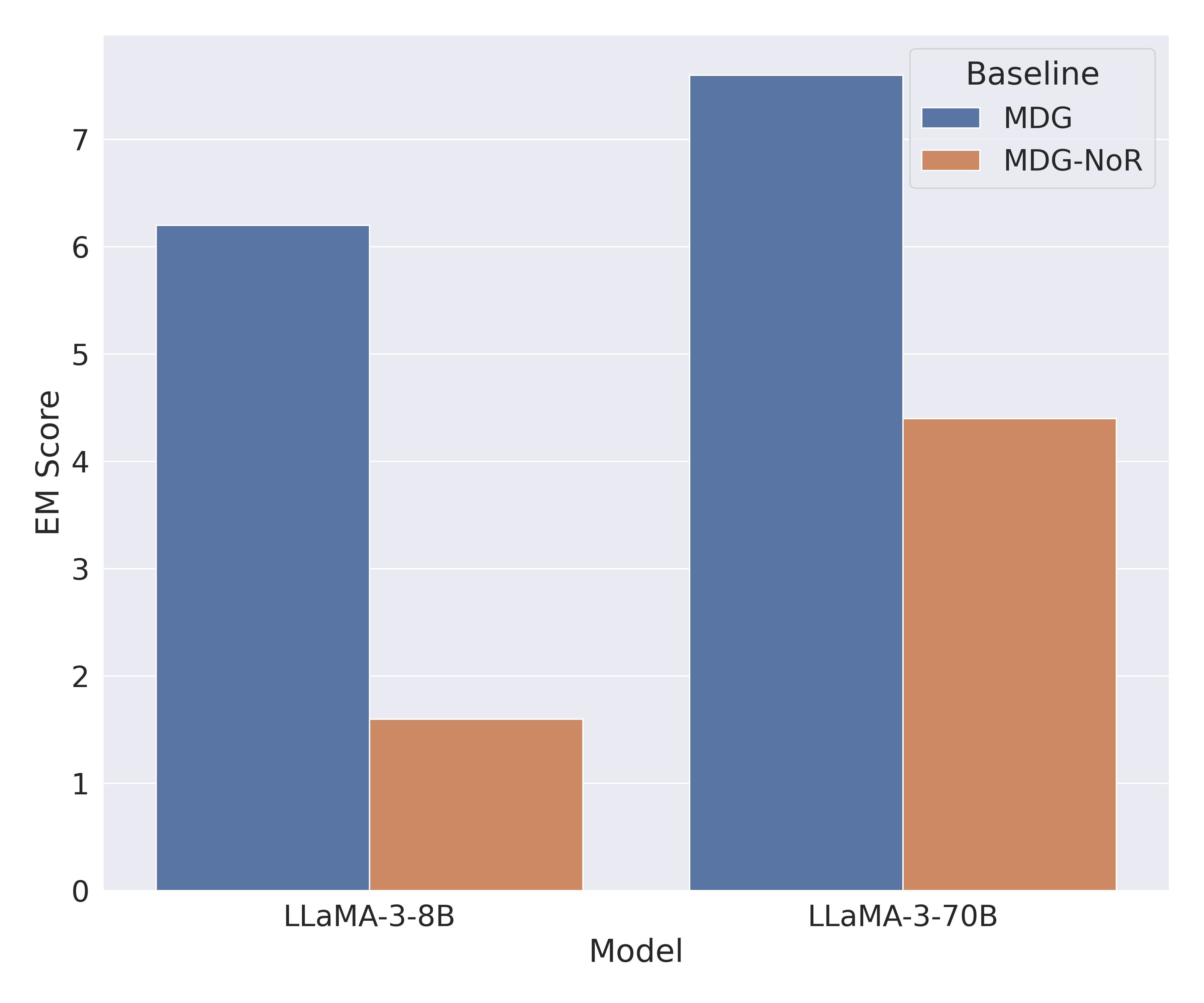}
    \caption{EM performance of MoDeGraph (MDG) with and without a retriever (MDG-NoR) on the MuSiQue dataset.}
    \label{fig:modegraph-ablation}
\end{figure}

For our ablation study, we aim to show the robustness of our approach by comparing MDG to a variant without the interleaved ``retrieve-then-read'' pipeline over single-hop QA. We denote this variant as MDG-NoR. Figure~\ref{fig:modegraph-ablation} shows the performance of MDG and MDG-NoR over both 8B-Instruct and and 70B-Instruct. Unsurprisingly, the results demonstrate the decrease in QA performance when the retriever is absent. Specifically, across the model sizes, MDG-NoR shows an average decrease of approximately 4 EM points. Providing factually correct answers is crucial in our MDG retrieval pipeline, where the answer from a target entity updates the proceeding triplets with matching source entities. Thus, answering a question without external context can cause cascading effects similarly to prompting methods such as CoT and Plan-and-Solve. This performance gap is particularly evident in smaller language models due to their limited capacity to encode or access world knowledge. Our MDG prompt approach provides a feasible solution for simplifying retrieval over complex, multi-hop queries to a set of single-hop queries using effective question decomposition strategies.

\subsection{QA Performance on Multiple Hop Levels}
We analyze the EM results on various hop levels over the 500 questions on MuSiQue. We leverage the MuSiQue dataset due to the various difficulty levels of complex questions in the form of reasoning hops. In particular, the 500 samples from the MuSiQue validation set comprises of 2-, 3-, and 4-hop questions. After further inspection on the 500 samples, 56.4\% (282) of questions are 2-hop, 28\% (140) questions are 3-hop, and the remaining 15.6\% (78) of questions are 4-hop. Table~\ref{tab:hop-analysis} displays the EM scores (\%) across all baseline prompt approaches. For LLaMA 8B-Instruct and LLaMA 70B-Instruct, our MDG approach shows competitive performance over 2-hop questions, while displaying a relatively low performance on 3- and 4-hop questions. These findings correlate with the overall EM performance in Table~\ref{tab:main-results}. All baseline methods display a trend where the performance decreases as the number of hops increase. These findings suggest as the complexity of questions increase, it becomes more difficult for the model to comprehend and solve the underlying question.  While our MDG scores can effectively model entity-relations on relatively less complex queries (2-hop), input queries with relatively high complexity (3-/4-hop) may cause LLMs to extract redundant entities and relationships, ultimately limiting the ability to perform effective multi-hop reasoning. Thus, this presents an opportunity for future work to investigate robust approaches for handling highly complex and long input queries with noisy entities and relationships.

\renewcommand{\arraystretch}{1.2}
\begin{table}[t]
\setlength{\fboxsep}{0.97mm} 
\centering
\scalebox{0.97}{
\begin{tabular}{p{5.2em}lcccccc} 
\toprule
\bf Model &{\bf Hops } & DP & ZS-CoT & SA & PS & MDG \\
\toprule
\multirow{3}{*}{\begin{tabular}[c]{@{}l@{}}\bf LLaMA-3- \\ \bf 8B-Instruct\end{tabular}} & 2-hop & 9.90 & 8.90 & 7.40 & 8.90 & 9.60 \\
& 3-hop & 6.40 & 6.40 & 5.00 & 6.40 & 1.40 \\
& 4-hop & 2.60 & 3.80 & 2.60 & 0.00 & 2.60 \\
\midrule
\multirow{3}{*}{\begin{tabular}[c]{@{}l@{}}\bf LLaMA-3- \\ \bf 70B-Instruct\end{tabular}} & 2-hop & 14.20 & 13.50 & 15.20 & 11.00 & 11.00 \\
& 3-hop & 10.70 & 10.00 & 7.10 & 9.30 & 5.00 \\
& 4-hop & 5.10 & 7.70 & 2.60 & 5.10 & 0.00 \\
\bottomrule
\end{tabular}
}
\caption{QA performance on multiple hop levels over MuSiQue dataset. Baseline results display EM scores (\%).} 
\label{tab:hop-analysis}
\end{table}

\subsection{Generation Quality of Intermediate Text}
\begin{figure*}[ht]
    \centering
    \begin{subfigure}
      \centering
      \includegraphics[scale=0.25]{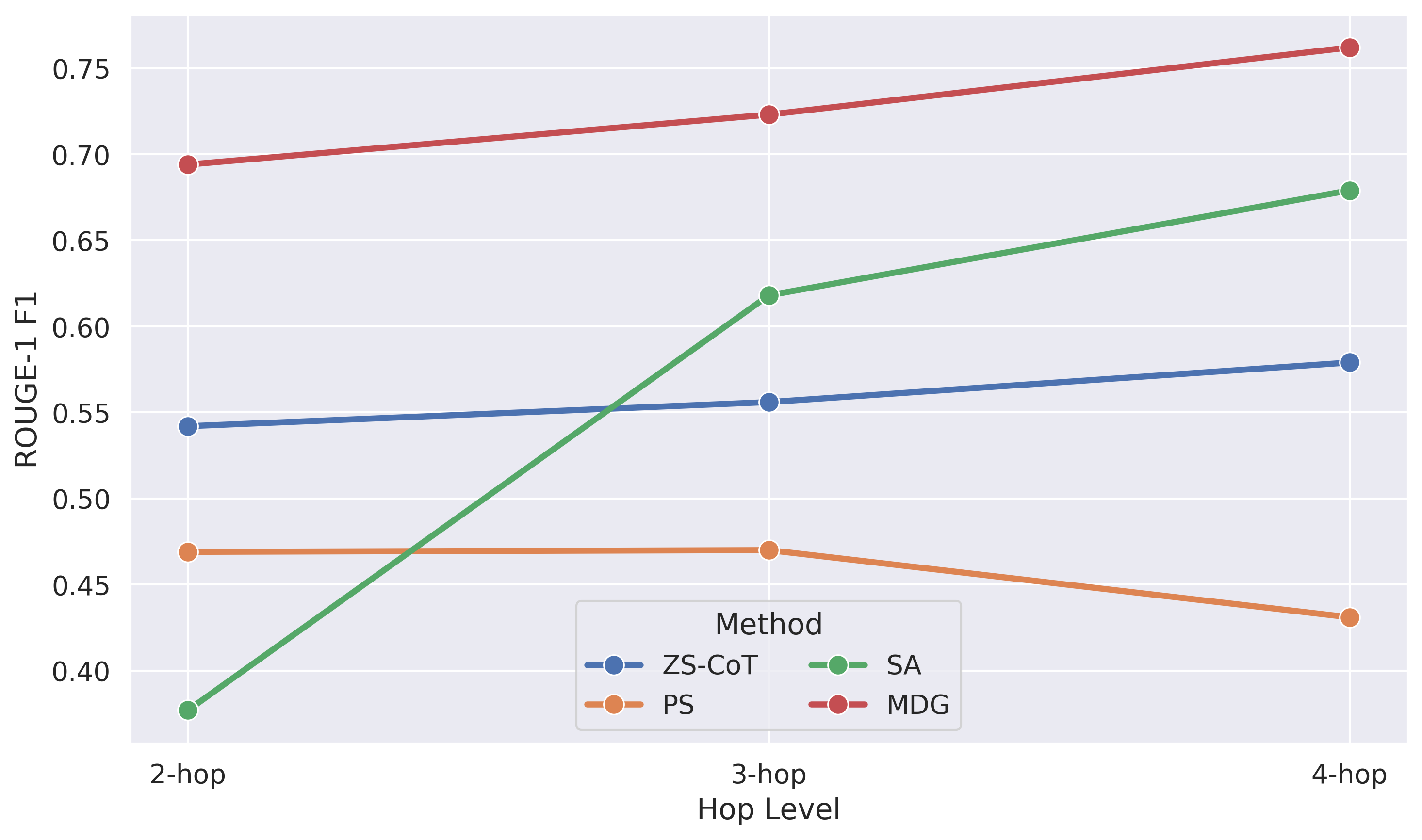}
      \caption{ROUGE-1 results on 500 MuSiQue samples.}
      \label{fig:rouge1-scores}
    \end{subfigure}
    \begin{subfigure}
      \centering
      \includegraphics[scale=0.25]{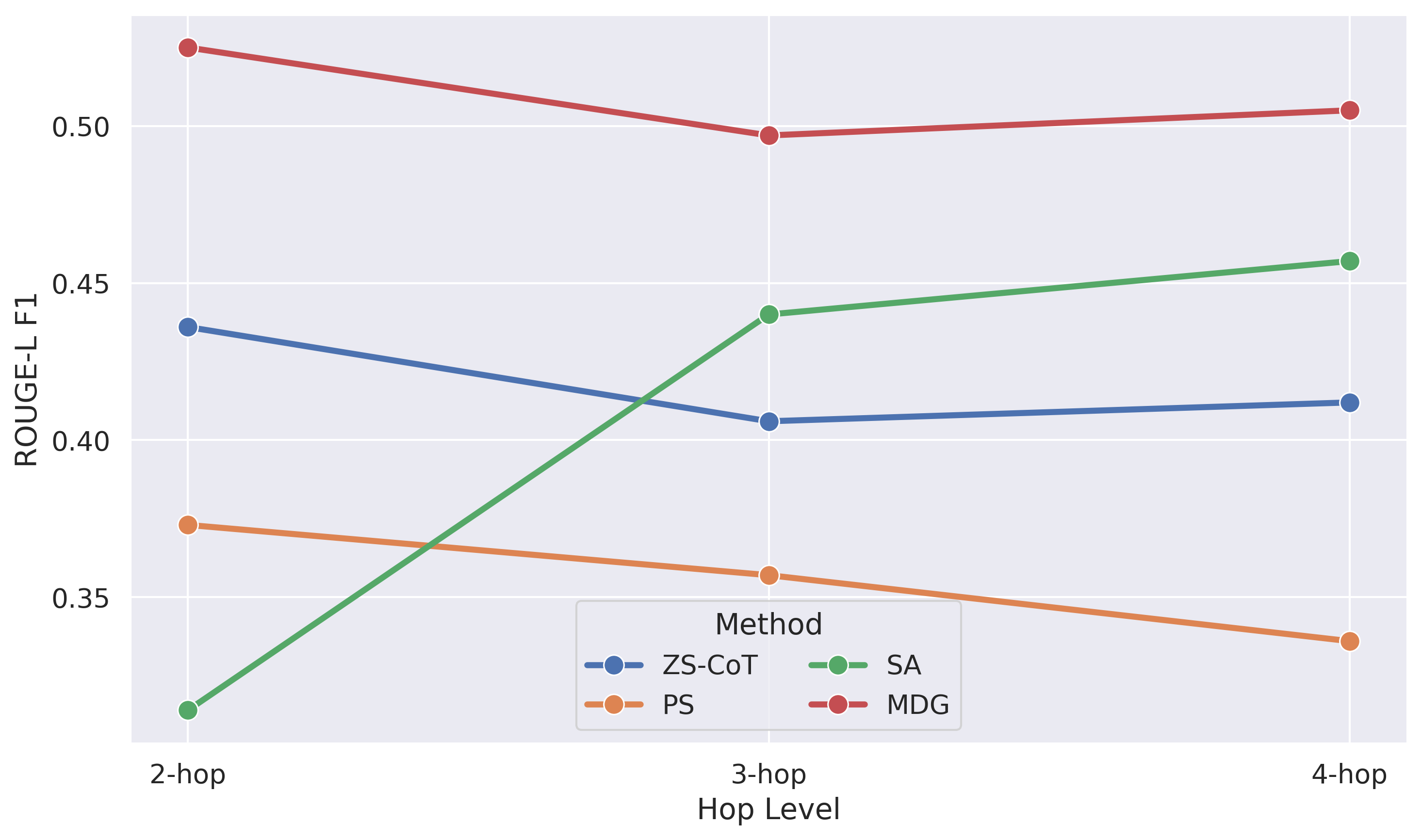}
      \caption{ROUGE-L results on 500 MuSiQue samples.}
      \label{fig:mdg-rougeL-scores}
    \end{subfigure}
    \begin{subfigure}
      \centering
      \includegraphics[scale=0.25]{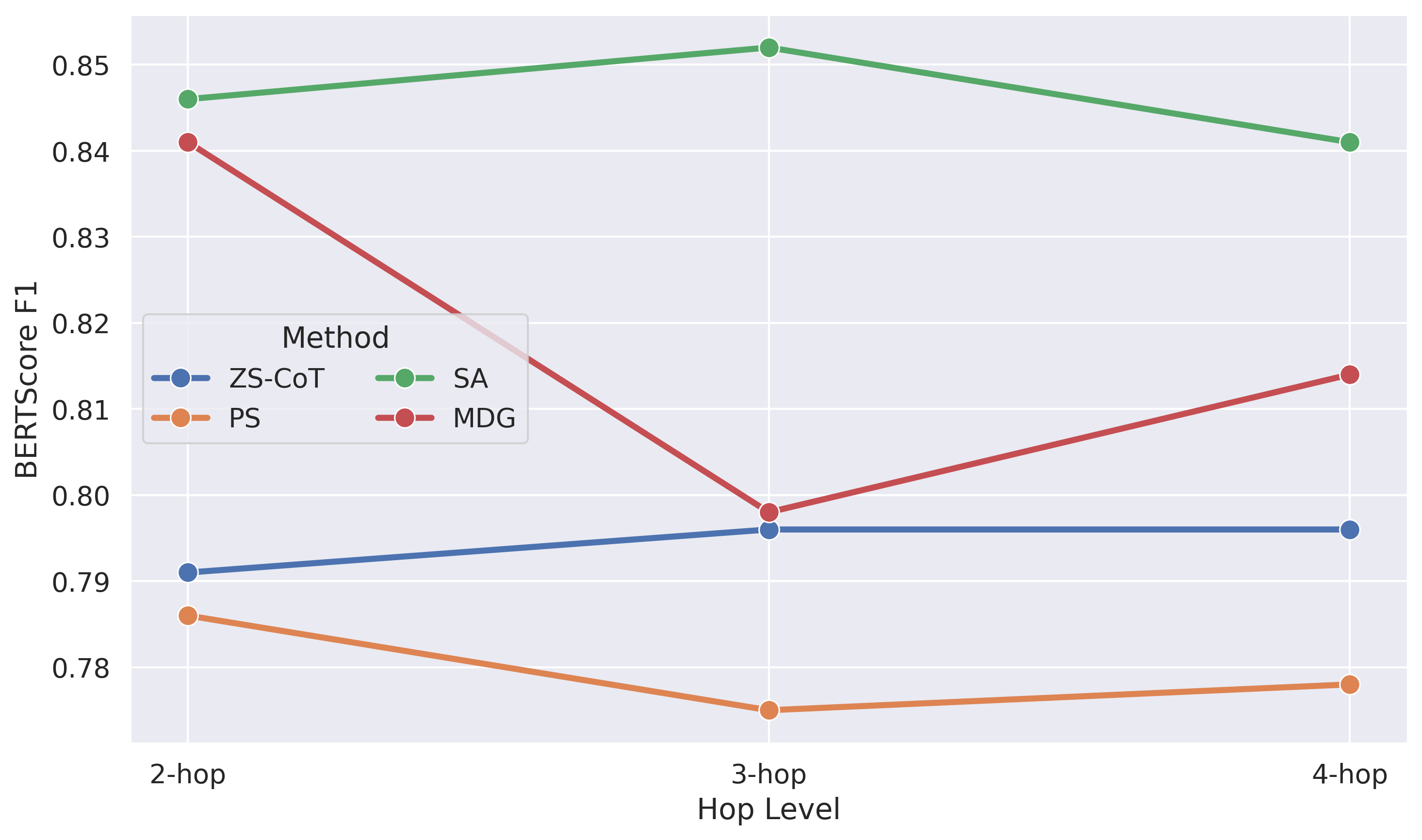}
      \caption{BERTScore results on 500 MuSiQue samples.}
      \label{fig:bertscore-scores}
    \end{subfigure}
    \caption{Comparison of the summarization (ROUGE-1, ROUGE-L) and semantic similarity (BERTScore) scores of generated intermediate steps from LLM-reasoning prompts compared to human ground truth subqueries over the MuSiQue dataset.}
    \label{fig:text_quality}
    \label{fig:main_results}
\end{figure*}

To further assess the multi-step reasoning performance of baseline prompts, particularly ZS-CoT, SA, PS, and our MDG approach, we examine the quality of LLM-generated intermediate steps compared to human-ground truth decomposition. Specifically, we collect the ground-truth subqueries over the 500 validation samples from the MuSiQue dataset. We measured the quality of generated text from each prompt approach set of automated metrics. In particular, we utilized the ROUGE score~\cite{lin-2004-rouge} (i.e., ROGUE-1 and ROUGE-L) for summarization by comparing the concatenated list of intermediate steps from the candidate set (LLM-generated) and reference set (human-decomposed). We also leverage the BERTScore~\cite{zhangbertscore} that computes the semantic similarity between a candidate and reference set. Figure~\ref{fig:text_quality} displays the results across each hop level using the LLaMA-3-70B-Instruct model for ROUGE-1 (Figure~\ref{fig:rouge1-scores}), ROUGE-L (Figure~\ref{fig:mdg-rougeL-scores}), and BERTScore (Figure~\ref{fig:bertscore-scores}). Our MDG approach displays consistent performance in terms of ROUGE-1 and ROUGE-L, while also showing competitive scores compared to the other LLM-reasoning prompt baselines. These results across each hop level indicate that our prompt more strongly correlates with human ground truth question decompositions. This insight sheds light on the effectiveness of MDG to identify and model entity-relations in a similar way humans do.

\section{Discussion}
In this section, we provide a detailed discussion on the broader applicability of our MoDeGraph approach as well as open challenges for multi-hop QA applications.

\subsection{Handling Irrelevant Document Context}
While our MoDeGraph approach can successfully extract entity-pair relations and perform multi-hop reasoning over complex queries, the ability for the LLM to produce factual answers is oftentimes only as good as the relevant external context available. Being distracted by irrelevant context can cause the LLM to produce incorrect responses~\cite{shi2023large, li2023large}, and therefore, may not mitigate the issue of hallucination~\cite{ji2023survey}. These limitations are often caused by the complexity of queries in which: (i) the retriever may not fully capture the semantic meaning of the original question, or (ii) the answers to subqueries may come from multiple documents. This is also evident in longer input queries which may contain additional information that may not pertain directly to the underlying question. These challenges can potentially be reduced by prompting techniques that can instruct the LM to avoid irrelevant parts of the question and prevent the model from generating irrelevant subquestions that do not help solve the underlying input question.

\subsection{Complex Natural Language Queries}
We utilize the benchmark datasets such as HotpotQA and MuSiQue to assess the model's ability to perform multi-hop reasoning. Despite the widespread adoption of these datasets, we observed some highly complex questions that could be difficult for a native or fluent English speaker to comprehend. These questions contain complex and highly nested relations that require several levels of context clarifications and reasoning in order to properly understand. For example, consider this 4-hop question from the MuSiQue dataset: \textit{``In what country is Logan, which is within a county that borders the county containing River Township, and is located within the state where the largest ancestry group is German?''} To decompose this question into subqueries, humans may require considerable time to identify and come up with the correct reasoning steps. It is challenging for models to accurately identify and make the required hops when prompted with such questions since they create uncertainty in the reasoning path. Models tend to have difficulty with both retrieval and inference when the intermediate steps are not explicitly clear or include several geographical or demographic dependencies, which can ultimately impact the model's ability to provide a factual answer.
\chapter{Conclusions}
\label{CH_con}
In this thesis, we present a set of novel works for building intelligent dialog agents in human-centered applications. Specifically, we tackle the limitations of ``Holistic-Multi-Layered Dialog Designs’’, ``Efficient Human-in-the-loop Dialogs’’, and ``Trustworthy and Factual Dialogs’’.

In the first novelty, we presented our work in building Holistic-Multi-Layered Dialog Designs. In this chapter, we first describe the motivation of building holistic-multi layered designs for dialogs by presenting a research taxonomy of HCDS, research challenges, and design requirements. As a result of this investigation, we propose a multi-layer dialog design for applications using human-centered techniques. We demonstrate this design for a HCDS, namely~\textit{Vidura Advisor} on an application use case for COVID-19 publication analytics viz., ~\textit{KnowCOVID-19} for medical researchers and clinicians. We then describe our evidence-based recommender system that uses topic modeling algorithms such as DSTM for filtering publications for knowledge discovery. Next, we describe our utility measurement framework, which aims to test the utility of our KnowCOVID-19 application powered by the Vidura Chatbot. Finally, propose our Vidura Advisor Design Framework (VADF), which entails the compilation of previous methods to build a holistic multi-layered dialog design. VADF features techniques for information retrieval and question-answering, as well as a utility measurement framework that uses Single Usability Metric (SUM) for measuring the usefulness and applicability of the Vidura Chatbot applied on KnowCOVID-19. Our results on IR and QA performance as well as human performance and perception study suggest our VADF framework is a useful and safe framework for domain-specific applications that aims to augment users’ workflows and guide them for knowledge discovery. 

In the second novelty, we present our work on Efficient Human-in-the-Loop Dialogs. Specifically, we address the issues in training inefficiencies in traditional active learning (AL) methods when encountering out-of-domain instances in the unlabeled pool. We first present~\textit{Deep Contrastive Active Learning} (DeCAL), which uses supervised contrastive learning to create suitable feature representations of labeled samples and a novel query acquisition function that uses distance-based confidence scores. We then improve upon this work by developing~\textit{Adaptive Open-Set Active Learning} (AOSAL), that uses adjustment to distribution shifts based on newly collected OOD unlabeled instances in task-oriented dialog system applications. AOSAL features an OOD detection method that detects OOD instances using an adaptive threshold that is controlled by a false-positive rate. We test our AOSAL framework approach on multiple NLP datasets related to intent/topic classification and sentiment analysis. The results of our work suggest that our approach can detect and filter OOD instances in the unlabeled pool as well as maintain classification accuracy on the in-domain (IND) labeled dataset. We show how this work helps reduce training inefficiencies in AL, specifically the waste of the annotation budget provided by human annotators (oracles).

In the third novelty, we present our work on Trustworthy and Factual Dialogs. We address the limitations of language models, particularly the lack of factual responses in multi-hop open domain question-answering (ODQA), by developing a novel prompting approach viz.,~\textit{Multi-Hop Dependency Graph (MoDeGraph)}. Our MoDeGraph approach instructs LLMs to disentangle complex queries through entity-relation modeling. We constructed a dependency graph from the model-generated entity-relations to facilitate a sequential and human-inspired multi-step reasoning process in LLMs. Our MoDeGraph approach featured an intricate ``retrieve-then-read'' pipeline that performs retrieval-augmented generation by interlinking a retrieval with entity pairs in the dependency graph for more manageable ODQA over non complex subquestions. We compared our approach against various prompting methods over benchmark multi-hop and single-hop QA datasets. Experiments and analysis demonstrate the effectiveness and feasibility of our MoDeGraph prompt approach for decomposing complex queries and performing multi-hop reasoning.

In our future work, we aim to extend our HCDS novelties to other domain-specific applications such as material science, as well general medical applications. In addition, we aim to improve AOSAL approach and apply to other domains such as natural language interface, textual entailment, and language generation. Lastly, we aim to extend our MoDeGraph approach by investigating additional prompting techniques that enable LLMs to identify and extract implicit entity-relations that are not present in the original query to further facilitate more effective multi-step reasoning.

\newpage
\addcontentsline{toc}{chapter}{BIBLIOGRAPHY}

\bibliographystyle{myabbrvnat}
\bibliography{bibtex_entries}

\end{document}